\documentclass[10pt,twocolumn,letterpaper]{article}

\usepackage[pagenumbers]{cvpr} 

\usepackage{iftex}
\ifXeTeX\usepackage[T1]{fontenc}\fi

\definecolor{alexcomment}{HTML}{8A2BE2}

\usepackage{multirow}
\usepackage{makecell}
\usepackage{colortbl}
\usepackage{pifont}
\usepackage{algorithm}
\usepackage{algpseudocode}
\usepackage{bm}
\usepackage{mathtools}

\newcommand{\cmark}{\ding{51}}
\newcommand{\xmark}{\ding{55}}
\definecolor{forestgreen}{rgb}{0.13, 0.55, 0.13}

\definecolor{tablegrey}{gray}{0.92}
\newcommand{\chancerow}{\rowcolor{tablegrey}}
\definecolor{gentealrow}{HTML}{DDEBEE}
\newcommand{\selectedrow}{\rowcolor{gentealrow}}
\newcommand{\hibetter}{\,{\scriptsize$\uparrow$}}
\newcommand{\lobetter}{\,{\scriptsize$\downarrow$}}

\makeatletter
\DeclareRobustCommand\onedot{\futurelet\@let@token\@onedot}
\def\@onedot{\ifx\@let@token.\else.\null\fi\xspace}
\def\eg{\emph{e.g}\onedot}

\makeatother

\usepackage{tikz}
\definecolor{genteal}{HTML}{426C73}
\definecolor{gentealborder}{HTML}{AABDC0}
\definecolor{gentealtint}{HTML}{E6ECED}
\definecolor{gentealfill}{HTML}{F4F6F7}
\definecolor{readpurple}{HTML}{9D82E8}
\definecolor{readpurpleborder}{HTML}{D3C7F5}
\definecolor{readpurpletint}{HTML}{F2EFFC}
\definecolor{readpurplefill}{HTML}{F9F8FE}
\definecolor{poseorange}{HTML}{E69138}
\definecolor{poseorangeborder}{HTML}{F4CEA5}
\definecolor{poseorangetint}{HTML}{FCF1E5}
\definecolor{poseorangefill}{HTML}{FEF8F3}
\definecolor{greytitle}{HTML}{434343}
\definecolor{greybody}{HTML}{595959}
\definecolor{greynote}{HTML}{666666}
\definecolor{greyframe}{HTML}{B7B7B7}
\definecolor{greylight}{HTML}{D9D9D9}
\definecolor{greyfill}{HTML}{F4F4F4}
\tikzset{
  gen/.style={draw=genteal, solid},
  read/.style={draw=readpurple, dash pattern=on 4pt off 1.5pt on 0.8pt off 1.5pt},
  pose/.style={draw=poseorange, dash pattern=on 4pt off 1.5pt on 0.8pt off 1.2pt on 0.8pt off 1.5pt},
  input/.style={draw=greyframe, dash pattern=on 2.5pt off 1.5pt},
  frozen/.style={draw=greyframe, solid, fill=greyfill},
  genbox/.style={gen, fill=gentealfill, rounded corners=1.5pt},
  readbox/.style={read, fill=readpurplefill, rounded corners=1.5pt},
  posebox/.style={pose, fill=poseorangefill, rounded corners=1.5pt},
}

\newcommand{\methodname}{%
  \textcolor{genteal!100!readpurple}{O}\textcolor{genteal!83!readpurple}{r}\textcolor{genteal!67!readpurple}{l}%
  \textcolor{genteal!50!readpurple}{a}\textcolor{genteal!33!readpurple}{n}\textcolor{genteal!17!readpurple}{d}%
  \textcolor{genteal!0!readpurple}{o}}
\newcommand{\method}{\methodname\xspace}
\newcommand{\ltx}{LTX-2.5\xspace}
\newcommand{\signmatch}{SignMatch\xspace}
\newcommand{\cleandift}{CleanDIFT\xspace}
\newcommand{\bobsl}{BOBSL\xspace}
\newcommand{\ytsl}{YouTube-SL\xspace}
\newcommand{\bsldict}{BSLDict\xspace}

\newcommand{\cslr}{CSLR$^2$\xspace}

\newcommand{\gemma}{Gemma~4\xspace}
\newcommand{\muon}{Muon\xspace}

\usepackage[acronym,nomain,nonumberlist,nopostdot]{glossaries}
\glsdisablehyper
\setacronymstyle{long-short}
\newacronym{bsl}{BSL}{British Sign Language}
\newacronym{asl}{ASL}{American Sign Language}
\newacronym{dit}{DiT}{diffusion transformer}
\newacronym{vae}{VAE}{variational autoencoder}
\newacronym{lora}{LoRA}{low-rank adaptation}
\newacronym{dora}{DoRA}{weight-decomposed low-rank adaptation}
\newacronym{oov}{OOV}{out-of-vocabulary}
\newacronym{adaln}{AdaLN}{adaptive layer normalisation}
\newacronym{ffn}{FFN}{feed-forward network}
\newacronym{mlp}{MLP}{multilayer perceptron}
\newacronym{pca}{PCA}{principal component analysis}
\newacronym{iou}{IoU}{intersection over union}
\newacronym{llm}{LLM}{large language model}
\newacronym{crf}{CRF}{constant rate factor}
\newacronym{map}{mAP}{mean average precision}
\newacronym{tfidf}{TF-IDF}{term frequency--inverse document frequency}

\newcommand{\visual}{\texttt{[VISUAL]}\xspace}
\newcommand{\speech}{\texttt{[SPEECH]}\xspace}
\newcommand{\eos}{\texttt{<eos>}\xspace}
\newcommand{\caps}[1]{\texttt{#1}}

\DeclareMathOperator{\softmax}{softmax}
\DeclareMathOperator{\LN}{LN}

\newcommand{\norm}[1]{\left\lVert #1 \right\rVert}
\newcommand{\set}[1]{\left\{ #1 \right\}}

\newcommand{\vid}{\mathbf{x}}
\newcommand{\lat}{\mathbf{z}}

\newcommand{\enc}{\mathcal{E}}

\newcommand{\nframes}{F}
\newcommand{\nlat}{F'}

\providecommand{\std}[1]{\,{\scriptsize$\pm$#1}}

\newcommand{\ptime}{t}
\newcommand{\pheight}{h}
\newcommand{\pwidth}{w}
\newcommand{\shift}{T}

\newcommand{\capt}{\mathbf{c}}
\newcommand{\captext}{y}
\newcommand{\textenc}{\mathcal{T}}
\newcommand{\refimg}{\vid^{\mathrm{ref}}}
\newcommand{\plan}{\mathcal{S}}
\newcommand{\sstart}{s}
\newcommand{\send}{e}
\newcommand{\gloss}{g}
\newcommand{\nsigns}{n}
\newcommand{\key}{\lat^{\mathrm{ref}}}

\newcommand{\icvid}{\vid^{\mathrm{IC}}}
\newcommand{\iclat}{\lat^{\mathrm{IC}}}

\newcommand{\dit}{\mathcal{V}_{\theta}}
\newcommand{\ditw}[1]{\mathcal{V}_{#1}}
\newcommand{\vel}{\mathbf{v}}
\newcommand{\thbase}{\theta_0}
\newcommand{\thdist}{\theta_{\text{dist}}}
\newcommand{\thprod}{\theta_{\text{prod}}}
\newcommand{\thread}{\theta_{\text{read}}}
\newcommand{\sig}{\sigma}

\newcommand{\feat}[1]{\mathbf{h}^{(#1)}}
\newcommand{\mixw}{\alpha}

\newcommand{\noise}{\bm{\epsilon}}

\newcommand{\gapkf}{\Delta}

\newcommand{\lossw}{\gamma}
\newcommand{\nglw}{\beta}

\newcommand{\sigtold}{\tilde{\sigma}}
\newcommand{\captgen}{\capt_{0}}
\newcommand{\allfeat}{\mathbf{h}}
\newcommand{\mixfeat}{\bar{\mathbf{h}}}
\newcommand{\outseq}{\mathbf{y}_{\text{CSLR}}}

\newcommand{\window}{\mathcal{W}}
\newcommand{\groupsbsl}{\Omega_{\text{BSL}}}
\newcommand{\groupsasl}{\Omega_{\text{ASL}}}
\newcommand{\groups}{\Omega}

\newcommand{\sgn}[1]{\mbox{\MakeUppercase{#1}}}

\DeclareRobustCommand{\plainhref}[2]{\href{#1}{\textcolor{black}{#2}}}

\let\orlandobibstyle\bibliographystyle
\renewcommand{\bibliographystyle}[1]{\orlandobibstyle{style/ieeenat_fullname_unsrt}}

\makeatletter
\let\orlandomaketitle\maketitle
\renewcommand{\maketitle}{\twocolumn[{\renewcommand\twocolumn[1][]{##1}\orlandomaketitle\centering
\includegraphics[width=\linewidth]{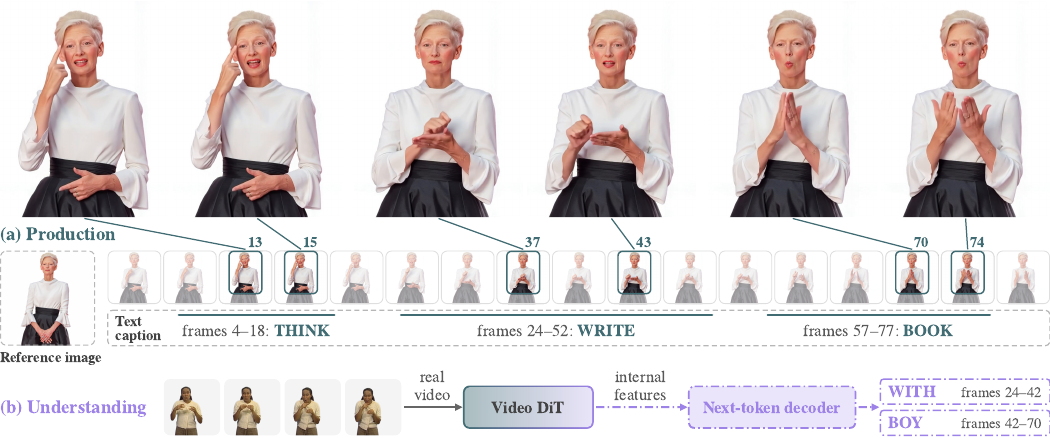}
\captionof{figure}{\textbf{One video generator for sign language production and understanding.}
  (a)~Our method, \methodname\protect\footnotemark, generates a video of Tilda Swinton signing directly from a reference image
  (credit \plainhref{https://commons.wikimedia.org/wiki/File:Tilda_Swinton_at_the_82nd_Venice_Film_Festival.jpg}{Colleen
  Sturtevant}, \plainhref{https://creativecommons.org/licenses/by-sa/4.0/}{CC BY-SA 4.0}, adapted) and a text caption
  listing the glosses with their precise timings (\cref{sec:method:plans}).
  A gloss is a word that names a sign, written in capitals: here \sgn{book} is produced with the palms
  pressed together and then opened like the covers of a book.
  (b)~For understanding, a real video passes once through the same generator's video diffusion transformer
  (\acrshort{dit}), and a next-token decoder predicts the video's timed glosses from the \acrshort{dit}'s internal features.}
\label{fig:teaser}
\vspace{0.6em}
}]}
\makeatother

\AtBeginDocument{%
  \crefname{appendix}{Appendix}{Appendices}\Crefname{appendix}{Appendix}{Appendices}%
  \crefname{subappendix}{Appendix}{Appendices}\Crefname{subappendix}{Appendix}{Appendices}%
  \crefname{subsubappendix}{Appendix}{Appendices}\Crefname{subsubappendix}{Appendix}{Appendices}}

\definecolor{cvprblue}{rgb}{0.21,0.49,0.74}
\usepackage[pagebackref,breaklinks,colorlinks,allcolors=cvprblue]{hyperref}

\def\confName{CVPR}
\def\confYear{2027}

\title{\methodname: One Video Generator for\\Sign Language Production and Understanding}

\author{
Alexandru Buburuzan\textsuperscript{1}\qquad
Ryan Wong\textsuperscript{1}\qquad
Puneet K. Dokania\textsuperscript{2}\qquad
Andrew Zisserman\textsuperscript{1}\\
\textsuperscript{1}VGG, University of Oxford\qquad
\textsuperscript{2}TVG, University of Oxford\\
{\tt\small \{alexbubu,ryanwong,puneet,az\}@robots.ox.ac.uk}\vspace{-24pt}%
}

\begin{document}
\maketitle
\begin{abstract}
\footnotetext{Named after Virginia Woolf's Orlando, played by Tilda Swinton in Sally Potter's 1992 film, whose identity is not a matter of appearance, just as a sign stays the same whoever performs it.}%

Our objective in this paper is twofold: (A) a model that can generate (produce) British and American Sign Language video signing sequences, directly from a gloss (sign word as text) sequence; and (B) a model that can transcribe a video signing sequence into a gloss sequence. Previous methods for production have, in general, proceeded via an intermediate step of 3D mesh generation, but we eschew that and instead generate videos directly from the glosses.

We make the following four contributions: (i) we show that a text
conditioned video generation model, pretrained on a huge amount of human data, can be adapted to produce signing video directly. The gloss can be specified as a text sequence or, for unseen signs, by in-context examples; (ii) we show that the {\em same} model can also be used for gloss transcription from an input signing video; (iii) we evaluate our video generation model using back-translation and retrieval metrics, and achieve superior performance to a prior two-stage 3D mesh based generative method. We also recognise signs more accurately than using a leading self-supervised video encoder; and (iv) we demonstrate that the model, named \method, has unexpected emergent properties. Videos, model code and weights are available from the project page, \mbox{\href{https://alexbubu.com/orlando/}{\nolinkurl{https://alexbubu.com/orlando}}}.
\end{abstract}

\glsresetall
\section{Introduction}
\label{sec:intro}

Sign languages are visual languages produced with the hands, face, and body movements.
They are transcribed as sequences of {\em glosses}, words that name individual signs.
For example, a \gls{bsl} interpreter would sign the English text ``Look what my aunt sent me'' as
\sgn{look}~\sgn{aunt}~\sgn{give}~\sgn{what}~\cite{albanie2021bobsl,raude2024cslr2}.
Each word in capitals is a \emph{gloss}, naming one sign, and the order follows \gls{bsl} grammar, not
English~\cite{suttonspence1999linguistics}.
Sign language {\em production} means turning such a sequence into a continuous signing video, with each sign produced at the appropriate time and in sequence order, and with fluid motion between signs.
Sign language {\em understanding} (or continuous sign language recognition, CSLR) means telling which signs a video shows, and when.

Most production systems proceed in two stages, making the body explicit: stage-1 turns text or glosses into skeleton poses or body
meshes~\cite{saunders2020progressive,fang2024signllm,low2026signspark}, and stage-2 then drives an avatar or a pose-conditioned
video generator~\cite{stoll2020text2sign,wang2025signvip,fang2025stablesigner}.
Errors add up across these stages, as the poses inherit the mistakes of the pose estimator they learn from and the
avatar or video generator adds its own geometric or stylistic misalignment. In this paper we investigate the following two questions.

\begin{figure*}[t]
  \centering
  \includegraphics[width=\linewidth]{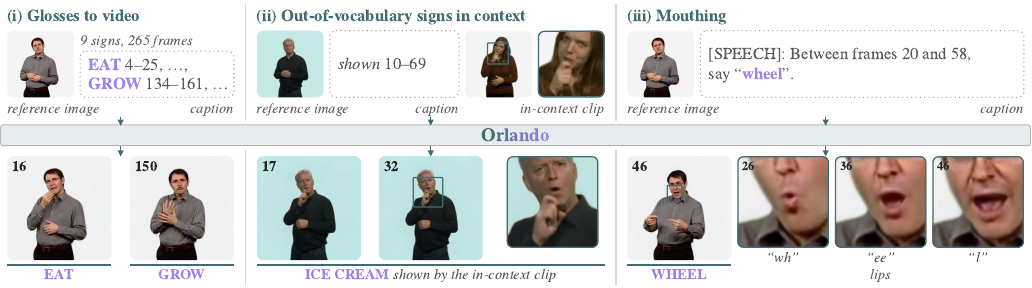}
  \caption{%
    \textbf{Three capabilities of one generator.} Given a reference image of a person, \method generates that person
    (i)~signing a timed gloss sequence, (ii)~signing a sign shown by an {\em in-context} clip of another person, and
    (iii)~mouthing a word.
    EAT and GROW are two of the nine signs in their caption (top left), which gives each sign's frames, EAT
    4--25, MAKE 26--45, FUTURE 46--71, IMPROVE 72--103, HEALTH 104--133, GROW 134--161, EAT 162--183, INCREASE 184--225
    and QUESTION 226--255.
    The in-context clip shows ICE CREAM, a sign never seen during training, and the generated person curls the index
    finger close to the mouth, as in the in-context clip.}
  \label{fig:inference}
\end{figure*}

\paragraph{Can sign language video be produced directly from glosses?}
Video generators offer another route to production that avoids the explicit intermediate pose stage.
Video \glspl{dit}~\cite{peebles2023dit} trained on huge collections of video now generate realistic people from a text
caption~\cite{hacohen2026ltx2}.
Their captions are English, while \gls{bsl} and \gls{asl} are not.
Still, they can be trained to follow timed captions that tie each event to its moment in the
video~\cite{wu2025mint}, so our caption is a \emph{timed gloss sequence}, the glosses in sign language order with
their timings.
Can such a generator be adapted to produce sign language from this caption?
We show that it can, with high quality generated videos -- see \cref{fig:teaser}a, where the input is one reference image of a person and a timed gloss sequence, and the output is a video of that
person making those signs at the specified times.
The generator learns the signs that its training captions name, and no such vocabulary covers every sign.
A sign outside it, an \gls{oov} sign, is instead shown to the generator by an \emph{in-context clip}, a short video of
another person making the sign, and the generator makes it with the appearance of the
reference image (\cref{fig:inference}, middle).
To achieve this, we adapt a large pretrained video \gls{dit}, \ltx~\cite{lightricks2026ltx25,hacohen2026ltx2}, to
sign language, using \gls{bsl} and \gls{asl} broadcast and online video.

\paragraph{Can the same generator understand sign language?}
The features of video generators transfer to tasks they were never trained for~\cite{velez2025image2video,king2026gen4u}, and ours has learned to make each sign at its given time, so the signs and their timing may be recoverable from its features. Again, we show that this is possible (\cref{fig:teaser}b).
To achieve this, we freeze the generator and input a real video with a generic caption.
A small next-token decoder on a learned mixture of its block features predicts the timed gloss sequence.
We call the model \method and organise the paper around these two questions. 

In summary, we make the following four contributions:
(i) \method, a model that can generate a sign language video directly from a timed gloss sequence, one reference image of the
signer, and in-context clips for \gls{oov} signs; (ii) 
 Understanding (CSLR) an input signing video by using embeddings from the same frozen generator; 
(iii) State of the art performance --
sign language videos generated by \method translate back to English more accurately than those of a mesh-based
pipeline~\cite{low2026signspark}, and a dictionary-based recogniser~\cite{wong2025signmatch} identifies most captioned
signs in their spans, also signs are recognised using \method's embeddings as accurately as using features of a dedicated sign language encoder and more accurately than on those of a self-supervised video encoder;
and (iv) we show emergent properties of \method.

We also show long-form generation of a timed gloss sequence beyond the training length in one denoising pass, by
training on time-shifted clips and, at inference, restricting each latent frame's attention to a window around it.

\section{Related Work}
\label{sec:related}

\paragraph{Sign language production.}
Signing avatars were first animated by rules and pre-recorded motion fragments, and learned production has mostly kept
the body explicit~\cite{sincan2026mtsurvey}.
Transformers, adversarial training, vector-quantised tokens and diffusion models turn text or glosses into skeleton
poses, SMPL-X motion or avatars~\cite{saunders2020progressive,saunders2020adversarial,zelinka2020neural,saunders2021continuous,saunders2021mixed,huang2021natea,walsh2024datadriven,baltatzis2024nsa,xie2024g2pddm,yin2024t2sgpt,yu2024signavatars,zuo2024spoken2sign,fang2024signllm,tang2025gcdm,zuo2024soke,khan2025signflow,bensabath2026handmdm},
recently with keyframe-based flow matching~\cite{low2026signspark} and motion tokens for the face~\cite{symeonidisherzig2026m3t}.
Video of a signer is then rendered from the poses, by adversarial networks~\cite{stoll2020text2sign,saunders2020everybody,saunders2022signing},
by pose-conditioned image-to-image and motion-transfer networks~\cite{shi2024pgmm,zhang2025nonmanual},
by diffusion models~\cite{fang2025signdiff,fang2025stablesigner}, also from pose and
3D-hand tokens predicted from text~\cite{wang2025signvip}, and recently by a pretrained video \gls{dit} driven by 2D
keypoints~\cite{pelykh2026signrefine}, and skeletons transfer the signing of a
tutorial video to a photo of a person~\cite{suo2024stcnet}.
LMT~\cite{xie2024lmt}, FlashSign~\cite{zhang2026flashsign} and Text2Sign~\cite{xia2026text2sign} generate isolated
signs or short clips without poses, and SignGen~\cite{qi2024signgen} generates video of a sentence from text and an
image of the signer, optionally with optical flow, pose and depth as further conditions.
Timing is explicit in NAT-EA~\cite{huang2021natea} and SIGNER~\cite{lee2026signer}, which expand each gloss over a
predicted duration before generating poses, and timelines of captions likewise control general
video~\cite{wu2025mint} and 3D human motion~\cite{petrovich2024multitrack,zhang2026streaming}.
\method generates signing video directly from a timed gloss sequence, each sign at its given time,
and shows \gls{oov} signs by in-context clips.

\paragraph{Human video generation.}
Audio-driven human animation generates talking and gesturing upper bodies from a reference
image~\cite{liu2022angie,corona2025vlogger,lin2025cyberhost,meng2025echomimicv2,lin2025omnihuman}, but these gestures
follow the rhythm of speech and rarely carry meaning~\cite{hegde2026grw,liu2025semges}, whereas
each sign has its own handshape, location and movement~\cite{suttonspence1999linguistics}.
Video-As-Prompt~\cite{bian2026vap} transfers the motion or style of a reference video to a new subject, as our
in-context clips transfer a sign to the signer of the reference image.

\paragraph{Sign language recognition and translation.}
Sign language translation began with gloss-supervised encoder-decoders~\cite{camgoz2018nslt,camgoz2020slt}
and moved to gloss-free pretraining, large language models, web-scale corpora, programme
context~\cite{zhou2023gfslt,wong2024sign2gpt,uthus2023youtubeasl,tanzer2024youtubesl25,zhang2024scalingslt,li2025unisign,jang2025context}
and joint translation and subtitle alignment~\cite{jang2025found},
and SignFLIP~\cite{an2026signflip} learns translation and pose generation in one language model.
Sign labels for interpreted television come from mouthing cues~\cite{albanie2020bsl1k}, attention to
subtitles~\cite{varol2021read}, dictionary exemplars~\cite{momeni2020bsldict,momeni2022dense} and matching dictionary signs to continuous signing~\cite{wong2025signmatch}, subtitles are aligned to signing~\cite{jiang2026segment},
and \cslr~\cite{raude2024cslr2} recognises continuous signing over a large vocabulary.
Self-supervised and contrastive sign encoders~\cite{gueuwou2025shubert,jiang2024signclip} provide general
features.

\paragraph{Generative models for perception.}
Intermediate features of image diffusion models serve label-efficient segmentation~\cite{baranchuk2022label},
classification~\cite{xiang2023ddae} and correspondence~\cite{tang2023dift}, can be mixed over layers and noise levels
with learned weights~\cite{luo2023hyperfeatures,akarken2026mmdiff}, and can also be extracted from clean
images after \cleandift fine-tuning~\cite{stracke2025cleandift}.
Video generation gives better features than image generation~\cite{velez2025image2video}, a video generator fine-tuned
to run in a single forward pass estimates depth, camera pose and 3D keypoints~\cite{wang2026genception}, frozen video diffusion models
serve as encoders for classification, geometry and captioning~\cite{king2026gen4u} or are fine-tuned
to caption~\cite{qin2026univigu}, and 3D hand motion can be recovered from video diffusion
features~\cite{liu2025aceegohand,wang2026vidihand}.
Dense captioners write event boundaries as tokens together with the captions~\cite{yang2023vid2seq,xu2026densemotion}.
To our knowledge, \method is the first to recognise signs from the features of a sign language video
generator.

\section{Production}
\label{sec:production}\label{sec:method}\label{sec:method:production}
\method generates a video of a person signing from a \textit{reference image}, which sets the signer's appearance, and
a \textit{text caption} that lists the glosses with their precise timings (\cref{fig:inference}).
It makes the signs of a timed gloss sequence at the timings the caption gives, makes an \gls{oov} sign from an in-context clip of another person making it, and shapes the lips to the English words that go with the signs.
\Cref{sec:method:plans} describes how the caption specifies all three, \cref{sec:method:conditioning} the generator and
the placement of its inputs, and \cref{sec:method:training} the data, its preprocessing and the training.
\Cref{sec:understanding} uses the same network, frozen, for understanding.

\subsection{Specifying the production sequence}
\label{sec:method:plans}

\paragraph{Timed gloss sequence.}

A timed gloss sequence states which signs are made and when, as
$\plan = \set{(\sstart_i, \send_i, \gloss_i)}_{i=1}^{\nsigns}$, in which the sign with gloss
$\gloss_i$ is made from frame $\sstart_i$ to frame $\send_i$, both inclusive; frames $\sstart_i$ to $\send_i$ are
the sign's \emph{span}.
The video generator (\cref{sec:production:generator}) is conditioned on $\plan$ through a text \emph{caption}
$\captext$, a fixed preamble that names the language followed by one clause per sign that states its timing and
gloss, \eg ``Between frames 30 and 60, the interpreter performs the gloss `book'.'' (\cref{fig:tokens}), and outputs
one continuous video, not a series of isolated signs.
Each $\gloss_i$ names one of the 1{,}000 \emph{gloss groups} of the language, $\groupsbsl$ or $\groupsasl$, and
$\groups = \groupsbsl \cup \groupsasl$ holds the 2{,}000 across \gls{bsl} and \gls{asl}.
A gloss group gathers the dictionary glosses that we checked manually are signed the same way, \eg
\sgn{steering-wheel}, \sgn{vehicle} and \sgn{driver} in \gls{bsl}, and the groups cover 3{,}148 \gls{bsl} and
2{,}702 \gls{asl} glosses.
At test time the timed gloss sequence is given or predicted from English text by a frozen
\gemma~\cite{gemma4}, prompted with example translations, whose glosses are mapped to the vocabulary and
given their typical durations, as detailed in \cref{app:t2g}.

\paragraph{Out-of-vocabulary signs.}\label{sec:method:oov}
No fixed vocabulary names every sign.
For a sign outside $\groups$, an \gls{oov} sign, the generator is given an \emph{in-context clip} $\icvid_i$, a short
video of another person making the sign, such as a dictionary entry or a spotting in continuous signing.
Its clause in the caption $\captext$ names no gloss and calls the in-context clip $\icvid_i$ ``the reference'', \eg
``Between frames 31 and 53, the interpreter performs the sign shown in the reference at that moment.''
(\cref{fig:inference}\,(ii)).
The generator makes the shown sign in that span with the appearance of the reference image, not of the person in the
in-context clip, and one caption can mix signs from $\groups$, named by their gloss, with \gls{oov} signs.

\paragraph{Mouthing.}\label{sec:method:mouthing}
Signers often mouth the English word of a sign while making it, and so does \method, \eg the lips form `wheel' in the
generated sign \sgn{wheel} of \cref{fig:inference}\,(iii).
The caption lists these words like the signs, one \speech clause per mouthed word with its timing, \eg ``Between
frames 20 and 58, say `wheel'.''
When the caption names no mouthed word at all, a single \speech clause asks for ``clear mouthing throughout'' instead.
An \gls{oov} sign can be mouthed too, with its word given in a \speech clause.
The mouthed word often tells apart glosses signed the same way, as a signer may mouth `vehicle' or `driver' with the
same sign.
The pretrained generator already lip-syncs speech, and we use this only to shape the mouth; the audio stream is
switched off, and the signer makes no sound.

\subsection{Video generator}
\label{sec:production:generator}\label{sec:method:conditioning}

\begin{figure}[t]
  \centering
  \includegraphics[width=0.9\columnwidth]{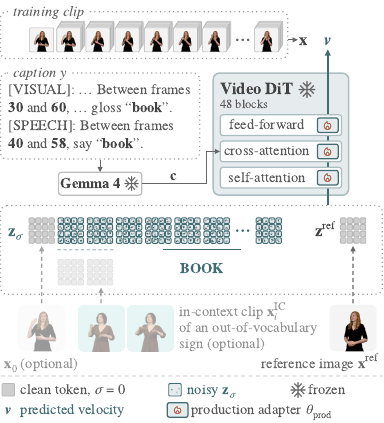}
  \caption{\textbf{Production, one denoising step.} The latent frames (bottom) hold the clean reference image, the noisy
    video latent frames that the \acrshort{dit} denoises, and an optional in-context clip $\icvid_i$ of an
    \acrshort{oov} sign. Training changes only the production adapter $\thprod$ in the three sublayers of every block.
    In training (top), a real clip $\vid$ is encoded by $\enc$, frame 0 to one latent frame and every eight frames to
    one, and its noised latents give the target of the loss; at inference the video latents start from pure noise.}
  \label{fig:tokens}
\end{figure}

We build on \ltx 22B~\cite{lightricks2026ltx25,hacohen2026ltx2} with its video \gls{vae}~\cite{kingma2014vae} and its
\gemma text encoder~\cite{gemma4}.
The generator takes the caption $\captext$, the reference image $\refimg$ and, for \gls{oov} signs, in-context clips
$\icvid_i$, and generates a clip $\vid$ (\cref{fig:tokens}).
The \gls{vae} encoder $\enc$ compresses the clip $\vid$ eight times in time and 32 times in space; latent frame 0
encodes frame 0 alone and latent frame $k \ge 1$ encodes frames $8k-7$ to $8k$, so an 81-frame clip at $512 \times
512$\,px becomes a latent $\lat = \enc(\vid)$ of $11 \times 16 \times 16$ tokens.
\ltx is trained by flow matching~\cite{lipman2023flow,liu2023rectified}.
The video latent $\lat$ is mixed with Gaussian noise $\noise$ at a level $\sig \in (0, 1]$ as $\lat_\sig = (1-\sig)\lat +
\sig\noise$, and the \gls{dit} $\dit$ returns a velocity $\vel$ that is trained to equal $\noise - \lat$ and that sampling
integrates from pure noise to a clean latent.
The conditions are encoded to latent frames too, $\key = \enc(\refimg)$ for the reference image and, optionally,
$\lat_0$ for the first frame $\vid_0$ and $\iclat_i = \enc(\icvid_i)$ for an in-context clip.
They are not noised, and full self-attention lets every generated latent frame attend to them.
Every latent cell carries a position $(\ptime, \pheight, \pwidth)$ in pixel frames, its time $\ptime$
and its place $(\pheight, \pwidth)$ in the frame, encoded with rotary position embeddings~\cite{su2024rope}, and the
positions we give the condition latents tell the generator how to use them.
The caption is encoded once by the \gemma text encoder $\textenc$, as $\capt = \textenc(\captext)$, and reaches every
block by cross-attention.

\paragraph{Reference image.}
The reference image $\refimg$ is \gls{vae}-encoded on its own, as $\key = \enc(\refimg)$, and appended with the spatial
positions of a latent clip frame and the time $\ptime = \nframes - 1 + \gapkf$ for a video of $\nframes$ frames, \eg
$\gapkf = 100$, far in time so that it sets the signer's appearance without fixing their pose at any moment of the
video, as a latent frame close in time would.
In training it is another frame of the same video.
The first frame $\vid_0$ of the clip $\vid$ can optionally be given too, held clean as latent frame $\lat_0$, which the
\gls{vae} encodes from frame 0 alone, so it reveals no later frame.

\paragraph{In-context clips.}
The in-context clip $\icvid_i$ of sign $i$ is \gls{vae}-encoded on its own, as $\iclat_i = \enc(\icvid_i)$.
Its frame $\tau \in \set{1, \ldots, |\icvid_i|}$, with $|\icvid_i|$ its number of frames, takes the time
$\sstart_i + (\tau-1)(\send_i+1-\sstart_i)/|\icvid_i|$, which maps the in-context clip linearly onto the span from
$\sstart_i$ to $\send_i$, and its spatial positions become $(\pheight + H, \pwidth)$, one frame height $H$ below the
video, a shift of the rotary positions of condition tokens as in OminiControl~\cite{tan2025ominicontrol}.
The in-context clip thus plays in time with the span on a second screen directly below the frame, whatever the sign,
the span or the length of the in-context clip, and the generator must copy the signing in the in-context clip and not
the appearance of its signer.

\subsection{Training}
\label{sec:method:training}\label{sec:method:data}

\paragraph{Data.}
Training needs video whose signs are labelled with their timing.
The labels come from automatic dictionary spottings, in which a recogniser, \signmatch~\cite{wong2025signmatch},
locates the signs of a dictionary in continuous signing.
Mouthing labels, the English words a signer mouths with their timing, come from a keyword spotter that finds which
words of the aligned subtitles appear on the signer's lips and a lip reader that times each of them precisely,
following the recipe of~\cite{albanie2020bsl1k}. We will release these annotations.
Training clips $\vid$ of 81 frames are placed to hold, for each gloss group, at most its 200 most confident spottings,
and training runs in two stages.
Stage 1 uses \gls{bsl} alone, from \bobsl~\cite{albanie2021bobsl}, the \gls{bsl} subset of
\ytsl~\cite{tanzer2024youtubesl25} and isolated dictionary clips~\cite{momeni2020bsldict}, about 189k clips with 339k
sign annotations over 852 gloss groups.
Stage 2 extends the \gls{bsl} vocabulary to 1{,}000 gloss groups and adds \gls{asl} from
YouTube-ASL~\cite{uthus2023youtubeasl} with its own 1{,}000, about 300k clips with 486k sign annotations, 168k of them
\gls{asl}.
Training clips $\vid$, reference images $\refimg$ and in-context clips $\icvid_i$ are all cut from these corpora,
$\refimg$ from the source episode or video of $\vid$.
The in-context clip $\icvid_i$ is chosen as a counterfactual to the sign that $\vid$ shows between frames $\sstart_i$
and $\send_i$, a similar movement by a signer who looks different, so the generator learns to take the movement from
$\icvid_i$ and the appearance from $\refimg$.

\paragraph{Preprocessing.}
Every training clip, in-context clip and reference image is cropped to the signer's track and scaled to 512\,px.
Videos below 40\,fps, most of them at 25\,fps, are re-rendered at twice the frame rate by the blur interpolation
transformer BiT~\cite{zhong2023bit}, which recovers sharp frames from motion-blurred ones, so every output frame, not
only the new ones in between, is predicted; YouTube videos at 50 or 60\,fps keep their own frames.
Played at 25\,fps, the result is $2\times$ slow motion, which halves the motion one latent frame must hold, and
generated videos are brought back to real speed for every evaluation.
The signer, segmented by Sapiens2-1B~\cite{khirodkar2026sapiens2}, is then composited over a flat colour, which removes
bystanders and background clutter.
As a check that the cut-out has not damaged a sign, every spotting is re-scored by \signmatch on the cut-out clip and
dropped from the caption below a similarity of 0.45, which removes 3 to 7\% of the spottings of each corpus.
\Cref{app:data:cutout} shows the segmentation and the interpolation, and \cref{app:training:recipe} ablates both.

\paragraph{Adapter.}
Training changes only the \emph{production adapter}, with parameters $\thprod$ (\cref{fig:tokens}); the released \ltx weights $\thbase$,
stored in 8-bit integers, stay frozen, as do the \gls{vae} and the text encoder.
We write $\thbase \oplus \thprod$ for the weights $\thbase$ with the adapter attached, so training uses
$\ditw{\thbase \oplus \thprod}$.
At inference, the production adapter sits on top of the \emph{distillation adapter} $\thdist$ released with \ltx, which
lets the model sample in 8 steps, so videos are generated by $\ditw{\thbase \oplus \thdist \oplus \thprod}$ (adapters
attached left to right).
$\thprod$ is a rank-256 \gls{lora}~\cite{hu2022lora} on the query, key, value and output projections of the self- and
cross-attention and on the two \gls{ffn} projections in all 48 blocks, which stage 2 extends with
\gls{dora}~\cite{liu2024dora} to also train a magnitude for each output channel.
The low-rank factors are updated with \muon~\cite{jordan2024muon,liu2025muonscalable} and the magnitudes with AdamW, at
batch 64.
The optimiser matters, as on 196 gloss groups \muon raises \signmatch top-1 accuracy with a reference image from 24.3\%
(AdamW) to 77.5\% after 5{,}000 steps.

\paragraph{Objective.}
We train $\thprod$ with a weighted flow-matching loss over the cells $i$ of the video latent $\lat$,
\mbox{$\mathcal{L}(\thprod) = \mathbb{E}_{\lat, \capt, \sig, \noise}\big[\sum_{i} \bar{\lossw}_i
\norm{\vel_i - (\noise_i - \lat_i)}^2\big]$},
where $\vel = \dit(\lat_\sig, \sig, \capt)$ is the output of the \gls{dit} with the weights $\theta = \thbase \oplus \thprod$,
given the caption features $\capt$ and the noise level $\sig$.
The weight $\lossw_i$ is 1 in latent frames that overlap a captioned sign, $\nglw = 0.2$ in the others and 0 in $\lat_0$
when the first frame is also used as conditioning, as $\lat_0$ is then not noised, and $\bar{\lossw}_i = \lossw_i / \sum_{j} \lossw_j$.
Most of the gradient thus goes to the signs, while the transitions are still learned.

\paragraph{Long-form generation.}\label{sec:method:inference}
Every training clip starts at frame 0, and a generator trained on 81-frame clips fails past that length; asked for 161
frames, it places no sign correctly after frame 81.
Stage 2 therefore shifts three quarters of its training clips in time, adding an offset $\shift \in \set{8, 16,
\ldots, 640}$ to every frame number of the caption and to the time $\ptime$ of the generated latent frames, the
reference image and the in-context clips, so a shifted clip looks like part of a longer video.
At inference a long video, such as the 265 frames of \cref{fig:inference}\,(i), is denoised in one pass over all its
latent frames, not autoregressively, and only self-attention is
restricted~\cite{qiu2024freenoise,cheng2025dawn}.
Each latent frame attends to the reference image and to a window of ten latent frames centred on it, which
correspond to the 80 video frames of a training clip, and cross-attends to a caption that names the signs of that
window and gives their timing with respect to the full video.
Overlapping windows pass information along the whole video over the 48 blocks.

\section{Understanding}
\label{sec:understanding}\label{sec:method:understanding}\label{sec:method:readout}

\begin{figure}[t]
  \centering
  \includegraphics[width=0.9\columnwidth]{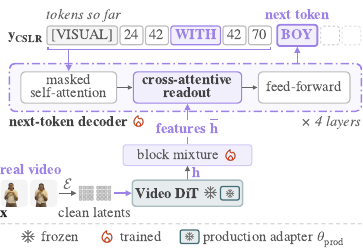}
  \caption{\textbf{Understanding from the frozen generator's features.} A real clip $\vid$ is encoded by $\enc$ and passed
    once, clean, through the frozen \acrshort{dit} $\ditw{\thbase \oplus \thprod}$ under a generic caption. A learned block mixture combines the \acrshort{dit} features $\allfeat$ of the blocks that run into
    $\mixfeat$. The next-token decoder attends to $\mixfeat$ and the tokens so far, and predicts the next token, a
    start frame, end frame, gloss or \eos.}
  \label{fig:readout}
\end{figure}

For understanding, \method transcribes a real video of someone signing into its timed gloss sequence (CSLR).
Given a clip $\vid$ of 81 frames, numbered 0 to 80, that hold 41 frames of signing at 25\,fps (1.6\,s) interpolated to
twice the frame rate as for training, it predicts
$\plan = \set{(\sstart_i, \send_i, \gloss_i)}_{i=1}^{\nsigns}$ in the form of \cref{sec:method:plans}, the \gls{bsl}
glosses $\gloss_i$ of the signs made in $\vid$, in order, each with the frames $\sstart_i$ to $\send_i$ in which it is
made.
The number of signs $\nsigns$ is not given.
It uses the frozen \acrshort{dit} $\ditw{\thbase \oplus \thprod}$ (\cref{fig:readout}).
The clip passes once through the \acrshort{dit}, a learned mixture combines the features $\allfeat$ of its blocks
(\cref{sec:understanding:features}), and a next-token decoder writes $\plan$ (\cref{sec:understanding:readout}).

\subsection{Features from the video generator}
\label{sec:understanding:features}

\paragraph{Feature extraction.}
The clip $\vid$ is encoded as $\lat = \enc(\vid)$ and passed once through the frozen generator
$\ditw{\thbase \oplus \thprod}$, as it was trained for production, under one generic caption $\captgen$ that names no
sign, so the gloss never enters the network.
Where DIFT adds noise to the image before extracting its features~\cite{tang2023dift}, we pass the latent without noise
and only give the \gls{adaln} layers the noise level $\sigtold$ set to 0.5, as adding noise to the latent does not improve
the features.
The \acrshort{dit} features $\allfeat$ are the outputs $\feat{l}$ of all 48 blocks $l$.

\paragraph{Block feature mixture.}
The intermediate \acrshort{dit} features hold the sign best in the middle blocks, less in the early and late ones.
Rather than choosing one block, the next-token decoder (\cref{sec:understanding:readout}) uses the weighted sum $\mixfeat$ of the features of all blocks,
with learned weights~\cite{peters2018elmo,yang2021superb,luo2023hyperfeatures},
\mbox{$\mixfeat = \sum_{l} \softmax(\mixw)_l \, \LN(\mathbf{W}_l \feat{l} + \mathbf{b}_l) + \mathbf{P}$}.
Each block $l$ has its own linear projection, with weights $\mathbf{W}_l$ and bias $\mathbf{b}_l$, and its weight in the
sum is $\softmax(\mixw)_l$, computed from one learned value $\mixw_l$ per block.
$\mathbf{P}$ is a learned embedding of the latent frame and spatial position of each feature.
To compare with V-JEPA~2.1 on equal terms, we give the generator the depth and width of its ViT-L, 24 blocks of
1{,}024 channels.
Each block is reduced from 4{,}096 to 1{,}024 channels by a \gls{pca} fit on training clips, and we skip blocks 5--17 of the \acrshort{dit} $\ditw{\thbase \oplus \thprod}$ and stop after block 36, so the sum runs over
24 blocks.
To make up for the skipped blocks, we train a \emph{readout adapter} $\thread$, a rank-64 \gls{lora} on the frozen
$\ditw{\thbase \oplus \thprod}$, on 4{,}000 \bobsl clips following \cleandift~\cite{stracke2025cleandift}.
The student, the \acrshort{dit} with the skipped blocks and the adapter given the clean latent, is trained to match
each block of the teacher, the full \acrshort{dit} $\ditw{\thbase \oplus \thprod}$ on noised copies of $\vid$, and also
learns the noise level of its \gls{adaln} layers, which settles at 0.22.
The next-token decoder then uses the features of $\ditw{\thbase \oplus \thprod \oplus \thread}$.
\Cref{app:readout} gives the details and ablates the block mixture, the skipped blocks and the
readout adapter.

\subsection{Next-token decoder}
\label{sec:understanding:readout}

A \emph{next-token decoder}, a 4-layer causal transformer~\cite{vaswani2017attention} of width 512, cross-attends the
mixed features $\mixfeat$ of the clip $\vid$ and predicts its timed gloss sequence in the caption format
(\cref{fig:readout}) as
$\outseq = (\visual, \sstart_1, \send_1, \gloss_1, \ldots, \sstart_{\nsigns}, \send_{\nsigns}, \gloss_{\nsigns}, \eos)$.
A grammar mask allows at each step only the legal kind of token, a start frame no earlier than the previous start, an
end frame no earlier than the start, then a gloss.
The decoder is trained with next-token cross-entropy and AdamW~\cite{loshchilov2019adamw} on clips the video generator was not trained on, and evaluated
on videos neither has seen.

\section{Experiments}
\label{sec:experiments}

\begin{table}[t]
  \centering\small
  \setlength{\tabcolsep}{3.5pt}
  \setlength{\aboverulesep}{0pt}\setlength{\belowrulesep}{0pt}\renewcommand{\arraystretch}{1.2}
  \begin{tabular}{l>{\columncolor{tablegrey}}ccc}
    \toprule
    & & \multicolumn{2}{c}{BLEU-4\hibetter} \\
    \cmidrule(lr){3-4}
    \textit{LiTFiE BT~\cite{jang2025found}} & GT & SignSparK~\cite{low2026signspark} & \method \\
    \bobsl test, BSL & 5.40\rlap{$^*$} & 0.51 & \textbf{2.42} \\
    \midrule
    \textit{SignSparK BT~\cite{low2026signspark}} & GT & SignSparK~\cite{low2026signspark} & \method \\
    How2Sign test, ASL & 3.52\rlap{$^\dagger$} & 1.18\rlap{$^\ddagger$} & \textbf{1.81} \\
    \bottomrule
  \end{tabular}
  \caption{\textbf{Back-translation of signs from a timed gloss sequence.} A released sign language translation model translates
    each generated video back to English, scored by BLEU-4 against the original sentence. GT is the test
    recording itself. Both methods get the same timed gloss sequences, predicted from the English sentence, not
    ground-truth glosses. $^*$LiTFiE gets only the sentence's frames, not the 20\,s of surrounding video it was
    trained with, so it scores below the 6.8 reported in~\cite{jang2025found}.
    $^\dagger$The released SignSparK back-translation (BT) model scores higher than the 3.37 reported in~\cite{low2026signspark}.
    $^\ddagger$Uses keyframes from high-confidence training spottings or dictionary clips of each sign,
    whereas the 2.99 reported in~\cite{low2026signspark} interpolates keyframes of the ground-truth test sequence.}
  \label{tab:backtranslation}
\end{table}

\begin{table}[t]
  \centering\small
  \setlength{\tabcolsep}{4pt}
  \setlength{\aboverulesep}{0pt}\setlength{\belowrulesep}{0pt}\renewcommand{\arraystretch}{1.2}
  \begin{tabular}{l>{\columncolor{tablegrey}}ccc}
    \toprule
    & & \multicolumn{2}{c}{Top-1 / top-3 (\%)\hibetter} \\
    \cmidrule(lr){3-4}
    Scorer & Chance & SignSparK~\cite{low2026signspark} & \method \\
    \midrule
    \textit{BSL, isolated signs} & & & \\
    \signmatch~\cite{wong2025signmatch} & 0.1 / 0.3 & 32.9 / 53.3\rlap{$^\square$} & \textbf{65.4} / \textbf{86.8} \\
    SignCLIP-BSL~\cite{jiang2024signclip} & 0.1 / 0.3 & 25.9 / 44.9 & \textbf{34.6} / \textbf{51.7} \\
    \midrule
    \textit{ASL, isolated signs} & & & \\
    \signmatch~\cite{wong2025signmatch} & 0.1 / 0.3 & 41.3 / 66.3\rlap{$^\square$} & \textbf{57.8} / \textbf{79.9} \\
    SignCLIP-ASL~\cite{jiang2024signclip} & 0.1 / 0.3 & 14.5 / 27.4 & \textbf{20.0} / \textbf{35.4} \\
    \bottomrule
  \end{tabular}
  \caption{\textbf{Sign accuracy of generated video.} Top-1 / top-3 accuracy (\%) of the prompted sign among the
    1{,}000 gloss groups of its language, on held-out signers. For \method each cell averages the reference-image and caption-only settings.
    $^\square$SignSparK's motion drives an LHM~\cite{qiu2025lhm} avatar, as \signmatch embeds video frames.}
  \label{tab:generation}
\end{table}

\subsection{Setup}
\label{sec:exp:setup}

\paragraph{Data.}
Video generator training uses the \bobsl clips and the \gls{asl} and \gls{bsl} \ytsl clips of \cref{sec:method:data},
and no test signer appears in training.
Production takes its reference images from test signer appearances, and its sentences from the \bobsl test subtitles
in \gls{bsl} and the How2Sign~\cite{duarte2021how2sign} test sentences in \gls{asl}.
Understanding is evaluated on 3{,}200 clips of 81 frames from \bobsl videos unseen in training.

\paragraph{Production metrics.}
Isolated signs test every gloss group equally and whether each sign appears at the timing the caption gives, and
timed gloss sequences test whole sentences.
For isolated signs, each test caption holds one sign, $\plan = \set{(\sstart_1, \send_1, \gloss_1)}$, and every gloss
group $\gloss_1$ of $\groupsbsl$ and $\groupsasl$ is prompted at the beginning, middle and end of an 81-frame clip, lasting the mean duration of its
training spottings.
Each caption is generated with a reference image and caption-only, where the generator invents the signer, giving
3{,}000 videos per language and setting.
\signmatch~\cite{wong2025signmatch} embeds frames $\sstart_1$ to $\send_1$ and ranks the 1{,}000 gloss groups of the
language by the cosine of their best dictionary clip, and top-$k$ accuracy is the share of videos whose $\gloss_1$ ranks within the first $k$.
As \signmatch also selected the training spottings, SignCLIP~\cite{jiang2024signclip}, a pose model, repeats the ranking~\cite{jiang2025meaningful}.
For mouthing, the lip reader Auto-AVSR~\cite{ma2023autoavsr} scores the mouth over $\sstart_1$ to $\send_1$ against the
word of the \speech clause and the same nine other words for every model, on 1{,}002 of the \gls{bsl} videos, and mouthing accuracy is the share of videos in which the caption's word scores highest (chance 10\%).
For timed gloss sequences, \gemma turns each test sentence into a timed gloss sequence (\cref{sec:method:plans}),
from which \method generates a single video in the reference-image setting.
A released sign language translation model, LiTFiE~\cite{jang2025found} on MediaPipe keypoints and lip crops in
\gls{bsl} or SignSparK's~\cite{low2026signspark} on SMPL-X motion in \gls{asl}, translates each video back to English, and BLEU-4 scores the
translation against the sentence, with the test recording as the ceiling.
VBench~\cite{huang2024vbench} and VBench-2.0~\cite{zheng2025vbench2} score visual quality and human fidelity.

\paragraph{Understanding metrics.}
The 3{,}200 test clips are labelled with \signmatch dictionary spottings.
\acrshort{map} scores how the decoder's probability of writing each gloss group ranks the clips.
F1@0.5 IoU counts a written sign if it names the annotated gloss group at \acrshort{iou}~$\geq 0.5$ with its span,
and the hit rate is the share of clips whose annotated sign is written.

\paragraph{Baselines.}
For production, SignSparK~\cite{low2026signspark} generates SMPL-X motion from text and pose keyframes.
SignCLIP and LiTFiE take MediaPipe keypoints, which we project from the SMPL-X joints of SignSparK's
motion, and SignSparK's own back-translation model takes the motion directly, as SMPL-X poses.
Only \signmatch embeds video frames, so for it the motion drives a realistic, fully controllable avatar of a held-out
signer built with LHM~\cite{qiu2025lhm}.
For signs from a timed gloss sequence it gets the same sequence as \method, with the first, middle and last pose of a
high-confidence training spotting or dictionary clip of each sign, and for isolated signs it gets the gloss and the same three poses, and the same scorers rank the sign's span in its video.
For mouthing, the pretrained \ltx gets the same captions and reference images, with audio off, as \method, or on.
For CSLR, the same decoder is trained on the frozen features of V-JEPA~2.1~\cite{murlabadia2026vjepa21}, a
self-supervised video encoder, of SHuBERT~\cite{gueuwou2025shubert}, a self-supervised sign language video encoder,
and of the \mbox{LTX-2.5} \gls{vae}.

\subsection{Can video be produced directly from glosses?}
\label{sec:exp:production}
\begin{figure}[t]
  \centering
  \includegraphics[width=0.83\columnwidth]{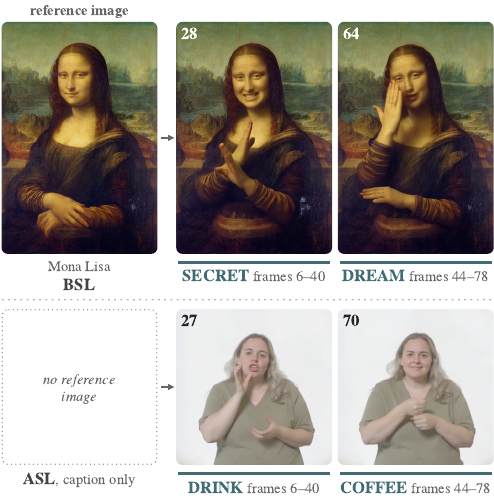}
  \caption{\textbf{Emerging properties.} In both examples the caption lists two glosses with their precise timings, and
    \method makes each sign at the timing the caption gives.
    Top, \gls{bsl} with the Mona Lisa as the reference image, padded to $512^2$\,px during inference.
    Bottom, \gls{asl} from the caption alone, with the generator inventing the signer.
    In \gls{asl}, COFFEE is signed as if grinding beans.}
  \label{fig:qual}
\end{figure}

We ask whether \method produces video directly from glosses for identities and gloss sequences it never saw in
training, as \cref{fig:qual} (top) suggests with the Mona Lisa as the reference image, and measure this on held-out signers and new timed gloss sequences, scoring whether each generated video conveys the
sentence it was generated from and shows each sign the caption names in the span it gives.

\paragraph{Signs from a timed gloss sequence.}
SignSparK takes its keyframes from high-confidence training spottings or dictionary clips of each sign, never from the
test sentence (\cref{tab:backtranslation}).
Both back-translation models, LiTFiE in \gls{bsl} and SignSparK's own in \gls{asl}, translate \method's videos better,
with BLEU-4 of 2.42 against 0.51 and 1.81 against 1.18, while the ground truth reaches 5.40 and 3.52.
On 110 How2Sign sentences, \method reaches a VBench quality of 78.5\% and a VBench-2.0 human fidelity of
93.1\%, against 81.2\% and 97.5\% for real signing of the same sentences.

\paragraph{Isolated signs.}
Isolated signs test precise temporal control, as each caption places one sign at the beginning, middle or end, and the scorers see only its span.
Averaged over the reference-image and caption-only settings and the three span positions, \signmatch ranks the
prompted \gls{bsl} sign first in 65.4\% of generated videos and within the top three in 86.8\% (\cref{tab:generation}):
69.5\% and 90.0\% with a reference image, and 61.4\% and 83.6\% from the caption alone.
\method leads SignSparK on both scorers and languages, although SignSparK gets the poses of a real
instance of each sign.

\begin{table}[t]
  \centering\footnotesize
  \setlength{\tabcolsep}{2pt}
  \begin{subtable}[t]{0.47\linewidth}
    \centering
    \begin{tabular}[t]{lc}
      \toprule
      Scorer & \makecell{Top-1 /\\top-3\hibetter} \\
      \midrule
      \signmatch~\cite{wong2025signmatch} & 42.0 / 67.5 \\
      SignCLIP-BSL~\cite{jiang2024signclip} & 17.7 / 33.0 \\
      \chancerow Chance & 0.3 / 0.9 \\
      \bottomrule
    \end{tabular}
    \caption{In-context clips}
    \label{tab:incontext}
  \end{subtable}%
  \hfill
  \begin{subtable}[t]{0.53\linewidth}
    \centering
    \setlength{\aboverulesep}{0pt}\setlength{\belowrulesep}{0pt}\renewcommand{\arraystretch}{1.2}
    \begin{tabular}[t]{lcc}
      \toprule
      & In span\hibetter & Elsewhere\lobetter \\
      \midrule
      \method & \textbf{43.5} & \textbf{10.3} \\
      \ltx~\cite{lightricks2026ltx25} & 13.3 & 14.1 \\
      \quad w/ audio & 42.5 & 35.7 \\
      \chancerow GT & 78.9 & 8.6 \\
      \bottomrule
    \end{tabular}
    \caption{Mouthing}
    \label{tab:mouthing}
  \end{subtable}
  \caption{\textbf{In-context clips and mouthing of \method in \gls{bsl}.} (a)~How often the sign of an in-context clip, a \bobsl spotting of another signer, ranks top-1 or top-3 among dictionary clips of 345 \gls{oov} signs (\%). (b)~How often the \speech word scores
    highest among ten words (\%, chance 10), in its span and elsewhere in the same video. \method and the pretrained \ltx run without audio unless
    marked. GT scores \bobsl signers mouthing the word, found by other lip readers, with the same spans and words.}
  \label{tab:mouthing_icl}
\end{table}

\paragraph{Out-of-vocabulary signs.}
\Cref{fig:inference}\,(ii) shows one example, and \cref{tab:mouthing_icl}\,(a) tests 345 \gls{oov} signs.
Each in-context clip is a \bobsl spotting of another signer, and \signmatch and SignCLIP-BSL rank each generated
span against the dictionary clips of all 345 signs.
They pick the right sign for 42.0\% and 17.7\% of the spans (chance 0.3\%), and for 0.6\% and 0.0\% without the in-context clip.

\paragraph{Mouthing.}
In \cref{tab:mouthing_icl}\,(b), the caption's word scores highest in 43.5\% of videos and near chance
elsewhere, so the silent mouth forms the word at the given timing.
With audio, the pretrained \ltx speaks the word almost as often outside its span as in it, and without audio it
stays near chance.

\subsection{Can the same generator understand signing?}
\label{sec:exp:readout}

The features of \method were learned only by generating signing.
We train the next-token decoder of \cref{sec:understanding} on them and compare with encoders trained for
understanding.
\begin{table}[t]
  \centering\small
  \setlength{\tabcolsep}{3.5pt}
  \begin{tabular}{llccc}
    \toprule
    Features & learned by & \acrshort{map}\hibetter & \makecell{F1@0.5\\IoU\hibetter} & \makecell{hit\\rate\hibetter} \\
    \midrule
    \ltx \acrshort{vae} & reconstruction & 1.7 & 1.0 & 1.7 \\
    V-JEPA 2.1~\cite{murlabadia2026vjepa21} & video SSL & 52.1 & 33.4 & 46.6 \\
    SHuBERT~\cite{gueuwou2025shubert} & sign SSL & 59.7 & 40.5 & \textbf{56.2} \\
    \method & generation & \textbf{60.3} & \textbf{42.1} & \textbf{56.2} \\
    \bottomrule
  \end{tabular}
  \caption{\textbf{Dense glossing from frozen features.} The same next-token decoder on each encoder's frozen
    features, on 3{,}200 real test clips, in \%. F1 is a lower bound, as labels are sparse.}
  \label{tab:glossing}
\end{table}

\paragraph{Continuous sign language recognition.}
\method is marginally ahead of SHuBERT and 8 to 10 points above V-JEPA~2.1 on every measure (\cref{tab:glossing}).
On the features of the \ltx \gls{vae}, \method's frozen video encoder, the decoder stays near chance.
Each latent vector summarises the appearance of a $32 \times 32$ patch over 8 frames, and relating these codes into a
sign falls to the generator's blocks.

\subsection{Emerging properties}
\label{sec:exp:emerging}

\paragraph{Unseen conditioning.}
Training clips show real signers on a flat colour (\cref{sec:method:data}), yet with the Mona Lisa as the reference
image (\cref{fig:qual}, top) \method keeps the painting's landscape static while the figure signs.
Every training clip has a reference image, yet without one (bottom) \method invents a signer and
makes each sign at the timing the caption gives.

\paragraph{Hand meshes.}\label{sec:exp:pose}
The video generator never sees a mesh, yet its frozen features hold the shape and pose of the hands.
A pose decoder on them, trained on WiLoR~\cite{potamias2025wilor} meshes, predicts MANO hands~\cite{romero2017mano}
that move smoothly and appear in every frame, even of degraded video. Qualitative and quantitative results are given in \cref{app:emerging:hands}.

\section{Conclusion}
\label{sec:conclusion}

We presented \method, a single video generator for sign language production and understanding.
From one reference image and a timed gloss sequence, it produces \gls{bsl} or \gls{asl}
signing. Signers could use it to share a message while keeping their face private.
It also shows \gls{oov} signs from in-context clips and generates videos longer than its training clips.
A small decoder on its frozen features recognises signs as accurately as one on a dedicated sign language encoder.
Its features also project onto hand meshes, although it never saw a mesh.
Production and understanding thus need not be separate systems, as one video generator, adapted only
to produce signing, serves both.

\clearpage 
\section*{Acknowledgements}
AB is funded by Five AI Ltd.\ and by UKRI through the \mbox{EPSRC} Centre for Doctoral Training in
Autonomous Intelligent Machines and Systems (AIMS) \mbox{under} grant EP/Y035070/1. PKD would like to acknowledge UKRI Turing AI Fellowship (EP/W002981/1) and EU Horizon Grant (GENESIS-AI/101308552) for their support. 
This work was also supported by the UKRI EPSRC Programme Grant SignGPT EP/Z535370/1, and a Royal Society Research Professorship RSRP$\backslash$R$\backslash$241003.
The BOBSL images in this paper are used with the kind permission of the BBC.
\par

{
    \small
    \bibliographystyle{ieeenat_fullname}
    \bibliography{main}

\begin{thebibliography}{122}
\providecommand{\natexlab}[1]{#1}
\providecommand{\url}[1]{\texttt{#1}}
\expandafter\ifx\csname urlstyle\endcsname\relax
  \providecommand{\doi}[1]{doi: #1}\else
  \providecommand{\doi}{doi: \begingroup \urlstyle{rm}\Url}\fi

\bibitem[Albanie et~al.(2021)Albanie, Varol, Momeni, Bull, Afouras, Chowdhury, Fox, Woll, Cooper, McParland, and Zisserman]{albanie2021bobsl}
Samuel Albanie, G{\"u}l Varol, Liliane Momeni, Hannah Bull, Triantafyllos Afouras, Himel Chowdhury, Neil Fox, Bencie Woll, Rob Cooper, Andrew McParland, and Andrew Zisserman.
\newblock {BBC}-{Oxford} {British} {Sign} {Language} dataset.
\newblock \emph{arXiv preprint arXiv:2111.03635}, 2021.

\bibitem[Raude et~al.(2024)Raude, Prajwal, Momeni, Bull, Albanie, Zisserman, and Varol]{raude2024cslr2}
Charles Raude, K~R Prajwal, Liliane Momeni, Hannah Bull, Samuel Albanie, Andrew Zisserman, and G{\"u}l Varol.
\newblock A tale of two languages: Large-vocabulary continuous sign language recognition from spoken language supervision.
\newblock \emph{arXiv preprint arXiv:2405.10266}, 2024.

\bibitem[Sutton-Spence and Woll(1999)]{suttonspence1999linguistics}
Rachel Sutton-Spence and Bencie Woll.
\newblock \emph{The Linguistics of {British} {Sign} {Language}: An Introduction}.
\newblock Cambridge University Press, 1999.

\bibitem[Saunders et~al.(2020)Saunders, Camgoz, and Bowden]{saunders2020progressive}
Ben Saunders, Necati~Cihan Camgoz, and Richard Bowden.
\newblock Progressive transformers for end-to-end sign language production.
\newblock In \emph{ECCV}, 2020.

\bibitem[Fang et~al.(2025)Fang, Chen, Wang, Zheng, Sui, and Tian]{fang2024signllm}
Sen Fang, Chen Chen, Lei Wang, Ce Zheng, Chunyu Sui, and Yapeng Tian.
\newblock {SignLLM}: Sign language production large language models.
\newblock In \emph{ICCVW}, 2025.

\bibitem[Low et~al.(2026)Low, Symeonidis-Herzig, Ivashechkin, Sincan, and Bowden]{low2026signspark}
Jianhe Low, Alexandre Symeonidis-Herzig, Maksym Ivashechkin, Ozge~Mercanoglu Sincan, and Richard Bowden.
\newblock {SignSparK}: Efficient multilingual sign language production via sparse keyframe learning.
\newblock In \emph{ECCV}, pages 648--670, 2026.

\bibitem[Stoll et~al.(2020)Stoll, Camgoz, Hadfield, and Bowden]{stoll2020text2sign}
Stephanie Stoll, Necati~Cihan Camgoz, Simon Hadfield, and Richard Bowden.
\newblock {Text2Sign}: Towards sign language production using neural machine translation and generative adversarial networks.
\newblock \emph{IJCV}, 128\penalty0 (4):\penalty0 891--908, 2020.

\bibitem[Wang et~al.(2025)Wang, Deng, Jiang, Yin, Shen, Cheng, Ge, Gan, and Gu]{wang2025signvip}
Cong Wang, Zexuan Deng, Zhiwei Jiang, Yafeng Yin, Fei Shen, Zifeng Cheng, Shiping Ge, Shiwei Gan, and Qing Gu.
\newblock Advanced sign language video generation with compressed and quantized multi-condition tokenization.
\newblock In \emph{NeurIPS}, 2025.

\bibitem[Fang et~al.(2026)Fang, Feng, Zhong, Zhang, and Metaxas]{fang2025stablesigner}
Sen Fang, Yalin Feng, Hongbin Zhong, Yanxin Zhang, and Dimitris~N. Metaxas.
\newblock {Stable Signer}: Hierarchical sign language generative model.
\newblock In \emph{ACL}, 2026.

\bibitem[Peebles and Xie(2023)]{peebles2023dit}
William Peebles and Saining Xie.
\newblock Scalable diffusion models with transformers.
\newblock In \emph{ICCV}, 2023.

\bibitem[HaCohen et~al.(2026)]{hacohen2026ltx2}
Yoav HaCohen et~al.
\newblock {LTX-2}: Efficient joint audio-visual foundation model.
\newblock \emph{arXiv preprint arXiv:2601.03233}, 2026.

\bibitem[Wu et~al.(2025)Wu, Siarohin, Menapace, Skorokhodov, Fang, Chordia, Gilitschenski, and Tulyakov]{wu2025mint}
Ziyi Wu, Aliaksandr Siarohin, Willi Menapace, Ivan Skorokhodov, Yuwei Fang, Varnith Chordia, Igor Gilitschenski, and Sergey Tulyakov.
\newblock Mind the time: Temporally-controlled multi-event video generation.
\newblock In \emph{CVPR}, 2025.

\bibitem[{Lightricks}(2026)]{lightricks2026ltx25}
{Lightricks}.
\newblock {LTX-2.5}.
\newblock \url{https://huggingface.co/Lightricks/LTX-2.5}, 2026.

\bibitem[V{\'e}lez et~al.(2025)V{\'e}lez, Polan{\'i}a, Yang, Zhang, Kabra, Arnab, and Sajjadi]{velez2025image2video}
Pedro V{\'e}lez, Luisa~F. Polan{\'i}a, Yi Yang, Chuhan Zhang, Rishabh Kabra, Anurag Arnab, and Mehdi S.~M. Sajjadi.
\newblock From image to video: An empirical study of diffusion representations.
\newblock In \emph{ICCV}, pages 16948--16958, 2025.

\bibitem[King et~al.(2026)King, Mahendran, Grimes, Kitashov, Elarabawy, Velez, Ovsjanikov, and P{\u{a}}tr{\u{a}}ucean]{king2026gen4u}
Michael King, Aravindh Mahendran, Matthew~Koichi Grimes, Fedor Kitashov, Adham Elarabawy, Pedro Velez, Maks Ovsjanikov, and Viorica P{\u{a}}tr{\u{a}}ucean.
\newblock {Gen4U}: Unifying video generation and understanding via diffusion.
\newblock \emph{arXiv preprint arXiv:2607.06856}, 2026.

\bibitem[Wong et~al.(2026)Wong, Jang, Momeni, Varol, and Zisserman]{wong2025signmatch}
Ryan Wong, Youngjoon Jang, Liliane Momeni, G{\"u}l Varol, and Andrew Zisserman.
\newblock {SignMatch}: Matching dictionary signs to continuous sign language video.
\newblock In \emph{BMVC}, 2026.

\bibitem[Sincan et~al.(2026)Sincan, Pelykh, Fish, Walsh, Low, Sahin, Ranum, Asasi, Emery, and Bowden]{sincan2026mtsurvey}
Ozge~Mercanoglu Sincan, Anton Pelykh, Edward Fish, Harry Walsh, Jianhe Low, Karahan Sahin, Oline Ranum, Sobhan Asasi, Steven Emery, and Richard Bowden.
\newblock Machine translation for sign languages.
\newblock \emph{Annual Review of Linguistics}, 13, 2026.

\bibitem[Saunders et~al.(2020)Saunders, Camgoz, and Bowden]{saunders2020adversarial}
Ben Saunders, Necati~Cihan Camgoz, and Richard Bowden.
\newblock Adversarial training for multi-channel sign language production.
\newblock In \emph{BMVC}, 2020.

\bibitem[Zelinka and Kanis(2020)]{zelinka2020neural}
Jan Zelinka and Jakub Kanis.
\newblock Neural sign language synthesis: Words are our glosses.
\newblock In \emph{WACV}, pages 3384--3392, 2020.

\bibitem[Saunders et~al.(2021{\natexlab{a}})Saunders, Camgoz, and Bowden]{saunders2021continuous}
Ben Saunders, Necati~Cihan Camgoz, and Richard Bowden.
\newblock Continuous {3D} multi-channel sign language production via progressive transformers and mixture density networks.
\newblock \emph{IJCV}, 129\penalty0 (7):\penalty0 2113--2135, 2021{\natexlab{a}}.

\bibitem[Saunders et~al.(2021{\natexlab{b}})Saunders, Camgoz, and Bowden]{saunders2021mixed}
Ben Saunders, Necati~Cihan Camgoz, and Richard Bowden.
\newblock Mixed {SIGNals}: Sign language production via a mixture of motion primitives.
\newblock In \emph{ICCV}, pages 1899--1909, 2021{\natexlab{b}}.

\bibitem[Huang et~al.(2021)Huang, Pan, Zhao, and Tian]{huang2021natea}
Wencan Huang, Wenwen Pan, Zhou Zhao, and Qi Tian.
\newblock Towards fast and high-quality sign language production.
\newblock In \emph{ACM MM}, pages 3172--3181, 2021.

\bibitem[Walsh et~al.(2024)Walsh, Ravanshad, Rahmani, and Bowden]{walsh2024datadriven}
Harry Walsh, Abolfazl Ravanshad, Mariam Rahmani, and Richard Bowden.
\newblock A data-driven representation for sign language production.
\newblock In \emph{FG}, pages 1--10, 2024.

\bibitem[Baltatzis et~al.(2024)Baltatzis, Potamias, Ververas, Sun, Deng, and Zafeiriou]{baltatzis2024nsa}
Vasileios Baltatzis, Rolandos~Alexandros Potamias, Evangelos Ververas, Guanxiong Sun, Jiankang Deng, and Stefanos Zafeiriou.
\newblock Neural sign actors: A diffusion model for {3D} sign language production from text.
\newblock In \emph{CVPR}, pages 1985--1995, 2024.

\bibitem[Xie et~al.(2024)Xie, Zhang, Peng, Tang, Du, and Li]{xie2024g2pddm}
Pan Xie, Qipeng Zhang, Taiying Peng, Hao Tang, Yao Du, and Zexian Li.
\newblock {G2P-DDM}: Generating sign pose sequence from gloss sequence with discrete diffusion model.
\newblock In \emph{AAAI}, pages 6234--6242, 2024.

\bibitem[Yin et~al.(2024)Yin, Li, Shen, Tang, and Zhuang]{yin2024t2sgpt}
Aoxiong Yin, Haoyuan Li, Kai Shen, Siliang Tang, and Yueting Zhuang.
\newblock {T2S-GPT}: Dynamic vector quantization for autoregressive sign language production from text.
\newblock In \emph{ACL}, pages 3345--3356, 2024.

\bibitem[Yu et~al.(2024)Yu, Huang, Cheng, and Birdal]{yu2024signavatars}
Zhengdi Yu, Shaoli Huang, Yongkang Cheng, and Tolga Birdal.
\newblock {SignAvatars}: A large-scale {3D} sign language holistic motion dataset and benchmark.
\newblock In \emph{ECCV}, pages 1--19, 2024.

\bibitem[Zuo et~al.(2024)Zuo, Wei, Chen, Mak, Yang, and Tong]{zuo2024spoken2sign}
Ronglai Zuo, Fangyun Wei, Zenggui Chen, Brian Mak, Jiaolong Yang, and Xin Tong.
\newblock A simple baseline for spoken language to sign language translation with {3D} avatars.
\newblock In \emph{ECCV}, pages 36--54, 2024.

\bibitem[Tang et~al.(2025)Tang, Xue, Wu, Wang, and Hong]{tang2025gcdm}
Shengeng Tang, Feng Xue, Jingjing Wu, Shuo Wang, and Richang Hong.
\newblock Gloss-driven conditional diffusion models for sign language production.
\newblock \emph{ACM TOMM}, 21\penalty0 (4):\penalty0 1--17, 2025.

\bibitem[Zuo et~al.(2025)Zuo, Potamias, Ververas, Deng, and Zafeiriou]{zuo2024soke}
Ronglai Zuo, Rolandos~Alexandros Potamias, Evangelos Ververas, Jiankang Deng, and Stefanos Zafeiriou.
\newblock Signs as tokens: A retrieval-enhanced multilingual sign language generator.
\newblock In \emph{ICCV}, pages 23806--23816, 2025.

\bibitem[Khan et~al.(2025)Khan, Wu, Tan, Ishi, and Nakadai]{khan2025signflow}
Nabeela Khan, Bowen Wu, Sihan Tan, Carlos~Toshinori Ishi, and Kazuhiro Nakadai.
\newblock {SignFlow}: End-to-end sign language generation for one-to-many modeling using conditional flow matching.
\newblock In \emph{ICMI}, 2025.

\bibitem[Bensabath et~al.(2026)Bensabath, Petrovich, and Varol]{bensabath2026handmdm}
L{\'e}ore Bensabath, Mathis Petrovich, and G{\"u}l Varol.
\newblock Text-driven {3D} hand motion generation from sign language data.
\newblock In \emph{CVPR}, pages 23095--23105, 2026.

\bibitem[Symeonidis-Herzig et~al.(2026)Symeonidis-Herzig, Low, Sincan, and Bowden]{symeonidisherzig2026m3t}
Alexandre Symeonidis-Herzig, Jianhe Low, Ozge~Mercanoglu Sincan, and Richard Bowden.
\newblock {M3T}: Discrete multi-modal motion tokens for sign language production.
\newblock In \emph{BMVC}, 2026.

\bibitem[Saunders et~al.(2020)Saunders, Camgoz, and Bowden]{saunders2020everybody}
Ben Saunders, Necati~Cihan Camgoz, and Richard Bowden.
\newblock Everybody sign now: Translating spoken language to photo realistic sign language video.
\newblock \emph{arXiv preprint arXiv:2011.09846}, 2020.

\bibitem[Saunders et~al.(2022)Saunders, Camgoz, and Bowden]{saunders2022signing}
Ben Saunders, Necati~Cihan Camgoz, and Richard Bowden.
\newblock Signing at scale: Learning to co-articulate signs for large-scale photo-realistic sign language production.
\newblock In \emph{CVPR}, pages 5131--5141, 2022.

\bibitem[Shi et~al.(2024)Shi, Hu, Shang, Feng, Liu, and Feng]{shi2024pgmm}
Tongkai Shi, Lianyu Hu, Fanhua Shang, Jichao Feng, Peidong Liu, and Wei Feng.
\newblock Pose-guided fine-grained sign language video generation.
\newblock In \emph{ECCV}, pages 392--409, 2024.

\bibitem[Zhang et~al.(2025)Zhang, Shalev-Arkushin, Baltatzis, Gillis, Laput, Kushalnagar, Quandt, Findlater, Bedri, and Lea]{zhang2025nonmanual}
Han Zhang, Rotem Shalev-Arkushin, Vasileios Baltatzis, Connor Gillis, Gierad Laput, Raja Kushalnagar, Lorna~C. Quandt, Leah Findlater, Abdelkareem Bedri, and Colin Lea.
\newblock Towards {AI}-driven sign language generation with non-manual markers.
\newblock In \emph{CHI}, pages 1--26, 2025.

\bibitem[Fang et~al.(2025)Fang, Sui, Zhou, Zhang, Zhong, Tian, and Chen]{fang2025signdiff}
Sen Fang, Chunyu Sui, Yanghao Zhou, Xuedong Zhang, Hongbin Zhong, Yapeng Tian, and Chen Chen.
\newblock {SignDiff}: Diffusion model for {American} {Sign} {Language} production.
\newblock In \emph{FG}, pages 1--11, 2025.

\bibitem[Pelykh et~al.(2026)Pelykh, Fish, Sincan, and Bowden]{pelykh2026signrefine}
Anton Pelykh, Edward Fish, Ozge~Mercanoglu Sincan, and Richard Bowden.
\newblock {SignRefine}: Adapting foundational video models for sign language generation.
\newblock In \emph{ECCV}, pages 167--186, 2026.

\bibitem[Suo et~al.(2024)Suo, Zheng, Wang, Zhang, and Yang]{suo2024stcnet}
Yucheng Suo, Zhedong Zheng, Xiaohan Wang, Bang Zhang, and Yi Yang.
\newblock Jointly harnessing prior structures and temporal consistency for sign language video generation.
\newblock \emph{ACM TOMM}, 20\penalty0 (6):\penalty0 1--18, 2024.

\bibitem[Xie et~al.(2024)Xie, Peng, Du, and Zhang]{xie2024lmt}
Pan Xie, Taiying Peng, Yao Du, and Qipeng Zhang.
\newblock Sign language production with latent motion transformer.
\newblock In \emph{WACV}, pages 3012--3022, 2024.

\bibitem[Zhang et~al.(2026)Zhang, Zhang, Wu, Tang, Song, He, Han, Yao, Wang, Chen, Chen, Huang, and Zhu]{zhang2026flashsign}
Liuzhou Zhang, Zeyu Zhang, Biao Wu, Luyao Tang, Zirui Song, Hongyang He, Renda Han, Guangzhen Yao, Huacan Wang, Ronghao Chen, Xiuying Chen, Guan Huang, and Zheng Zhu.
\newblock {FlashSign}: Pose-free guidance for efficient sign language video generation.
\newblock In \emph{ICME}, 2026.

\bibitem[Xia(2026)]{xia2026text2sign}
Ruize Xia.
\newblock {Text2Sign}: A single-{GPU} diffusion baseline for text-to-sign language video generation.
\newblock \emph{IEEE Access}, 14:\penalty0 64003--64017, 2026.

\bibitem[Qi et~al.(2024)Qi, Duan, Zhang, and Xu]{qi2024signgen}
Fan Qi, Yu Duan, Huaiwen Zhang, and Changsheng Xu.
\newblock {SignGen}: End-to-end sign language video generation with latent diffusion.
\newblock In \emph{ECCV}, pages 252--270, 2024.

\bibitem[Lee et~al.(2026)Lee, Nam, Moon, and Lee]{lee2026signer}
Taeryung Lee, Hyeongjin Nam, Gyeongsik Moon, and Kyoung~Mu Lee.
\newblock {SIGNER}: Temporally grounded sign language generation via time-resolved conditioning.
\newblock In \emph{ECCV}, pages 482--498, 2026.

\bibitem[Petrovich et~al.(2024)Petrovich, Litany, Iqbal, Black, Varol, Peng, and Rempe]{petrovich2024multitrack}
Mathis Petrovich, Or Litany, Umar Iqbal, Michael~J. Black, G{\"u}l Varol, Xue~Bin Peng, and Davis Rempe.
\newblock Multi-track timeline control for text-driven {3D} human motion generation.
\newblock In \emph{CVPRW}, pages 1911--1921, 2024.

\bibitem[Zhang et~al.(2026)Zhang, Muraleedharan, Akizhanov, Varol, Pizzati, and Laptev]{zhang2026streaming}
Yangsong Zhang, Anujith Muraleedharan, Rikhat Akizhanov, G{\"u}l Varol, Fabio Pizzati, and Ivan Laptev.
\newblock Streaming multi-track timeline control for {3D} human motion generation.
\newblock \emph{arXiv preprint arXiv:2610.03873}, 2026.

\bibitem[Liu et~al.(2022)Liu, Wu, Zhou, Du, Wu, Lin, and Liu]{liu2022angie}
Xian Liu, Qianyi Wu, Hang Zhou, Yuanqi Du, Wayne Wu, Dahua Lin, and Ziwei Liu.
\newblock Audio-driven co-speech gesture video generation.
\newblock In \emph{NeurIPS}, pages 21386--21399, 2022.

\bibitem[Corona et~al.(2025)Corona, Zanfir, Bazavan, Kolotouros, Alldieck, and Sminchisescu]{corona2025vlogger}
Enric Corona, Andrei Zanfir, Eduard~Gabriel Bazavan, Nikos Kolotouros, Thiemo Alldieck, and Cristian Sminchisescu.
\newblock {VLOGGER}: Multimodal diffusion for embodied avatar synthesis.
\newblock In \emph{CVPR}, pages 15896--15908, 2025.

\bibitem[Lin et~al.(2025)Lin, Jiang, Liang, Zhong, Yang, Zheng, and Zheng]{lin2025cyberhost}
Gaojie Lin, Jianwen Jiang, Chao Liang, Tianyun Zhong, Jiaqi Yang, Zerong Zheng, and Yanbo Zheng.
\newblock {CyberHost}: A one-stage diffusion framework for audio-driven talking body generation.
\newblock In \emph{ICLR}, 2025.

\bibitem[Meng et~al.(2025)Meng, Zhang, Li, and Ma]{meng2025echomimicv2}
Rang Meng, Xingyu Zhang, Yuming Li, and Chenguang Ma.
\newblock {EchoMimicV2}: Towards striking, simplified, and semi-body human animation.
\newblock In \emph{CVPR}, pages 5489--5498, 2025.

\bibitem[Lin et~al.(2025)Lin, Jiang, Yang, Zheng, Liang, Zhang, and Liu]{lin2025omnihuman}
Gaojie Lin, Jianwen Jiang, Jiaqi Yang, Zerong Zheng, Chao Liang, Yuan Zhang, and Jingtuo Liu.
\newblock {OmniHuman-1}: Rethinking the scaling-up of one-stage conditioned human animation models.
\newblock In \emph{ICCV}, pages 13848--13858, 2025.

\bibitem[Hegde et~al.(2026)Hegde, Prajwal, and Zisserman]{hegde2026grw}
Sindhu~B. Hegde, K~R Prajwal, and Andrew Zisserman.
\newblock Recognizing co-speech gestures in-the-wild.
\newblock In \emph{ECCV}, 2026.

\bibitem[Liu et~al.(2025)Liu, Ghaleb, {\"O}zyurek, and Yumak]{liu2025semges}
Lanmiao Liu, Esam Ghaleb, Asli {\"O}zyurek, and Zerrin Yumak.
\newblock {SemGes}: Semantics-aware co-speech gesture generation using semantic coherence and relevance learning.
\newblock In \emph{ICCV}, pages 13963--13973, 2025.

\bibitem[Bian et~al.(2026)Bian, Chen, Li, Zhi, Sang, Luo, and Xu]{bian2026vap}
Yuxuan Bian, Xin Chen, Zenan Li, Tiancheng Zhi, Shen Sang, Linjie Luo, and Qiang Xu.
\newblock {Video-As-Prompt}: Unified semantic control for video generation.
\newblock In \emph{ICLR}, 2026.

\bibitem[Camgoz et~al.(2018)Camgoz, Hadfield, Koller, Ney, and Bowden]{camgoz2018nslt}
Necati~Cihan Camgoz, Simon Hadfield, Oscar Koller, Hermann Ney, and Richard Bowden.
\newblock Neural sign language translation.
\newblock In \emph{CVPR}, pages 7784--7793, 2018.

\bibitem[Camgoz et~al.(2020)Camgoz, Koller, Hadfield, and Bowden]{camgoz2020slt}
Necati~Cihan Camgoz, Oscar Koller, Simon Hadfield, and Richard Bowden.
\newblock Sign language transformers: Joint end-to-end sign language recognition and translation.
\newblock In \emph{CVPR}, pages 10020--10030, 2020.

\bibitem[Zhou et~al.(2023)Zhou, Chen, Clap{\'e}s, Wan, Liang, Escalera, Lei, and Zhang]{zhou2023gfslt}
Benjia Zhou, Zhigang Chen, Albert Clap{\'e}s, Jun Wan, Yanyan Liang, Sergio Escalera, Zhen Lei, and Du Zhang.
\newblock Gloss-free sign language translation: Improving from visual-language pretraining.
\newblock In \emph{ICCV}, pages 20814--20824, 2023.

\bibitem[Wong et~al.(2024)Wong, Camgoz, and Bowden]{wong2024sign2gpt}
Ryan Wong, Necati~Cihan Camgoz, and Richard Bowden.
\newblock {Sign2GPT}: Leveraging large language models for gloss-free sign language translation.
\newblock In \emph{ICLR}, 2024.

\bibitem[Uthus et~al.(2023)Uthus, Tanzer, and Georg]{uthus2023youtubeasl}
David Uthus, Garrett Tanzer, and Manfred Georg.
\newblock {YouTube-ASL}: A large-scale, open-domain {American} {Sign} {Language}-{English} parallel corpus.
\newblock In \emph{NeurIPS}, 2023.

\bibitem[Tanzer and Zhang(2025)]{tanzer2024youtubesl25}
Garrett Tanzer and Biao Zhang.
\newblock {YouTube-SL-25}: A large-scale, open-domain multilingual sign language parallel corpus.
\newblock In \emph{ICLR}, 2025.

\bibitem[Zhang et~al.(2024)Zhang, Tanzer, and Firat]{zhang2024scalingslt}
Biao Zhang, Garrett Tanzer, and Orhan Firat.
\newblock Scaling sign language translation.
\newblock In \emph{NeurIPS}, pages 114018--114047, 2024.

\bibitem[Li et~al.(2025)Li, Zhou, Zhao, Wu, Hu, and Li]{li2025unisign}
Zecheng Li, Wengang Zhou, Weichao Zhao, Kepeng Wu, Hezhen Hu, and Houqiang Li.
\newblock {Uni-Sign}: Toward unified sign language understanding at scale.
\newblock In \emph{ICLR}, 2025.

\bibitem[Jang et~al.(2025{\natexlab{a}})Jang, Raajesh, Momeni, Varol, and Zisserman]{jang2025context}
Youngjoon Jang, Haran Raajesh, Liliane Momeni, G{\"u}l Varol, and Andrew Zisserman.
\newblock Lost in translation, found in context: Sign language translation with contextual cues.
\newblock In \emph{CVPR}, pages 8742--8752, 2025{\natexlab{a}}.

\bibitem[Jang et~al.(2025{\natexlab{b}})Jang, Momeni, Jiang, Chung, Varol, and Zisserman]{jang2025found}
Youngjoon Jang, Liliane Momeni, Zifan Jiang, Joon~Son Chung, G{\"u}l Varol, and Andrew Zisserman.
\newblock Lost in translation, found in embeddings: Sign language translation and alignment.
\newblock \emph{arXiv preprint arXiv:2512.08040}, 2025{\natexlab{b}}.

\bibitem[An et~al.(2026)An, Tan, Hwang, Nakadai, and Kawakami]{an2026signflip}
Zhaoyi An, Sihan Tan, Youngbae Hwang, Kazuhiro Nakadai, and Rei Kawakami.
\newblock {SignFLIP}: A unified model for sign language translation and generation via stage-wise alignment at scale.
\newblock In \emph{Findings of EMNLP}, pages 17562--17576, 2026.

\bibitem[Albanie et~al.(2020)Albanie, Varol, Momeni, Afouras, Chung, Fox, and Zisserman]{albanie2020bsl1k}
Samuel Albanie, G{\"u}l Varol, Liliane Momeni, Triantafyllos Afouras, Joon~Son Chung, Neil Fox, and Andrew Zisserman.
\newblock {BSL-1K}: Scaling up co-articulated sign language recognition using mouthing cues.
\newblock In \emph{ECCV}, 2020.

\bibitem[Varol et~al.(2021)Varol, Momeni, Albanie, Afouras, and Zisserman]{varol2021read}
G{\"u}l Varol, Liliane Momeni, Samuel Albanie, Triantafyllos Afouras, and Andrew Zisserman.
\newblock Read and attend: Temporal localisation in sign language videos.
\newblock In \emph{CVPR}, pages 16852--16861, 2021.

\bibitem[Momeni et~al.(2020)Momeni, Varol, Albanie, Afouras, and Zisserman]{momeni2020bsldict}
Liliane Momeni, G{\"u}l Varol, Samuel Albanie, Triantafyllos Afouras, and Andrew Zisserman.
\newblock Watch, read and lookup: Learning to spot signs from multiple supervisors.
\newblock In \emph{ACCV}, 2020.

\bibitem[Momeni et~al.(2022)Momeni, Bull, Prajwal, Albanie, Varol, and Zisserman]{momeni2022dense}
Liliane Momeni, Hannah Bull, K~R Prajwal, Samuel Albanie, G{\"u}l Varol, and Andrew Zisserman.
\newblock Automatic dense annotation of large-vocabulary sign language videos.
\newblock In \emph{ECCV}, pages 671--690, 2022.

\bibitem[Jiang et~al.(2026)Jiang, Jang, Momeni, Varol, Ebling, and Zisserman]{jiang2026segment}
Zifan Jiang, Youngjoon Jang, Liliane Momeni, G{\"u}l Varol, Sarah Ebling, and Andrew Zisserman.
\newblock Segment, embed, and align: A universal recipe for aligning subtitles to signing.
\newblock In \emph{ACL}, pages 30371--30384, 2026.

\bibitem[Gueuwou et~al.(2025)Gueuwou, Du, Shakhnarovich, Livescu, and Liu]{gueuwou2025shubert}
Shester Gueuwou, Xiaodan Du, Greg Shakhnarovich, Karen Livescu, and Alexander~H. Liu.
\newblock {SHuBERT}: Self-supervised sign language representation learning via multi-stream cluster prediction.
\newblock In \emph{ACL}, 2025.

\bibitem[Jiang et~al.(2024)Jiang, Sant, Moryossef, M{\"u}ller, Sennrich, and Ebling]{jiang2024signclip}
Zifan Jiang, Gerard Sant, Amit Moryossef, Mathias M{\"u}ller, Rico Sennrich, and Sarah Ebling.
\newblock {SignCLIP}: Connecting text and sign language by contrastive learning.
\newblock In \emph{EMNLP}, pages 9171--9193, 2024.

\bibitem[Baranchuk et~al.(2022)Baranchuk, Rubachev, Voynov, Khrulkov, and Babenko]{baranchuk2022label}
Dmitry Baranchuk, Ivan Rubachev, Andrey Voynov, Valentin Khrulkov, and Artem Babenko.
\newblock Label-efficient semantic segmentation with diffusion models.
\newblock In \emph{ICLR}, 2022.

\bibitem[Xiang et~al.(2023)Xiang, Yang, Huang, and Wang]{xiang2023ddae}
Weilai Xiang, Hongyu Yang, Di Huang, and Yunhong Wang.
\newblock Denoising diffusion autoencoders are unified self-supervised learners.
\newblock In \emph{ICCV}, 2023.

\bibitem[Tang et~al.(2023)Tang, Jia, Wang, Phoo, and Hariharan]{tang2023dift}
Luming Tang, Menglin Jia, Qianqian Wang, Cheng~Perng Phoo, and Bharath Hariharan.
\newblock Emergent correspondence from image diffusion.
\newblock In \emph{NeurIPS}, 2023.

\bibitem[Luo et~al.(2023)Luo, Dunlap, Park, Holynski, and Darrell]{luo2023hyperfeatures}
Grace Luo, Lisa Dunlap, Dong~Huk Park, Aleksander Holynski, and Trevor Darrell.
\newblock Diffusion hyperfeatures: Searching through time and space for semantic correspondence.
\newblock In \emph{NeurIPS}, 2023.

\bibitem[Akarken et~al.(2026)Akarken, Kupyn, and Rupprecht]{akarken2026mmdiff}
Yagmur Akarken, Orest Kupyn, and Christian Rupprecht.
\newblock {MMDiff}: Extending diffusion transformers for multi-modal generation.
\newblock In \emph{ECCV}, pages 269--287, 2026.

\bibitem[Stracke et~al.(2025)Stracke, Baumann, Bauer, Fundel, and Ommer]{stracke2025cleandift}
Nick Stracke, Stefan~Andreas Baumann, Kolja Bauer, Frank Fundel, and Bj{\"o}rn Ommer.
\newblock {CleanDIFT}: Diffusion features without noise.
\newblock In \emph{CVPR}, 2025.

\bibitem[Wang et~al.(2026)Wang, Zhang, Kabra, Uijlings, Waslander, Zisserman, Carreira, He, Andriluka, Bazavan, Zanfir, and Sminchisescu]{wang2026genception}
Letian Wang, Chuhan Zhang, Rishabh Kabra, Jasper Uijlings, Steven Waslander, Andrew Zisserman, Joao Carreira, Kaiming He, Misha Andriluka, Eduard~Gabriel Bazavan, Andrei Zanfir, and Cristian Sminchisescu.
\newblock Video generation models are general-purpose vision learners.
\newblock In \emph{ECCV}, pages 608--627, 2026.

\bibitem[Qin et~al.(2026)Qin, Gong, Qiao, Li, Xu, Pan, Qu, Tan, and Li]{qin2026univigu}
Luozheng Qin, Jia Gong, Qian Qiao, Tianjiao Li, Li Xu, Haoyu Pan, Chao Qu, Zhiyu Tan, and Hao Li.
\newblock {Uni-ViGU}: Towards unified video generation and understanding via a diffusion-based video generator.
\newblock \emph{arXiv preprint arXiv:2604.08121}, 2026.

\bibitem[Liu et~al.(2026)Liu, Wang, Li, Zhao, Cai, Jin, Liu, Liu, Huang, Pan, and Li]{liu2025aceegohand}
Yufei Liu, Xixi Wang, Hao Li, Ganlong Zhao, Kaitong Cai, Chengkai Jin, Chunxiao Liu, Jianbo Liu, Siyuan Huang, Xingang Pan, and Hongsheng Li.
\newblock {ACE-Ego-Hand}: Repurposing video diffusion models for occlusion-robust egocentric {3D} hand motion recovery.
\newblock \emph{arXiv preprint arXiv:2608.20308}, 2026.

\bibitem[Wang et~al.(2026)Wang, Jin, Liu, Ouyang, Wei, Zeng, Huang, Shen, and Pan]{wang2026vidihand}
Yuxi Wang, Chengkai Jin, Yufei Liu, Wenqi Ouyang, Tianyi Wei, Zhiwei Zeng, Siyuan Huang, Zhiqi Shen, and Xingang Pan.
\newblock The surprising effectiveness of video diffusion models for hand motion reconstruction.
\newblock \emph{arXiv preprint arXiv:2606.30308}, 2026.

\bibitem[Yang et~al.(2023)Yang, Nagrani, Seo, Miech, Pont-Tuset, Laptev, Sivic, and Schmid]{yang2023vid2seq}
Antoine Yang, Arsha Nagrani, Paul~Hongsuck Seo, Antoine Miech, Jordi Pont-Tuset, Ivan Laptev, Josef Sivic, and Cordelia Schmid.
\newblock {Vid2Seq}: Large-scale pretraining of a visual language model for dense video captioning.
\newblock In \emph{CVPR}, pages 10714--10726, 2023.

\bibitem[Xu et~al.(2026)Xu, Liberatori, Varol, and Rota]{xu2026densemotion}
Shiyao Xu, Benedetta Liberatori, G{\"u}l Varol, and Paolo Rota.
\newblock Dense motion captioning.
\newblock In \emph{3DV}, pages 1750--1759, 2026.

\bibitem[{Gemma Team}(2026)]{gemma4}
{Gemma Team}.
\newblock {Gemma}~4 technical report.
\newblock \emph{arXiv preprint arXiv:2607.02770}, 2026.

\bibitem[Kingma and Welling(2014)]{kingma2014vae}
Diederik~P. Kingma and Max Welling.
\newblock Auto-encoding variational {Bayes}.
\newblock In \emph{ICLR}, 2014.

\bibitem[Lipman et~al.(2023)Lipman, Chen, Ben-Hamu, Nickel, and Le]{lipman2023flow}
Yaron Lipman, Ricky T.~Q. Chen, Heli Ben-Hamu, Maximilian Nickel, and Matt Le.
\newblock Flow matching for generative modeling.
\newblock In \emph{ICLR}, 2023.

\bibitem[Liu et~al.(2023)Liu, Gong, and Liu]{liu2023rectified}
Xingchao Liu, Chengyue Gong, and Qiang Liu.
\newblock Flow straight and fast: Learning to generate and transfer data with rectified flow.
\newblock In \emph{ICLR}, 2023.

\bibitem[Su et~al.(2024)Su, Ahmed, Lu, Pan, Bo, and Liu]{su2024rope}
Jianlin Su, Murtadha Ahmed, Yu Lu, Shengfeng Pan, Wen Bo, and Yunfeng Liu.
\newblock {RoFormer}: Enhanced transformer with rotary position embedding.
\newblock \emph{Neurocomputing}, 568:\penalty0 127063, 2024.

\bibitem[Tan et~al.(2025)Tan, Liu, Yang, Xue, and Wang]{tan2025ominicontrol}
Zhenxiong Tan, Songhua Liu, Xingyi Yang, Qiaochu Xue, and Xinchao Wang.
\newblock {OminiControl}: Minimal and universal control for diffusion transformer.
\newblock In \emph{ICCV}, pages 14940--14950, 2025.

\bibitem[Zhong et~al.(2023)Zhong, Cao, Ji, Zheng, and Sato]{zhong2023bit}
Zhihang Zhong, Mingdeng Cao, Xiang Ji, Yinqiang Zheng, and Imari Sato.
\newblock Blur interpolation transformer for real-world motion from blur.
\newblock In \emph{CVPR}, 2023.

\bibitem[Khirodkar et~al.(2026)Khirodkar, Wen, Martinez, Dong, Su, and Saito]{khirodkar2026sapiens2}
Rawal Khirodkar, He Wen, Julieta Martinez, Yuan Dong, Zhaoen Su, and Shunsuke Saito.
\newblock {Sapiens2}.
\newblock In \emph{ICLR}, 2026.

\bibitem[Hu et~al.(2022)Hu, Shen, Wallis, Allen-Zhu, Li, Wang, Wang, and Chen]{hu2022lora}
Edward~J. Hu, Yelong Shen, Phillip Wallis, Zeyuan Allen-Zhu, Yuanzhi Li, Shean Wang, Lu Wang, and Weizhu Chen.
\newblock {LoRA}: Low-rank adaptation of large language models.
\newblock In \emph{ICLR}, 2022.

\bibitem[Liu et~al.(2024)Liu, Wang, Yin, Molchanov, Wang, Cheng, and Chen]{liu2024dora}
Shih-Yang Liu, Chien-Yi Wang, Hongxu Yin, Pavlo Molchanov, Yu-Chiang~Frank Wang, Kwang-Ting Cheng, and Min-Hung Chen.
\newblock {DoRA}: Weight-decomposed low-rank adaptation.
\newblock In \emph{ICML}, 2024.

\bibitem[Jordan et~al.(2024)Jordan, Jin, Boza, You, Cesista, Newhouse, and Bernstein]{jordan2024muon}
Keller Jordan, Yuchen Jin, Vlado Boza, Jiacheng You, Franz Cesista, Laker Newhouse, and Jeremy Bernstein.
\newblock {Muon}: An optimizer for hidden layers in neural networks.
\newblock \url{https://kellerjordan.github.io/posts/muon/}, 2024.

\bibitem[Liu et~al.(2025)]{liu2025muonscalable}
Jingyuan Liu et~al.
\newblock {Muon} is scalable for {LLM} training.
\newblock \emph{arXiv preprint arXiv:2502.16982}, 2025.

\bibitem[Qiu et~al.(2024)Qiu, Xia, Zhang, He, Wang, Shan, and Liu]{qiu2024freenoise}
Haonan Qiu, Menghan Xia, Yong Zhang, Yingqing He, Xintao Wang, Ying Shan, and Ziwei Liu.
\newblock {FreeNoise}: Tuning-free longer video diffusion via noise rescheduling.
\newblock In \emph{ICLR}, 2024.

\bibitem[Cheng et~al.(2025)Cheng, Lin, Liu, Xia, Hu, Ma, Du, and Pan]{cheng2025dawn}
Hanbo Cheng, Limin Lin, Chenyu Liu, Pengcheng Xia, Pengfei Hu, Jiefeng Ma, Jun Du, and Jia Pan.
\newblock {DAWN}: Dynamic frame avatar with non-autoregressive diffusion framework for talking head video generation.
\newblock In \emph{ICLR}, 2025.

\bibitem[Peters et~al.(2018)Peters, Neumann, Iyyer, Gardner, Clark, Lee, and Zettlemoyer]{peters2018elmo}
Matthew~E. Peters, Mark Neumann, Mohit Iyyer, Matt Gardner, Christopher Clark, Kenton Lee, and Luke Zettlemoyer.
\newblock Deep contextualized word representations.
\newblock In \emph{NAACL}, 2018.

\bibitem[Yang et~al.(2021)Yang, Chi, Chuang, Lai, Lakhotia, Lin, Liu, Shi, Chang, Lin, Huang, Tseng, Lee, Liu, Huang, Dong, Li, Watanabe, Mohamed, and Lee]{yang2021superb}
Shu-wen Yang, Po-Han Chi, Yung-Sung Chuang, Cheng-I~Jeff Lai, Kushal Lakhotia, Yist~Y. Lin, Andy~T. Liu, Jiatong Shi, Xuankai Chang, Guan-Ting Lin, Tzu-Hsien Huang, Wei-Cheng Tseng, Ko-tik Lee, Da-Rong Liu, Zili Huang, Shuyan Dong, Shang-Wen Li, Shinji Watanabe, Abdelrahman Mohamed, and Hung-yi Lee.
\newblock {SUPERB}: Speech processing universal performance benchmark.
\newblock In \emph{Interspeech}, 2021.

\bibitem[Vaswani et~al.(2017)Vaswani, Shazeer, Parmar, Uszkoreit, Jones, Gomez, Kaiser, and Polosukhin]{vaswani2017attention}
Ashish Vaswani, Noam Shazeer, Niki Parmar, Jakob Uszkoreit, Llion Jones, Aidan~N. Gomez, {\L}ukasz Kaiser, and Illia Polosukhin.
\newblock Attention is all you need.
\newblock In \emph{NeurIPS}, 2017.

\bibitem[Loshchilov and Hutter(2019)]{loshchilov2019adamw}
Ilya Loshchilov and Frank Hutter.
\newblock Decoupled weight decay regularization.
\newblock In \emph{ICLR}, 2019.

\bibitem[Qiu et~al.(2025)Qiu, Gu, Li, Zuo, Shen, Zhang, Qiu, Yuan, Chen, Dong, and Bo]{qiu2025lhm}
Lingteng Qiu, Xiaodong Gu, Peihao Li, Qi Zuo, Weichao Shen, Junfei Zhang, Kejie Qiu, Weihao Yuan, Guanying Chen, Zilong Dong, and Liefeng Bo.
\newblock {LHM}: Large animatable human reconstruction model for single image to {3D} in seconds.
\newblock In \emph{ICCV}, pages 14184--14194, 2025.

\bibitem[Duarte et~al.(2021)Duarte, Palaskar, Ventura, Ghadiyaram, DeHaan, Metze, Torres, and Gir{\'o}-i Nieto]{duarte2021how2sign}
Amanda Duarte, Shruti Palaskar, Lucas Ventura, Deepti Ghadiyaram, Kenneth DeHaan, Florian Metze, Jordi Torres, and Xavier Gir{\'o}-i Nieto.
\newblock {How2Sign}: A large-scale multimodal dataset for continuous {American} {Sign} {Language}.
\newblock In \emph{CVPR}, 2021.

\bibitem[Jiang et~al.(2025)Jiang, Leong, Moryossef, Cory, Ivashechkin, Tarigopula, Zhang, G{\"o}hring, Rios, Sennrich, and Ebling]{jiang2025meaningful}
Zifan Jiang, Colin Leong, Amit Moryossef, Oliver Cory, Maksym Ivashechkin, Neha Tarigopula, Biao Zhang, Anne G{\"o}hring, Annette Rios, Rico Sennrich, and Sarah Ebling.
\newblock Meaningful pose-based sign language evaluation.
\newblock In \emph{WMT}, pages 64--80, 2025.

\bibitem[Ma et~al.(2023)Ma, Haliassos, Fernandez-Lopez, Chen, Petridis, and Pantic]{ma2023autoavsr}
Pingchuan Ma, Alexandros Haliassos, Adriana Fernandez-Lopez, Honglie Chen, Stavros Petridis, and Maja Pantic.
\newblock Auto-{AVSR}: Audio-visual speech recognition with automatic labels.
\newblock In \emph{ICASSP}, 2023.

\bibitem[Huang et~al.(2024)Huang, He, Yu, Zhang, Si, Jiang, Zhang, Wu, Jin, Chanpaisit, Wang, Chen, Wang, Lin, Qiao, and Liu]{huang2024vbench}
Ziqi Huang, Yinan He, Jiashuo Yu, Fan Zhang, Chenyang Si, Yuming Jiang, Yuanhan Zhang, Tianxing Wu, Qingyang Jin, Nattapol Chanpaisit, Yaohui Wang, Xinyuan Chen, Limin Wang, Dahua Lin, Yu Qiao, and Ziwei Liu.
\newblock {VBench}: Comprehensive benchmark suite for video generative models.
\newblock In \emph{CVPR}, 2024.

\bibitem[Zheng et~al.(2025)Zheng, Huang, Liu, Zou, He, Zhang, Gu, Zhang, He, Zheng, Qiao, and Liu]{zheng2025vbench2}
Dian Zheng, Ziqi Huang, Hongbo Liu, Kai Zou, Yinan He, Fan Zhang, Lulu Gu, Yuanhan Zhang, Jingwen He, Wei-Shi Zheng, Yu Qiao, and Ziwei Liu.
\newblock {VBench-2.0}: Advancing video generation benchmark suite for intrinsic faithfulness.
\newblock \emph{arXiv preprint arXiv:2503.21755}, 2025.

\bibitem[Mur-Labadia et~al.(2026)Mur-Labadia, Muckley, Bar, Assran, Sinha, Rabbat, LeCun, and Ballas]{murlabadia2026vjepa21}
Lorenzo Mur-Labadia, Matthew Muckley, Amir Bar, Mido Assran, Koustuv Sinha, Mike Rabbat, Yann LeCun, and Nicolas Ballas.
\newblock {V-JEPA}~2.1: Unlocking dense features in video self-supervised learning.
\newblock In \emph{ECCV}, pages 671--689, 2026.

\bibitem[Potamias et~al.(2025)Potamias, Zhang, Deng, and Zafeiriou]{potamias2025wilor}
Rolandos~Alexandros Potamias, Jinglei Zhang, Jiankang Deng, and Stefanos Zafeiriou.
\newblock {WiLoR}: End-to-end {3D} hand localization and reconstruction in-the-wild.
\newblock In \emph{CVPR}, 2025.

\bibitem[Romero et~al.(2017)Romero, Tzionas, and Black]{romero2017mano}
Javier Romero, Dimitrios Tzionas, and Michael~J. Black.
\newblock Embodied hands: Modeling and capturing hands and bodies together.
\newblock \emph{ACM TOG}, 36\penalty0 (6):\penalty0 245:1--245:17, 2017.

\bibitem[Robinson et~al.(2026)Robinson, Robicheaux, Popov, Ramanan, and Peri]{robinson2025rfdetr}
Isaac Robinson, Peter Robicheaux, Matvei Popov, Deva Ramanan, and Neehar Peri.
\newblock {RF-DETR}: Neural architecture search for real-time detection transformers.
\newblock In \emph{ICLR}, 2026.

\bibitem[Sim{\'e}oni et~al.(2026)]{simeoni2025dinov3}
Oriane Sim{\'e}oni et~al.
\newblock {DINOv3}.
\newblock \emph{TMLR}, 2026.

\bibitem[S{\'a}r{\'a}ndi and Pons-Moll(2024)]{sarandi2024nlf}
Istv{\'a}n S{\'a}r{\'a}ndi and Gerard Pons-Moll.
\newblock Neural localizer fields for continuous {3D} human pose and shape estimation.
\newblock In \emph{NeurIPS}, 2024.

\bibitem[Kerbl et~al.(2023)Kerbl, Kopanas, Leimk{\"u}hler, and Drettakis]{kerbl2023gaussian}
Bernhard Kerbl, Georgios Kopanas, Thomas Leimk{\"u}hler, and George Drettakis.
\newblock {3D} {G}aussian splatting for real-time radiance field rendering.
\newblock \emph{ACM TOG}, 42\penalty0 (4), 2023.

\bibitem[Pavlakos et~al.(2019)Pavlakos, Choutas, Ghorbani, Bolkart, Osman, Tzionas, and Black]{pavlakos2019smplx}
Georgios Pavlakos, Vasileios Choutas, Nima Ghorbani, Timo Bolkart, Ahmed A.~A. Osman, Dimitrios Tzionas, and Michael~J. Black.
\newblock Expressive body capture: {3D} hands, face, and body from a single image.
\newblock In \emph{CVPR}, 2019.

\bibitem[Forte et~al.(2023)Forte, Kulits, Huang, Choutas, Tzionas, Kuchenbecker, and Black]{forte2023sgnify}
Maria-Paola Forte, Peter Kulits, Chun-Hao Huang, Vasileios Choutas, Dimitrios Tzionas, Katherine~J. Kuchenbecker, and Michael~J. Black.
\newblock Reconstructing signing avatars from video using linguistic priors.
\newblock In \emph{CVPR}, 2023.

\bibitem[{Qwen Team}(2026)]{qwen35}
{Qwen Team}.
\newblock {Qwen3.5}: Towards native multimodal agents.
\newblock \url{https://qwen.ai/blog?id=qwen3.5}, 2026.

\bibitem[Miller(1995)]{miller1995wordnet}
George~A. Miller.
\newblock {WordNet}: A lexical database for {English}.
\newblock \emph{Commun. ACM}, 38\penalty0 (11):\penalty0 39--41, 1995.

\bibitem[Zhang et~al.(2025)Zhang, Li, Long, Zhang, Lin, Yang, Xie, Yang, Liu, Lin, Huang, and Zhou]{zhang2025qwen3embedding}
Yanzhao Zhang, Mingxin Li, Dingkun Long, Xin Zhang, Huan Lin, Baosong Yang, Pengjun Xie, An Yang, Dayiheng Liu, Junyang Lin, Fei Huang, and Jingren Zhou.
\newblock {Qwen3 Embedding}: Advancing text embedding and reranking through foundation models.
\newblock \emph{arXiv preprint arXiv:2506.05176}, 2025.

\bibitem[Huang et~al.(2022)Huang, Zhang, Heng, Shi, and Zhou]{huang2022rife}
Zhewei Huang, Tianyuan Zhang, Wen Heng, Boxin Shi, and Shuchang Zhou.
\newblock Real-time intermediate flow estimation for video frame interpolation.
\newblock In \emph{ECCV}, 2022.

\end{thebibliography}
}

\clearpage
\appendix
\nocite{robinson2025rfdetr,simeoni2025dinov3,sarandi2024nlf,kerbl2023gaussian,pavlakos2019smplx,forte2023sgnify,qwen35,miller1995wordnet,zhang2025qwen3embedding,huang2022rife}
\onecolumn
{\centering\Large\textbf{\thetitle}\\\vspace{0.5em}Appendix\\\vspace{1.0em}}

\makeatletter
\def\supptocnumber#1{\hb@xt@\@tempdima{\hfil#1\hskip1em}}
\renewcommand*\l@subsection[2]{{\let\numberline\supptocnumber\@dottedtocline{2}{1.5em}{2.9em}{#1}{#2}}}
\patchcmd{\l@section}{1.0em}{0.35em}{}{}%
\makeatother
\addtocontents{toc}{\protect\supptocstart}
\let\supptocline\contentsline
\def\supptocstart{\global\let\contentsline\supptocline}
\renewcommand{\contentsline}[4]{}
{\small\tableofcontents}
\twocolumn
\counterwithin{table}{section}\counterwithin{figure}{section}
\renewcommand{\thetable}{\thesection\arabic{table}}\renewcommand{\thefigure}{\thesection\arabic{figure}}

\section{Specifying the Production Sequence}
\label{app:t2g}

\begin{figure*}[t]
  \centering
  \includegraphics[width=\linewidth]{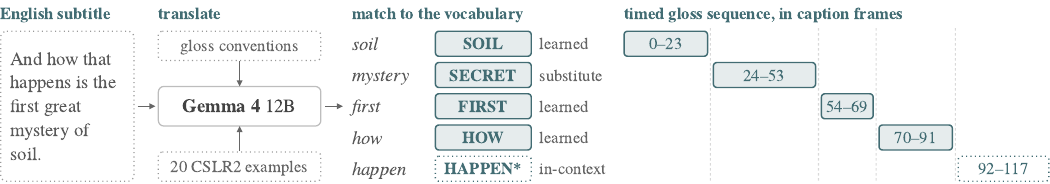}
  \caption{\textbf{From English to a timed gloss sequence.} An English test subtitle of the \cslr annotations.
    \gemma translates the subtitle into gloss words, prompted with the gloss conventions and the 20 most similar
    pairs of the \cslr annotations.
    Each word becomes a learned sign (\sgn{soil}, \sgn{first}, \sgn{how}), a substitute sign (\textit{mystery} is signed
    \sgn{secret}) or a sign shown by an in-context clip (\sgn{happen}$^*$, starred and dotted), and is also mouthed.
    Each sign takes its gloss group's median \signmatch duration, and the signs run back to back, in caption frames
    (after the $2\times$ slow motion).}
  \label{fig:t2g}
\end{figure*}

The generator is conditioned on a timed gloss sequence $\plan$, written into the caption (\cref{sec:method:plans}).
This section gives the caption format (\cref{app:captions}) and then builds $\plan$ from English text in three steps
(\cref{fig:t2g}).
A frozen language model translates each subtitle into gloss words (\cref{app:t2g:translate}), each word is mapped to a
vocabulary sign or to an in-context clip (\cref{app:t2g:match}), and each sign is given a duration
(\cref{app:t2g:timing}).
No step is trained, and nothing is taken from the test episodes.
\Gls{asl} follows the same steps (\cref{app:t2g:asl}).

\subsection{Caption templates}
\label{app:captions}

Captions are plain text, encoded once by the \gemma text encoder of \ltx and stored with the clip.
The \visual line opens with a fixed preamble that names the language, followed by one clause per sign, and the \speech
line has one clause per mouthed word.
Frame numbers are inclusive, counted from the clip's first frame, and in output frames (after the $2\times$
interpolation).
In half of the clips the gloss and mouthing clauses are in time order and in the other half shuffled,
so the generator cannot rely on their order for timing.

\begin{quote}\small\ttfamily
[VISUAL]: A sign language interpreter stands forward-facing, centred against a plain studio backdrop, and signs
continuously in British Sign Language with clear gestures, mouthing and a professional facial expression. Between frames
8 and 43, the interpreter performs the gloss "milk". Between frames 56 and 79, the interpreter performs the gloss "boat".\\
{[SPEECH]}: Between frames 18 and 36, say "milk". Between frames 60 and 77, say "boat".\\
{[SOUNDS]}: None.\\
{[TEXT]}: None.
\end{quote}

\noindent A sign that starts and ends on the same frame is written ``At frame $s$''.
A clip without a mouthing label gets ``The interpreter produces clear mouthing throughout.'' as its \speech line.

\paragraph{In-context caption.}
When a sign is shown by an in-context clip, its clause names no gloss. The preamble gains ``The interpreter follows the
hand movements of the reference clips shown below, keeping their own appearance and framing.'' and the clause becomes
``Between frames 8 and 43, the interpreter performs the sign shown in the reference at that moment.''
In training only the extra spottings of a clip are shown in context, never its target spottings, and an auxiliary
spotting appears only in this form.
\paragraph{Caption shift.}
Three quarters of the clips store their caption shifted, with every frame number moved by a per-clip
$\shift \in \{8, 16, \ldots, 640\}$, so an 81-frame clip can reach frame 720, and training moves the time positions of
the latent frames by the same amount (\cref{sec:method:inference}).
The shift is drawn in preprocessing, so each clip stores at most two captions, the plain one and the in-context one,
both shifted or both not.

\subsection{Text to gloss}
\label{app:t2g:translate}

\paragraph{Data.}
The manual \cslr annotations~\cite{raude2024cslr2} label the signs of 55 \bobsl episodes with English words and assign each sign to the
subtitle it interprets.
A subtitle and the words of its signs, in signing order, form one pair.
The 2{,}556 pairs of the training and validation episodes form the example pool.
The test set holds the 4{,}293 rows of test subtitles that carry no annotator flag (such as \texttt{[NOT-SIGNED]}),
4{,}274 subtitles once the 19 listed twice are removed.
Back-translation (\cref{app:eval:bt}) generates each of these subtitles once.
Translation is scored once per distinct pair of subtitle text and human glosses, 4{,}258 pairs, since some short
subtitles recur with the same glosses.

\paragraph{In-context translation.}
\gemma 12B-it~\cite{gemma4}, frozen, translates one subtitle per prompt.
The prompt states the gloss conventions of the \cslr annotations. Each sign is written as one lower-case English word in signing order,
function words are usually dropped, topics come first, questions and negation come last, one sign can cover several
English words, and names are written as the word itself.
It then lists the 20 pool pairs whose subtitles are most similar to the one being translated, by \gls{tfidf} over word
unigrams and bigrams, with the most similar last. A pool subtitle identical to it is never shown.
Decoding is greedy, and the first line of the output is the gloss sequence, still without timing.

\paragraph{Evaluation.}
The reference glosses are sparse, and BLEU-4 is about 2 for every system, so we score in two other ways
(\cref{tab:t2g}).
Gloss-group F1 maps each word of the translation and of the reference to the gloss groups whose gloss or member words
share its stem, and counts one-to-one matches. Words with no gloss group, 26\% of the reference words, are ignored.
The meaning score asks a judge from another model family, Qwen3.5-9B~\cite{qwen35} without reasoning, how much of the
subtitle's meaning the gloss sequence conveys, on a scale from 1 to 5.
The score is the expected rating under the judge's probabilities for the five digits.
Copying the English subtitle is the ceiling by design (4.76), and pairing glosses with another subtitle gives chance
(1.82).
In context, \gemma conveys more of the meaning than the same model fine-tuned on the pool with
\gls{lora}~\cite{hu2022lora} (rank 16, 3 epochs), by 0.363 (paired bootstrap 95\% interval 0.345 to 0.383), at the
same gloss-group F1.
The human gloss scores lower than both, since it records what the interpreter signed, which often departs from the
subtitle's wording.

\begin{table}[t]
  \centering
  \small
  \begin{tabular}{@{}lcc@{}}
    \toprule
    Gloss source & Gloss-group F1\hibetter & Meaning\hibetter \\
    \midrule
    \chancerow Shuffled (chance) & -- & 1.82 \\
    Human annotation (\cslr) & -- & 3.36 \\
    English content words & 29.1 & 4.06 \\
    \gemma, \acrshort{lora} fine-tuned & 32.6 & 3.82 \\
    \gemma, in context (ours) & \textbf{32.8} & \textbf{4.18} \\
    \bottomrule
  \end{tabular}
  \caption{\textbf{Text to gloss} on 4{,}258 test pairs of the \cslr annotations. Gloss-group F1 against the human annotation, in \%;
    meaning from 1 to 5, judged by Qwen3.5-9B.
    The shuffled row pairs the \acrshort{lora} glosses with other subtitles.}
  \label{tab:t2g}
\end{table}

\subsection{Gloss to vocabulary}
\label{app:t2g:match}

Each gloss word is mapped to one gloss group or to none, and is also kept as the mouthing of its sign.
The mouthing keeps distinctions that the gloss group loses, since a gloss group joins the dictionary glosses of one
sign form (\cref{app:data:vocab}). For example, \textit{vehicle} and \textit{driver} both map to \sgn{car} and differ
only on the mouth.
Before matching, a word is lower-cased, quotes and edge punctuation are removed, digits are written as words, and
fingerspelled fragments (single or doubled letters) are dropped.
Three rules, tried in order, give a first guess, the \emph{rule pick}. \gemma then chooses in context among the rule
pick and a few other candidates.

\paragraph{Co-occurrence.}
Over the 995{,}578 sign-aligned subtitles of the \bobsl training episodes without \cslr annotations, we count how often each gloss
group is spotted by \signmatch~\cite{wong2025signmatch} (score at least 0.6) during the subtitles that contain the word.
A word maps to the gloss group that accompanies it most often, if that gloss group is far more frequent in the word's
subtitles than overall.
This rule finds signs whose gloss differs from the word (\textit{lorry} $\to$ \sgn{car}, \textit{planet} $\to$
\sgn{world}).
Number words skip it, because they co-occur with the signs around them (ages co-occur with \sgn{young}).

\paragraph{Dictionary and gloss.}
Otherwise, the word maps to a gloss group with a member gloss equal to the word or to one of its
WordNet~\cite{miller1995wordnet} lemmas, and if several qualify, to the one with the most \signmatch spottings.
Otherwise, a word equal to a gloss group's gloss maps to that gloss group.

\paragraph{Choice in context.}
The rules ignore the subtitle, so a word always maps to the same gloss group, even one that suits only another of its
meanings or merely co-occurs with it (\textit{passenger} $\to$ \sgn{boat}).
We therefore add up to seven candidates to the rule pick, namely the gloss groups named by the word, those with a member
gloss equal to it, those that co-occur with it most, those of its dictionary synonyms and its substitutes (below).
\gemma is shown the subtitle, the gloss sequence, the word and each candidate with its gloss, its member words and
three \bobsl subtitles during which it was spotted, and we take its probabilities for the option letters, \emph{none}
included.
The gloss group named by the word is kept, or else the rule pick, unless \gemma all but rules it out, in which case
the word takes \gemma's most probable option, which may be none.
A content word for which \gemma chooses none is dropped.

\paragraph{Evaluation.}
On the training episodes with \cslr annotations, a manually annotated sign that holds the centre of a confident \signmatch spotting
gives a silver pair of word and gloss group, 1{,}199 pairs in total.
The rules answer 97\% of them and are correct for 76.6\%, against 54.1\% for matching glosses alone and 61.1\% for
glosses and member words.
On the 683 pairs that are seen at least twice and are the majority for their word, they are correct for 88.7\%.
Most errors pick a gloss group of near-identical meaning, such as \sgn{small} for \sgn{little}.
We check the choice in context on 50 words of 300 random test subtitles where it differs from the rules, judged blind
by a language model (not a signer).
The choice in context is acceptable for 43 and the rules for 21 (exact McNemar $p<0.001$). Most gains leave out a sign
that the rules force.

\paragraph{Words without a gloss group.}
Pronouns and function words with no gloss group are dropped.
Names, detected as capitalised mid-sentence or unknown to WordNet, are dropped.
A word with a clip of its sign is shown by an in-context clip (\cref{sec:method:oov}), the most confident \signmatch
spotting of the word in a \bobsl training subtitle that contains it, or its \bsldict~\cite{momeni2020bsldict} entry if there is none. A word
for which neither is found is left out.
Every other word is a content word and is given a substitute sign.

\paragraph{Substitute signs.}
A content word is signed with a vocabulary sign of the same or a more general meaning, while the word itself is mouthed
(\textit{lioness} $\to$ \sgn{animal}).
A sign that is only associated with the word (\textit{hunter} $\to$ \sgn{forest}) would change the meaning.
A text embedder, Qwen3-Embedding-0.6B~\cite{zhang2025qwen3embedding}, retrieves the ten gloss groups whose gloss and
member words lie nearest to the word, and \gemma, shown this rule and the ten candidates, picks one of them or none.
A word with none is dropped.
Substitutes depend on the word alone, so they are computed once, offline.
On 50 random content words, judged by a language model (not a signer), 52\% of the substitutes are acceptable, against
26\% for the nearest gloss group alone and 18\% for following WordNet synonyms and hypernyms.

\paragraph{Coverage.}
Of the 26{,}244 gloss words of the test translations, 77.6\% map to a gloss group, 12.1\% are shown in context and
10.3\% are dropped, about half of them names.

\subsection{Timing}
\label{app:t2g:timing}

Each sign lasts the median duration of its gloss group's \signmatch spottings in the training clips (455{,}721
spottings), so the durations match those of the timed gloss sequences the generator was trained on.
The medians range from 0.28\,s (\sgn{have}) to 1.12\,s (\sgn{truly}), and the middle 80\% lie between 0.40 and
0.68\,s.
A sign shown in context takes the median duration of its word's spottings, or 0.48\,s, the median over all spottings,
if the word has none.
The signs follow each other back to back, each starting on the frame after the previous one ends, and each mouthing
spans its sign.
Durations are converted to caption frames at 50\,fps, the frame rate after slow motion.
A timed gloss sequence longer than one clip is generated in long form (\cref{app:longform}). The few that would exceed
721 frames have every sign shortened by one common factor of at least 0.8, or are split into consecutive videos.

\paragraph{No fitted durations or pauses.}
In the \cslr annotations, the median slot length of each gloss group predicts a sign's slot barely better than one constant for all
signs (mean absolute error 0.253 against 0.258\,s), because the duration of a sign varies more between its occurrences
than between signs.
The annotated slots also leave no gaps within a subtitle.
On body pose tracks of the 55 annotated episodes, interpreters lower their hands in 0.7\% of frames (median episode).
They pause by holding the hands still, on average 0.76 times per subtitle for a median of 0.20\,s, and between
subtitles the median gap from the last sign to the next is 0.64\,s.
We therefore add no pauses. In back-translation each video covers one subtitle, so pauses between subtitles do not arise.

\subsection{American Sign Language}
\label{app:t2g:asl}

The How2Sign~\cite{duarte2021how2sign} test sentences of \cref{tab:backtranslation} go through the same three steps
with \gls{asl} resources.
We have no human \gls{asl} glosses of English sentences, so \gemma translates without examples.
Co-occurrence is counted on the \gls{asl} training captions of \ytsl~\cite{tanzer2024youtubesl25}, and dictionary synonyms come from the keywords of
the \gls{asl} dictionaries.
There are no substitute signs, so a content word with no gloss group and no clip is dropped.
In-context clips are \ytsl training spottings, or an \gls{asl} dictionary entry where no spotting is found, and each
sign shown in context takes the median duration over all spottings.

\section{Video Generator}
\label{app:training}

This section details the video generator of \cref{sec:production:generator}.
It states where the conditions sit among the latent cells and how each training stage places them
(\cref{app:training:positions}), which latent cells the generator attends to and trains on (\cref{app:training:bgdrop}),
and how it generates a video and at what cost (\cref{app:training:inference}).
The generator is trained in two stages (\cref{sec:method:training}). Stage 1 trains on \gls{bsl} alone, and stage 2
continues on \gls{bsl} and \gls{asl} with captions shifted in time.
\Cref{app:training:hparams} gives both in full.

\subsection{Conditions}
\label{app:training:positions}

\paragraph{Positions.}
Each latent cell takes as its rotary position the centre of the pixel interval it covers, in seconds on the time axis
and in pixels on the two spatial axes.
With caption shift (\cref{app:longform:shift}), stage 2 trains on frames up to frame 720, 14.4\,s of signing at real speed.
In-context clips sit one frame height below the generated clip, at the time of their sign.

\paragraph{Condition cells.}
Frame 0, the reference image and the in-context clips are never noised and receive no loss.
The adapter acts on their cells as on the generated ones, so it also learns what the generated latent frames take from
them.

\paragraph{Reference image and frame 0.}
Stage 1 appends a reference image on every step.
For half of the clips it is a frame of another clip of the same video, placed at frame 250, and otherwise one of the
clip's own frames outside every captioned sign, at its own time.
Frame 0 is held clean on a random half of the clips.
Stage 2 takes the reference image from a sibling clip, another clip of the same video, signer and backdrop colour that
overlaps neither the clip nor any sign it captions (\cref{app:data:keyframes}), and places it 100 to 300 frames after
the clip's last frame.
Before its final 8{,}000 steps, stage 2 appends the reference image on half of the steps and holds frame 0 clean on
every clip.
The final steps append it on every step and hold frame 0 clean on half of the clips, and a clip without a sibling then
takes one of its own frames outside every sign.
Every training clip thus sees at least one clean frame of its signer.

\paragraph{In-context clips.}
In a clip trained in context, its extra and auxiliary spottings (\cref{app:data:clips}) are shown by in-context clips
and their clauses name no gloss, while its target spottings keep their glosses.
A clip qualifies when each of these signs has an in-context clip (\cref{app:data:refs}) and together they fit within
16 latent frames.
Most clips hold no extra or auxiliary spotting and so cannot train in context, and stage 2 therefore trains every
qualifying clip in context, about a third of the clips in each epoch.
A clip that holds an auxiliary spotting trains in context when it qualifies, and otherwise on the plain caption, which
omits that sign.

\subsection{Background cells}
\label{app:training:bgdrop}

After the cut-out the background is a flat colour with almost nothing to learn.
On held-out clips, the cells more than one cell away from the signer are 39\% of the latent cells but carry only
0.2 to 2.8\% of the loss.
Stage 2 therefore trains only on the latent cells that show the signer in some frame of the clip, a median of 56 to
58\%, except on a quarter of its last 8{,}000 steps, and the other cells are neither attended to nor trained.
In a pilot on the 196 gloss groups of \cref{tab:recipe} this did not lower \signmatch top-1 accuracy.
Stage 2 has thus rarely generated the cells around the signer.
Generation with a reference image, which places the signer, keeps every cell.
From the caption alone there is no such image, and with every cell stage 2 often generates only backdrop, with no
signer, in 12 of 30 test videos.
Caption-only generation therefore runs the first seven of its eight steps only on the cells inside a fixed outline of
the signer, and the last step on every cell.
The outline is a mask over the $16 \times 16$ cells of a latent frame, the same in every latent frame and every test video.
It is computed from the training clips of stage 2 and keeps the cells that show the signer in at least half of them,
counted over its \bobsl training clips for \gls{bsl} (125 cells) and over its \gls{asl} training clips of \ytsl for
\gls{asl} (140 cells).
In these seven steps the cells outside the outline do not enter the \gls{dit}, so they are neither attended to nor
predicted.
The sampler still updates them at every step, taking as their clean latent the median of the clean latents that the
\gls{dit} predicts for the cells on the outline's edge, mostly backdrop, so that they hold a plain backdrop with no
seam at the outline's edge when the last step passes every cell through the \gls{dit}.
Stage 1 keeps every cell in training and generation.

\subsection{Inference}
\label{app:training:inference}

The adapter, trained on the full \ltx transformer, is applied to the few-step distilled transformer, which samples in 8
steps of an ancestral Euler sampler with no guidance.
Generation runs in one stage at the training resolution of $512 \times 512$\,px.
Generation uses an int8 transformer and an 8-bit text encoder and agrees with bf16 generation within noise.
A reference image is cut out by the pipeline of \cref{app:data:cutout} and held clean at frame 0.
The generated latent frames and the caption's timings are shifted by 8 frames, as in a shifted training clip, and the
reference image is appended again 100 frames after the shifted last frame (frame 188 for an 81-frame video).
Videos longer than 81 frames are generated as in \cref{app:longform}.

\paragraph{Cost.}
On one B200, an 81-frame clip takes 2.7\,s and a 721-frame video, 14.4\,s of signing, takes 32.6\,s, about 2.3 times
its duration (\cref{tab:infer}).
Denoising takes about two thirds of the time and grows linearly with the length, since each latent frame attends to a
window of fixed size (\cref{app:longform:window}).
Loading the models adds about 2\,min once per process.
Peak memory grows from 41 to 80\,GiB, mostly because the captions of all windows are encoded in one batch, and
smaller batches lower it with the same video up to rounding.

\begin{table}[t]
  \centering\small
  \setlength{\tabcolsep}{3.5pt}
  \begin{tabular}{rrrrrrrr}
    \toprule
    \multicolumn{2}{c}{Video} & & \multicolumn{4}{c}{Time (s)} & \\
    \cmidrule(lr){1-2}\cmidrule(lr){4-7}
    frames & s & captions & text & denoise & decode & total & GiB \\
    \midrule
    81 & 1.6 & 1 & 0.4 & 1.7 & 0.2 & 2.7 & 41 \\
    161 & 3.2 & 5 & 0.5 & 3.9 & 0.5 & 5.8 & 43 \\
    241 & 4.8 & 12 & 1.2 & 6.4 & 0.8 & 9.6 & 49 \\
    401 & 8.0 & 25 & 2.2 & 11.2 & 1.4 & 16.9 & 60 \\
    561 & 11.2 & 35 & 4.7 & 15.9 & 2.1 & 26.1 & 69 \\
    721 & 14.4 & 48 & 4.5 & 20.8 & 2.7 & 32.6 & 80 \\
    \bottomrule
  \end{tabular}
  \caption{\textbf{Generation cost on one B200} with the stage-2 model at $512^2$\,px, int8 transformer and 8-bit text
    encoder, after the models are loaded. A video of $n$ frames holds $n/50$\,s of signing at real speed and one
    caption per distinct window. Text is the encoding of the captions, decode includes encoding the reference image,
    total includes writing the file, and GiB is the peak GPU memory.}
  \label{tab:infer}
\end{table}

\section{Training}
\label{app:data}

This section details the training of \cref{sec:method:training}.
It first defines the two training stages (\cref{app:training:hparams}), then describes the data, from the corpora
and their labels (\cref{app:data:corpora}) to the vocabulary (\cref{app:data:vocab}) and the training clips (\cref{app:data:clips}), the preprocessing that turns every clip into a
cut-out of its signer (\cref{app:data:cutout}), and the reference images, in-context clips and mouthing labels that a
clip carries (\cref{app:data:keyframes,app:data:refs,app:data:mouthing}).
It ends with the ablations behind the recipe (\cref{app:training:recipe}).

\subsection{Training stages}
\label{app:training:hparams}

\begin{table}[h]
  \centering\small
  \setlength{\tabcolsep}{3pt}
  \resizebox{\columnwidth}{!}{\begin{tabular}{@{}lcc@{}}
    \toprule
    & Stage 1 & Stage 2 \\
    \midrule
    Languages & \acrshort{bsl} & \acrshort{bsl} + \acrshort{asl} \\
    Training clips & 188{,}829 & 299{,}418 \\
    Clip frames & 81 & 81 \\
    Steps & 25{,}000 & 33{,}846 \\
    Passes over the data & 8.5 & 7.2 \\
    Adapter initialisation & fresh & stage-1 adapter \\
    \acrshort{lora} rank / alpha & 256 / 256 & 256 / 256 \\
    \acrshort{lora} targets & attn.\ + \acrshort{ffn} & attn.\ + \acrshort{ffn} \\
    \acrshort{dora} & no & yes \\
    Optimiser & \muon & \muon + AdamW \\
    Learning rate & $2 \times 10^{-4}$ & $2 \times 10^{-4}$ \\
    Warm-up & none & 200 steps \\
    Cosine decay to $10^{-5}$ & last 6{,}000 steps & last 8{,}000 steps \\
    Effective batch & 64 & 64 \\
    In-context cap (latent frames) & 16 & 16 \\
    Caption shift & no & $p = 0.75$ \\
    Non-sign loss weight & 0.2 & 0.2 \\
    Frozen base weights & int8 & int8 \\
    GPUs & 4 B200 & 4 B200 \\
    Training time & about 100\,h & about 75\,h \\
    \bottomrule
  \end{tabular}}
  \caption{\textbf{Training configurations.} We use the final checkpoint of each stage; the readout of
    \cref{sec:method:readout} uses the stage-1 model. Both stages
    clip gradients at norm 1.0, draw noise levels from a shifted logit-normal distribution, use gradient
    checkpointing, and run \muon with momentum 0.95, no weight decay and updates scaled to the size of AdamW's.
    AdamW trains only the \gls{dora} magnitudes, without weight decay. Training takes about 400 GPU-hours
    for stage 1 and 300 for stage 2.}
  \label{tab:hparams}
\end{table}

\paragraph{Stage 1.}
Stage 1 trains a fresh rank-256 \gls{lora} for 25{,}000 steps on \gls{bsl} alone, over 852 gloss groups.
For the first 19{,}000 steps, half of the captions of a clip trained in context named the gloss beside its in-context
clip.
With the gloss present the generator could ignore the in-context clip, so the last 6{,}000 steps used the in-context
clause alone and decayed the learning rate.

\paragraph{Stage 2.}
Stage 2 continues training the stage-1 adapter on \gls{bsl}, with the vocabulary extended to 1{,}000 gloss
groups, and on \gls{asl}, with captions shifted in time (\cref{app:longform:shift}).
It starts with fresh optimiser state, and its \gls{dora} magnitudes start at values that
leave the adapted weights unchanged.
It trains for 25{,}846 steps at a constant learning rate and then for 8{,}000 steps with a cosine decay.
These last steps also change the reference image and frame 0 (\cref{app:training:positions}) and train a quarter of
their steps on every latent cell (\cref{app:training:bgdrop}).

\subsection{Corpora and labels}
\label{app:data:corpora}

\paragraph{Continuous signing.}
\bobsl~\cite{albanie2021bobsl} is BBC broadcast footage with an in-vision \gls{bsl} interpreter, 444$\times$444\,px at
25\,fps, split into 1{,}675 training, 33 validation and 254 public test episodes.
Its sign labels are automatic dictionary spottings on the training episodes, made with \signmatch~\cite{wong2025signmatch},
5.16M spottings of 7{,}852 dictionary glosses.
Each spotting gives a gloss, a frame span and a score, the cosine similarity between the span and a dictionary clip of
the gloss.
We add a second set of \signmatch spottings where they score at least 0.65 and barely overlap the existing ones.
We use the \gls{asl}~\cite{uthus2023youtubeasl} and \gls{bsl} subsets of \ytsl~\cite{tanzer2024youtubesl25}, with a
crop box per signer track and spottings from the same source, 901{,}845 over 15{,}992 videos for \gls{asl} and
49{,}787 over 1{,}003 videos for \gls{bsl}.
Many \gls{asl} videos repeat frames, such as 24\,fps film stored at 30\,fps, so we decode them without the repeated
frames and drop the videos with fewer than 20 distinct frames per second.
The \bobsl spottings come without non-maximum suppression, so one sign is often spotted under several
synonymous glosses, and \ytsl lists some words under two coded glosses.
We merge such duplicates into one sign, namely spottings that overlap at a temporal \gls{iou} of at least 0.5 and
overlapping spottings of the same gloss.

\paragraph{Dictionaries and evaluation-only sources.}
\bsldict~\cite{momeni2020bsldict} (14{,}122 clips of 8{,}676 glosses) and ASLDict~\cite{wong2025signmatch} (48{,}786 clips collected from SignASL) hold the
dictionary clips that \signmatch scores against.
For \gls{bsl} scoring we add the 3{,}556 SignBank clips, which never appear as a training clip or an in-context clip.
The manual \cslr annotations~\cite{raude2024cslr2} gloss the signs of 55 \bobsl episodes, 42{,}987 timed signs written as the
annotator's English word (8{,}182 on 16 training, 6{,}273 on 4 validation and 28{,}532 on 35 public test episodes).
They serve evaluation only.

\subsection{Vocabulary of 1{,}000 gloss groups per language}
\label{app:data:vocab}

Dictionary glosses over-segment the lexicon, as one sign form often has several dictionary entries.
A \emph{gloss group} joins the glosses that are the same sign form, with the same handshape, location, path, direction
and number of repetitions.
Candidate pairs share a dictionary keyword and either have similar dictionary clips (\signmatch cosine above 0.7) or
co-occurring spottings (temporal \gls{iou} at least 0.3). For the final 1{,}000 gloss groups we also paired gloss groups
that \signmatch confuses and look-alike dictionary entries outside the vocabulary.
Every merge was decided by hand, and a language model only ordered the candidates.
The \gls{bsl} vocabulary keeps the 852 gloss groups of stage 1 and adds the next 148 by spotting count, 3{,}148 glosses
in all. The \gls{asl} vocabulary is the 1{,}000 gloss groups with the most deduplicated spottings, 2{,}702 glosses.

Each gloss group has one \emph{gloss}, the lower-case English name that captions use for it, of at most two
text-encoder tokens, or three for a few fixed phrases such as `hard of hearing'.
\gemma~31B proposed it from the members' dictionary keywords and the subtitles around their spottings, and a second
pass renamed colliding proposals, so no two gloss groups of a language share a gloss.
Every member is captioned with its gloss group's gloss.
491 of the 1{,}000 \gls{bsl} glosses are also \gls{asl} glosses, and the caption preamble tells the languages apart
(\cref{app:captions}).

\subsection{Clip selection}
\label{app:data:clips}

A training clip has 81 frames after the $2\times$ interpolation (\cref{app:data:cutout}),
41 source frames or 1.6\,s at 25\,fps (81 source frames
for a 50 or 60\,fps source).
Each gloss group takes at most 200 \emph{target spottings}, the most confident among those with a score of at least 0.6
and at most 60 frames; for \gls{bsl}, up to 20 of them come from the \gls{bsl} subset of \ytsl where it has them.
In each video the target spottings are covered by the fewest stretches of 81 source frames, and each stretch then
slides, within the range that keeps its target spottings, to hold the most distinct gloss groups.
Each stretch gives one clip of 41 source frames, placed within it to hold the most whole target spottings.
A clip also holds other spottings.
A spotting of a gloss group in the vocabulary that is not among the target spottings is an \emph{extra spotting}, and
is captioned like a target spotting.
A spotting whose gloss lies outside the vocabulary is an \emph{auxiliary spotting}; it is never named in a caption and
is shown only by an in-context clip (\cref{app:captions}).
Two spottings of the same gloss group that overlap by at least a quarter of the shorter are one sign, of which the higher
score stays.
A sign that crosses the clip edge is kept, with its true frame span, when at least three quarters of it lies inside, so
its end may lie past the last frame.
Training uses 299{,}418 clips, 161{,}850 from \bobsl, 9{,}291 from the \gls{bsl} and 128{,}277 from the \gls{asl} subset of \ytsl.

\subsection{Data preprocessing}
\label{app:data:cutout}

\begin{figure*}[t]
  \centering
  \includegraphics[width=\linewidth]{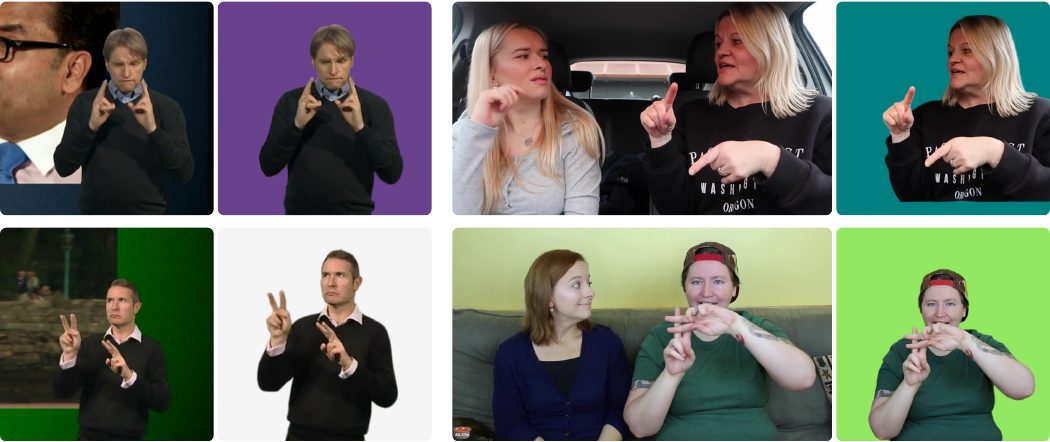}
  \caption{\textbf{Raw frames and their cut-outs.} Four training clips of the final pipeline, each as its raw source
    frame (whole, as stored) beside its cut-out at the same instant, with \bobsl on the left, \ytsl \gls{bsl} (top) and \gls{asl}
    (bottom) on the right. Only the signer is kept, mid-sign and with the fingers intact; the people beside or behind
    them, in the broadcast or in the room, and the background are removed.}
  \label{fig:cutouts}
\end{figure*}

Every training clip, in-context clip and reference image passes through one pipeline that turns a stretch of source
video into a 512$\times$512 video of the signer alone over a flat colour, with an alpha matte.
\Cref{tab:recipe} ablates the interpolation and the cut-out.

\paragraph{Track and crop.}
People are detected on the full source frame by RF-DETR~\cite{robinson2025rfdetr} and linked from frame to frame by
box overlap into tracks.
The signer is the track present on frame 0 that holds the most confident mask area over the clip, and everyone else is
removed (\cref{fig:cutouts}).
A clip is dropped when the signer's track does not cover every frame, as at a shot cut.
The crop is the union of the signer's boxes over the clip, grown by 10\% of its long side at the top and sides.
Its long side is scaled to 512\,px, and the frame is padded to a square with the signer at the bottom.

\begin{figure*}[t]
  \centering
  \includegraphics[width=\linewidth]{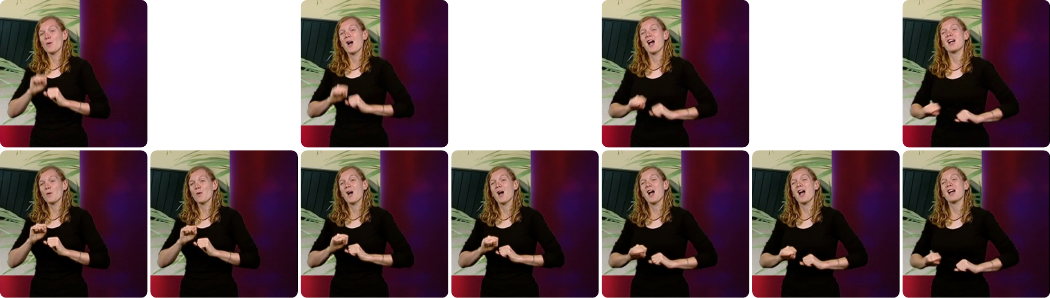}
  \caption{\textbf{Slow motion and deblurring by BiT.}
    A fast passage of \bobsl signing. The top
    row holds four consecutive stored frames at 25\,fps, spaced to their instants, and the bottom row the BiT output at
    50\,fps. The columns below a stored frame show the same instant deblurred, and the columns between show the new frames.
    Hands that are a smear in the stored frames are sharp after BiT.}
  \label{fig:bit}
\end{figure*}

\paragraph{Slow motion.}
BiT~\cite{zhong2023bit}, a blur-interpolation transformer, doubles the frame count of sources below 40\,fps before
segmentation, so that it works on the real edges.
Signing is fast and the \gls{vae} packs eight frames into one latent frame, so at real speed a handshape can change
within a latent frame, and fine-tunes on real-speed clips morphed the fingers.
Doubling the frames halves the motion each latent frame holds, and removing BiT costs accuracy
(\cref{tab:recipe}).
Of six interpolators tested on held-out frames (FILM, AMT, RIFE, PerVFI, VIDUE and BiT), BiT gave the sharpest frames.
BiT also deblurs. At 25\,fps a fast hand is often a smear in the stored frame, and BiT returns it sharp, both on
the source frames and on the new frames between them (\cref{fig:bit}).
Generated videos are brought back to real speed for every evaluation.

\paragraph{Segmentation and backdrop.}
Sapiens2-1B~\cite{khirodkar2026sapiens2} segments the signer by person matting at 512$\times$512, which gives the alpha.
The other people's masks are cut out of it, the frames where this happened are matted again with those people painted
over, and each frame keeps only the alpha connected to the signer.
A last pass paints out faint pieces detached from the signer, such as traces of an inset or a caption bar, while
keeping fingers that the matte separated from the hand.
The signer is composited onto a flat colour, drawn per clip from grey, green, orange, purple, teal and cyan.

\paragraph{\signmatch re-score.}
\label{app:data:signmatch}

A cut-out can damage a sign. A bystander's arm, a news inset or a half body can win the track, and the crop or the matte
can cut a hand.
We therefore re-score every spotting with \signmatch on the cut-out. The continuous branch embeds 32 frames at 25\,fps
centred on the span, and the score is the highest cosine to the dictionary clips of the spotting's gloss group.
A spotting below 0.45 is dropped from the caption, and a clip is dropped only when none of its spottings remains.
This drops 7.17\% of the \bobsl spottings of the first set, 4.09\% of the \gls{asl} spottings of \ytsl and
2.94\% of its \gls{bsl} spottings.
On 35 hand-labelled \gls{asl} clips, a rule at 0.5 on the target spotting flagged 7 of the 20 clips whose cut-out held the
wrong person or lost the sign and none of the 15 good ones, and it flagged 5.8\% of random clips.

\begin{table*}[t]
  \centering\footnotesize
  \setlength{\tabcolsep}{3pt}
  \begin{tabular}{llccccccc}
    \toprule
    & & & \multicolumn{2}{c}{\signmatch, 852-way} & \multicolumn{2}{c}{SignCLIP, 852-way} & \multicolumn{2}{c}{LiTFiE, 831-way} \\
    \cmidrule(lr){4-5}\cmidrule(lr){6-7}\cmidrule(lr){8-9}
    & & +2k & Ref.\ image & Caption only & Ref.\ image & Caption only & Ref.\ image & Caption only \\
    Recipe & Adapter & cosine & top-1 / top-3\hibetter & top-1 / top-3\hibetter & top-1 / top-3\hibetter & top-1 / top-3\hibetter & top-1 / top-3\hibetter & top-1 / top-3\hibetter \\
    \midrule
    \chancerow chance & & & 0.12 / 0.35 & 0.12 / 0.35 & 0.12 / 0.35 & 0.12 / 0.35 & 0.20 / 0.54 & 0.20 / 0.54 \\
    Attention, AdamW & \acrshort{lora} & & 16.9 / 25.3 & 12.7 / 19.5 & 11.4 / 18.4 & 9.5 / 15.3 & 11.5 / 18.0 & 9.4 / 13.4 \\
    Attention, AdamW & \acrshort{dora} & & 20.1 / 32.2 & 14.0 / 23.0 & 16.9 / 24.2 & 13.2 / 20.0 & 16.8 / 23.8 & 11.8 / 17.2 \\
    Attention + \acrshort{ffn}, AdamW & \acrshort{lora} & & 24.3 / 34.1 & 19.8 / 30.1 & 17.2 / 26.2 & 14.5 / 24.8 & 15.0 / 23.1 & 12.3 / 20.2 \\
    Attention + \acrshort{ffn}, \muon & \acrshort{lora} & & 77.5 / 91.1 & 65.9 / 82.9 & 49.3 / 67.8 & 47.7 / 66.0 & 51.0 / 63.4 & 47.1 / 58.1 \\
    Attention + \acrshort{ffn}, \muon & \acrshort{lora} & \checkmark & 86.3 / 96.9 & \textbf{82.1} / \textbf{96.1} & 60.1 / 78.3 & \textbf{60.7} / 79.4 & \textbf{64.7} / 75.9 & 62.0 / 72.5 \\
    \selectedrow Attention + \acrshort{ffn}, \muon (final) & \acrshort{dora} & \checkmark & \textbf{88.2} / \textbf{97.7} & 80.0 / 93.1 & \textbf{63.3} / \textbf{81.5} & 59.6 / \textbf{80.0} &
      \textbf{64.7} / \textbf{77.8} & \textbf{62.6} / \textbf{74.6} \\
    \midrule
    Final w/o BiT & \acrshort{dora} & \checkmark & 84.1 / 96.6 & 70.0 / 84.2 & 57.6 / 76.5 & 46.2 / 66.2 & 57.6 / 72.0 & 47.9 / 59.2 \\
    Final w/o BiT, w/o cut-out & \acrshort{dora} & \checkmark & 84.1 / 96.5 & 67.1 / 83.6 & 55.9 / 72.8 & 49.4 / 68.1 & 57.8 / 72.2 & 50.6 / 63.4 \\
    \bottomrule
  \end{tabular}
  \caption{\textbf{Recipe and preprocessing ablations} on 196 gloss groups, top-1 / top-3 accuracy (\%) over the
    prompted span, one generated video per caption, 621 videos with a reference image and 621 from the caption only (618 each for
    LiTFiE).
    The adapter covers the query, key, value and output projections of the video self-attention and text
    cross-attention of all 48 blocks, and with \acrshort{ffn} also the feed-forward projections. \signmatch ranks the
    852 gloss groups of the stage-1 vocabulary, and SignCLIP the same 852 against their dictionary clips
    (\cref{app:eval:isolated}). LiTFiE classifies over its own words and scores the 831 of them that have one (195 of the 196
    tested) by their highest logit, and a tie with another gloss group that shares the best-scoring word counts as
    correct. Every run trains
    for 5{,}000 steps, and a tick marks 2{,}000 further steps with a cosine decay. Without BiT the generator trains on
    the 41 source frames of each clip and generates 41 frames at 25\,fps. Without the cut-out it trains on the original
    frames, background included, and its reference image is also an original frame of the signer. One standard error
    is about 2 points.}
  \label{tab:recipe}
\end{table*}

\subsection{Reference images}
\label{app:data:keyframes}

The \gls{vae} is causal and compresses time eight times, so a latent frame $k \ge 1$ of a clip covers eight pixel
frames, and holding it clean would reveal frames around it, possibly mid-sign.
Reference images are therefore \gls{vae}-encoded on their own during preprocessing.
Each clip stores four candidate reference images, frames other than frame 0 that lie outside every captioned sign span
and mouthing interval.
In stage 2 the reference image appended to a clip is a candidate of another clip of the same video, signer and
backdrop colour whose extent overlaps neither the clip nor any sign the clip captions.
Only in the last 8{,}000 steps does a clip with no such sibling use one of its own frames (\cref{app:training:positions}).

\subsection{In-context clips}
\label{app:data:refs}

An in-context clip is one spotted sign cut from a training clip's cut-out and \gls{vae}-encoded on its own; the trainer
drops its latent frame 0, which holds a single frame, and stretches the rest over the span of the sign it shows
(\cref{sec:method:conditioning}).
An in-context clip must show the same sign form performed by a signer who looks different.
The candidates for a spotting are the spottings of its gloss group in the training clips of the same language, taken
from another video, that show a different signer on a
different backdrop colour, differ in appearance (DINOv3~\cite{simeoni2025dinov3} cosine below 0.6 on three matted
frames of the span), and that \signmatch scores as the same sign (cosine at least 0.7).
A spotting cut by its clip's edge never serves. The four highest by \signmatch are kept, and one is drawn per epoch.
In all, 80.7\% of the \bobsl spottings have at least one in-context clip, as do 91.1\% of the \gls{bsl} and 89.4\% of
the \gls{asl} spottings of \ytsl.

\subsection{Mouthing labels}
\label{app:data:mouthing}

Each mouthing label is an English word with the frames in which it is mouthed.
For \bobsl the labels come from an in-house visual keyword spotter following the procedure used to annotate mouthings in
\bobsl~\cite{albanie2021bobsl}, and for the \gls{asl} subset of \ytsl from the same procedure with its English captions.
The \gls{bsl} subset of \ytsl has no mouthing labels. A clip without a label takes the default \speech line
(\cref{app:captions}).

\subsection{Recipe and preprocessing ablations}
\label{app:training:recipe}

Accuracies are top-1 / top-3 accuracies (\%) of the prompted sign over its span, measured as in
\cref{app:eval:isolated}, here and in the rest of the appendix, and every table gives chance.
The recipe was chosen on 196 of the 852 stage-1 gloss groups, with 5{,}000 steps at batch 32 (\cref{tab:recipe}).
The optimiser separates the recipes.
From the caption alone the \muon run reaches 65.9\% top-1 accuracy and the three AdamW runs 12.7 to 19.8\%.
The update spectra explain why.
Under AdamW each module's low-rank update $\mathbf{B}\mathbf{A}$ spans about six effective
directions\footnote{Effective rank $\exp(H)$ of the normalised squared singular values, median over modules.} of 256,
and under \muon about 150.
\Gls{dora} helps under AdamW (+3.2 points with a reference image\footnote{Differences are taken from the unrounded
accuracies, here and throughout, so they can differ by 0.1 from the difference of the rounded table entries.}), and under \muon it moves \signmatch top-1 accuracy by at most
2.1 points, in either direction.
A final cosine decay of 2{,}000 steps adds 8.9 points with a reference image and 16.3 from the caption alone.
Without BiT the final recipe loses 4.2 points with a reference image and 10.0 from the caption alone, and
SignCLIP~\cite{jiang2024signclip} and LiTFiE~\cite{jang2025found} agree.
Dropping the cut-out as well changes the top-1 accuracy of none of the three recognisers by more than 3.2 points, when the reference image is an
original frame of the signer, as in its training.

\section{Long-Form Generation}
\label{app:longform}

\begin{figure*}[tp]
  \centering
  \includegraphics[width=\linewidth]{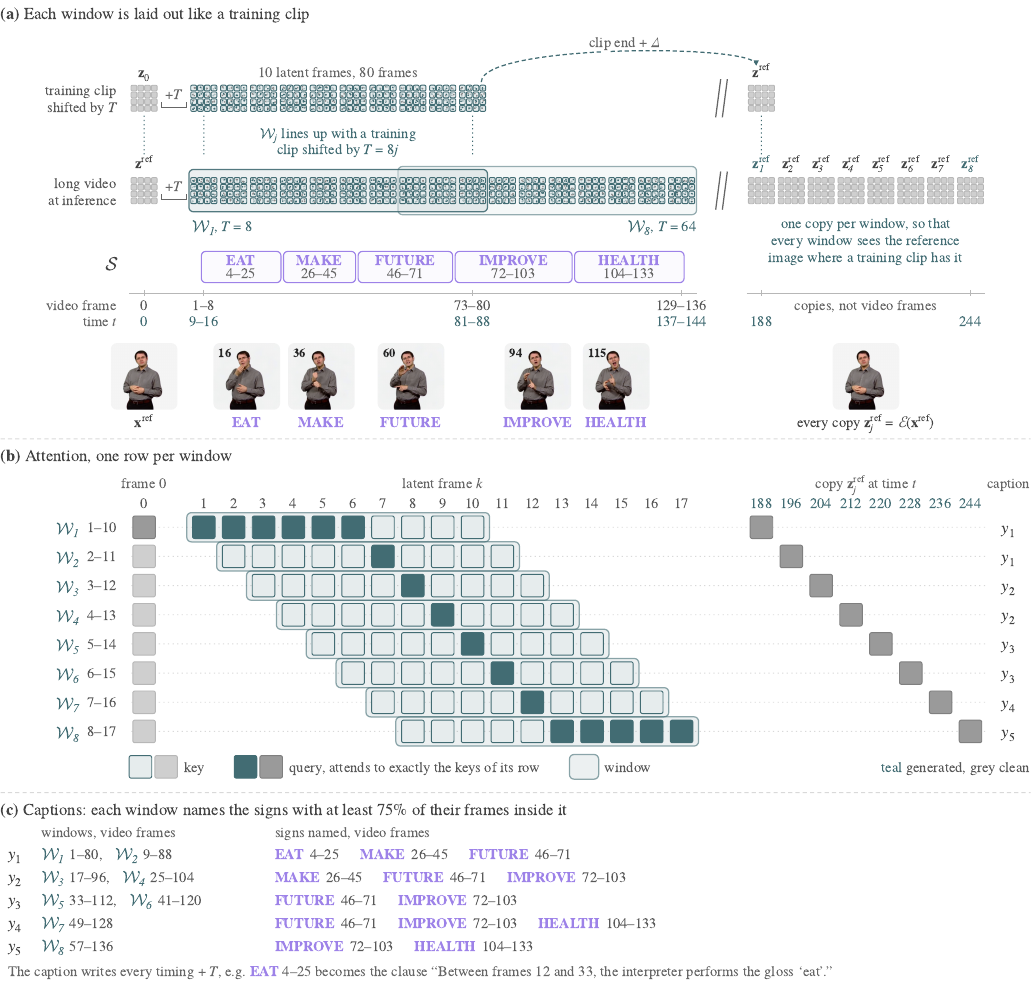}
  \caption{\textbf{Long-form generation in one denoising pass.} A video of 137 frames (18 latent frames) holds the first
    five signs of the timed gloss sequence $\plan$ of \cref{fig:inference}\,(i) in the main paper. It is kept short so
    that it fits in the figure, and a longer video, such as the 721-frame videos of the evaluation, only adds latent
    frames and the caption clauses of its further signs. All latent frames are denoised together in every step.
    A window $\window_j$ restricts only self-attention, to ten latent frames, from five before a latent frame to four
    after, moved inwards at the ends of the video, so the video is never generated window by window.
    (a)~Each window is laid out like a shifted training clip. In training, frame 0 is held clean at time $\ptime = 0$,
    the clip's ten latent frames and its caption are shifted by $\shift \in \set{8, 16, \ldots, 640}$, and the
    reference image $\key = \enc(\refimg)$ is appended 100 to 300 frames after the clip's end. At inference the
    reference image is held clean at frame 0, the video and its captions are shifted by 8 frames, and each window gets
    its own copy $\key_j$, appended $\gapkf = 100$ frames after the window's end. Window $\window_j$ then has the layout
    of a training clip shifted by $\shift = 8j$, with its latent frames, its copy and the timings of its caption where
    that clip has them.
    (b)~Self-attention, one row per window, with the window's latent frames next to its name and the latent frame
    index $k$, or a copy's time $\ptime$, above each column. A row's keys are frame 0, its ten latent frames and its
    copy $\key_j$, and its dark tokens are the queries that attend to exactly these keys, so no latent frame sees the
    copy of another window. Each row cross-attends to the caption on its right.
    (c)~A window's caption names the signs with at least 75\% of their frames inside it, and consecutive windows that
    name the same signs share one caption, so the eight windows use five.}
  \label{fig:longform}
\end{figure*}

A timed gloss sequence of several sentences spans more frames than one 81-frame training clip.
\method generates such a video in a single denoising pass over all of its latent frames, with windowed attention and
one caption per window, so no part of the video is generated on its own or joined afterwards.
This section explains how caption shift prepares the generator, and how the long video is laid out, attended and
captioned (\cref{fig:longform}).

\subsection{Caption shift in training}
\label{app:longform:shift}

Stage 2 teaches the generator what a clip taken from the middle of a longer video looks like.
Three quarters of its training clips are shifted by an offset $\shift \in \set{8, 16, \ldots, 640}$ frames, added to
every frame number of the caption and to the rotary time of the generated latent frames and the in-context clips
(\cref{app:captions}).
Frame 0 stays at time 0, and the appended reference image, a frame of a sibling clip, is placed 100 to 300 frames
after the clip's shifted end.
A shifted clip therefore looks like 81 frames lying up to 640 frames into a video that starts with a clean frame 0 and
continues past the clip.

\subsection{Layout of a long video}
\label{app:longform:layout}

The video has $8k+1$ frames for some $k$, enough to hold the last sign with four frames to spare.
The layout has no upper bound on the length, since a longer video only adds latent frames and the caption clauses
of its further signs.
The evaluations in this paper generate videos of up to 721 frames (91 latent frames, 14.4\,s of signing at real speed).
The longest video one GPU can denoise in one pass is set by its memory (\cref{tab:infer}).
The reference image is held clean at frame 0, at time 0.
The generated latent frames are shifted by 8 frames, as are the frame numbers of every caption, so the first
generated frames look like those of a shifted training clip.
Each window gets its own copy of the reference image, appended clean 100 frames after the window's last frame, so
every window sees it where a training clip has it.
In-context clips are placed on the span of the sign they show, as in training (\cref{app:data:refs}).
For the timed gloss sequences built from English (\cref{app:t2g}) the signs run back to back from frame 4.

\subsection{Windowed self-attention}
\label{app:longform:window}

The windows restrict self-attention only. Every latent frame is denoised in every step, together with all the
others, so the video is not generated window by window and joined.
Each generated latent frame attends to ten generated latent frames, from five before its own to four after, which
correspond to the 80 video frames a training clip generates.
It also attends to frame 0 and to its window's copy of the reference image, so it sees the same kinds of tokens as a
training clip.
Near the ends of the video the window is moved inwards so that it always holds ten latent frames, so frame 0 and the
first six latent frames share one window, and the last five latent frames another.
Away from the ends, the windows of neighbouring latent frames share nine of their ten latent frames, so the video is
generated as one piece rather than in blocks.
Each block passes information at least four latent frames further in each direction, so over the 48 blocks every
latent frame can depend on every other, even in a 721-frame video of 91 latent frames.
In-context clips sit at the time of their sign and are attended only by the latent frames whose window holds that
time.
Frame 0 attends to the first window and its copy, and each copy attends to frame 0 and to its own window.
The attention is exact within each window. Latent frames that share a window are computed together, so no mask over
the whole video is needed.
Rotary positions stay those of the full video.
Caption shift covered offsets up to 640 frames, so windows up to frame 720 lie in the range seen in training, and the
evaluated videos stop near this range, at 721 frames.
This range is a training setting, not a limit of the method, and a larger one costs nothing more in training.

\paragraph{Caption shift and windowed self-attention.}
A long video needs both (\cref{tab:longform}).
We generate a subset of 144 timed gloss sequences of 241 to 721 frames in three ways and score the 2{,}727 of their
2{,}839 signs whose gloss group both training stages share.
All three denoise all latent frames of the video together, hold the reference image clean at frame 0 and shift the
caption by 8 frames.
With self-attention over the whole video, one caption names every sign and one copy of the reference image is appended
100 frames after the video's last frame.
This caption is cut at the text encoder's 1{,}024 tokens in 16 of the 144 videos, all longer than 12.6\,s.
With windowed self-attention, each window has its own copy of the reference image and its own caption
(\cref{app:longform:captions}).
Without windowed self-attention the stage-2 model keeps the signer moving, but \signmatch, ranking the 1{,}000 gloss
groups in each sign's span, puts the captioned gloss group first for only 3.9\% of the signs that end within the
first 81 frames and 0.5\% of the later ones.
The stage-1 model, trained without caption shift, gets the same windowed inference as stage 2.
It places 41.0\% of the signs that end within the first 81 frames, but only 16.0\% of the later ones, whereas stage 2
keeps 64.3\% and 61.9\%, and still 57.1\% of the signs that end after frame 480.
In the 161-frame test of \cref{sec:method:training}, where stage 1 places no sign after frame 81, it attends over the
whole video under one caption, without windows.

\begin{table}[t]
  \centering\small
  \setlength{\tabcolsep}{3pt}
  \resizebox{\columnwidth}{!}{\begin{tabular}{lcccccc}
    \toprule
    & & & \multicolumn{4}{c}{\signmatch top-1\hibetter{} by last frame} \\
    \cmidrule(lr){4-7}
    Model & \begin{tabular}[b]{@{}c@{}}Caption\\ shift\end{tabular} & \begin{tabular}[b]{@{}c@{}}Windowed\\ attention\end{tabular} & 0--80 & 81--240 & 241--480 & 481--720 \\
    \midrule
    \chancerow chance & & & 0.1 & 0.1 & 0.1 & 0.1 \\
    Stage 1 & \xmark & \cmark & 41.0 & 13.5 & 15.9 & 20.6 \\
    Stage 2 & \cmark & \xmark & \phantom{0}3.9 & \phantom{0}0.6 & \phantom{0}0.6 & \phantom{0}0.4 \\
    Stage 2 & \cmark & \cmark & 64.3 & 63.1 & 63.2 & 57.1 \\
    \bottomrule
  \end{tabular}}
  \caption{\textbf{Long videos need caption shift and windowed attention.} \signmatch top-1 accuracy (\%) of the
    captioned gloss group in each sign's span, on a subset of 144 videos of 241 to 721 frames with a reference image.
    The 2{,}727 scored signs belong to the 852 gloss groups both stages were trained on and are split by their last
    frame, with frames 0 to 80 the length of a training clip (361, 880, 987 and 499 signs).}
  \label{tab:longform}
\end{table}

\subsection{One caption per window}
\label{app:longform:captions}

Each window has its own caption, built with the rule that captions training clips.
A sign is named when at least 75\% of its frames lie inside the window's 80 generated frames, and a window that holds no
such sign names the sign that overlaps it most.
The frame numbers are those of the full video plus the shift of 8, the clauses are in time order, and a sign that
crosses the edge of the window keeps its true bounds.
The \speech line holds the mouthings of the window's signs, and a sign shown by an in-context clip gets the placeholder
clause together with the in-context preamble (\cref{app:captions}).
Consecutive latent frames whose windows name the same signs share one caption.
Each latent frame and each copy of the reference image cross-attends only to the caption of its own window.

\paragraph{Cost.}
The whole video is denoised at once with the sampler of \cref{app:training:inference}, and a 721-frame video
(14.4\,s at 50\,fps) takes 32.6\,s on one B200 (\cref{tab:infer}).
Each latent frame attends to a fixed number of latent frames, so the time grows linearly with the length.
\section{Understanding}
\label{app:readout}

For understanding, a real clip is passed once through the frozen \gls{dit} with the production adapter,
$\ditw{\thbase \oplus \thprod}$ in the notation of \cref{sec:production:generator}, and a decoder on the features of
its blocks writes the clip's timed gloss sequence (\cref{sec:method:readout}).
Two kinds of readout use these features.
The paper evaluates understanding as CSLR, where the next-token decoder takes every token of the \gls{dit} pruned to
24 blocks, with the readout adapter, $\ditw{\thbase \oplus \thprod \oplus \thread}$ (\cref{tab:glossing}), and the
pose decoder of \cref{app:emerging:hands} takes the same tokens.
The design choices behind this setting are made on a lighter task, sign classification, where an attentive probe is
trained on pooled features of 5{,}000 clips that each hold one sign.
On this task, every noise level, set of features and set of skipped blocks is compared over four
probe seeds (\cref{tab:sigma,tab:recognition,tab:prune,tab:prune:kept}), and the chosen setting is then trained and
evaluated on CSLR.
This section explains how the features are extracted (\cref{app:readout:features}) and mixed over the blocks
(\cref{app:readout:mix}), and how the readout adapter (\cref{app:readout:cleandift}) and the next-token decoder
(\cref{app:readout:decoder}) are trained.
It then gives the splits, in which no readout clip overlaps the generator's training clips
(\cref{app:readout:splits}), and the evaluation protocols (\cref{app:readout:eval}).
It ends with three studies, of which blocks the pruned \gls{dit} skips (\cref{app:readout:prune}), of the full
\gls{dit} without the readout adapter (\cref{app:readout:full}), and of a language model in place of the decoder
(\cref{app:readout:gemma}).

\subsection{Feature extraction}
\label{app:readout:features}

\paragraph{Input.}
A clip $\vid$ is cut out as in \cref{app:data:cutout} and encoded on its own as $\lat = \enc(\vid)$, with no reference
image, in-context clip or other conditioning.
The decoders take 81-frame clips and keep all 11 latent frames, since latent frame 0 is frame 0 and latent frame $k$
covers frames $8k-7$ to $8k$.
Their frames are resized to 384\,px and back to 512\,px before encoding, so that the generator receives no detail that
V-JEPA~2.1, which takes 384\,px frames, does not.
The classification probes take 64-frame clips, whose first frame is repeated once to form latent frame 0, and use only
latent frames 1 to 8.

\paragraph{Caption.}
Every clip is passed through the generator under one generic caption $\captgen$, encoded once.
\begin{quote}\small\ttfamily
[VISUAL]: A sign language interpreter stands forward-facing, centred against a plain studio backdrop, and signs
continuously in British Sign Language with clear gestures, mouthing and a professional facial expression.\\
{[SPEECH]}: None. [SOUNDS]: None. [TEXT]: None.
\end{quote}
The sign's gloss never enters the network, because a gloss in the caption leaks the answer.
A probe trained and tested with the true gloss in the caption scores higher than under the generic caption, and falls
below the generic caption when the gloss is swapped at test time.
Early blocks, which hold almost no sign under the generic caption, then name the sign from the gloss alone.
A wrong gloss or an empty caption scores like the generic one, so the caption changes the features only when it names
the sign.

\paragraph{Noise.}
The input noise level $\sig$ and the noise level $\sigtold$ given to the \gls{adaln} layers can be set independently
(\cref{tab:sigma}).
Clean input with $\sigtold = 0.5$ scores as well as the best noised input (65.1 against 64.5\%).
The result changes by less than 2 points for $\sigtold$ from 0.25 to 0.6, and only $\sigtold = 0$ is clearly worse.
Without the readout adapter, every readout therefore uses clean input with $\sigtold = 0.5$.
With the adapter, the input is also clean and the \gls{adaln} layers receive the adapter's learned noise level
(\cref{app:readout:cleandift}).

\begin{table}[h]
  \centering\small
  \begin{tabular}{@{}ccc@{}}
    \toprule
    Input $\sig$ & \acrshort{adaln} $\sigtold$ & Best block top-1\hibetter \\
    \midrule
    0 & 0 & 60.0\std{0.4} \\
    0 & 0.25 & 63.4\std{1.3} \\
    0 & 0.5 & \textbf{65.1}\std{0.7} \\
    0 & 0.6 & 64.5\std{0.3} \\
    0.25 & 0.25 & 64.5\std{0.8} \\
    0.5 & 0.5 & 63.4\std{0.6} \\
    0.75 & 0.75 & 47.8\std{0.5} \\
    \chancerow \multicolumn{2}{c}{chance} & 0.5 \\
    \bottomrule
  \end{tabular}
  \caption{\textbf{Noise at readout.} Top-1 (\%) of the best single block on the 190 seen signs, with an attentive
    probe on pooled features of the full \gls{dit}, mean $\pm$ standard deviation over four probe seeds.}
  \label{tab:sigma}
\end{table}

\paragraph{Pooled and full features.}
We hook the residual stream after each block $l$, the block output $\feat{l}$, on video tokens only.
For the classification probes, each block's $\nlat' \times 16 \times 16 \times 4096$ output is average-pooled to
$4 \times 4$ cells per latent frame and reduced to 512 channels by a \gls{pca} fit per block on the first 160 training
clips.
The decoders keep every token, $11 \times 16 \times 16$ per clip, of the 24 blocks that run in the pruned \gls{dit}
(\cref{app:readout:prune}), or of all 48 blocks in \cref{tab:glossing:full}.
Each block is standardised per channel and reduced to 1{,}024 channels by a \gls{pca} fit per block on 160 training
clips.

\paragraph{Other encoders.}
Every encoder takes the same cut-out clips as the \gls{dit}, matted and interpolated like the training clips
(\cref{app:data:cutout}).
In \cref{tab:glossing}, V-JEPA~2.1 (ViT-L at 384\,px) takes the same 81 frames, with frame 0 doubled to fill its first
tubelet, and gives 41 tubelets of $24 \times 24$ tokens.
As in its released evaluation recipe, we take its layers 5, 11, 17 and 23 through their pretrained norms, at 1{,}024
channels and with no \gls{pca}.
SHuBERT takes the 41 frames of the cut-out that are not interpolated (every second frame of the clip), resized to
384\,px, through its released preprocessing, and gives one 768-channel token per frame from each of its 12 layers.
The \gls{vae} row takes the latent that the \gls{dit} receives, $11 \times 16 \times 16$ tokens of 128 channels, as a
single layer.
The layers of every encoder enter the same block mixture as the \gls{dit}'s blocks.
In \cref{tab:recognition}, V-JEPA~2.1 takes the same 64 frames as the \gls{dit}, and all 24 of its blocks are pooled
like the \gls{dit}'s, with its four tubelets in each latent frame averaged.

\paragraph{Where the signal is.}
Blocks are numbered 0 to 47, from input to output.
Per-block probes with clean input and $\sigtold = 0.5$ reach 16.3\% top-1 at block 16, 36.6\% at block 24, 62.3\% at
block 28, 65.1\% at block 30, 49.3\% at block 36 and 22.5\% at block 44 (190 seen signs, chance 0.5\%).
Features taken from the text cross-attention are worse than the residual stream at every block.
With input noised at $\sig = 0.5$, where the residual stream scores 63.4\%, the cross-attention queries reach 59.2\%,
its output 43.8\% and its attention maps at most 19.6\%.
Matching the video's queries zero-shot against the keys of each candidate gloss in the caption scores at chance for
every block and head.
Only 4--9\% of the cross-attention mass falls on the caption's tokens, and the rest on the text connector's register
slots.
A readout therefore has to learn its own query, and cannot reuse the generator's text interface.

\subsection{Block mixture}
\label{app:readout:mix}

In the classification probes, the block feature mixture of \cref{sec:understanding:features} has a $512 \times 512$ projection with bias and a layer
norm per block, weights $\softmax(\mixw)_l$ from 48 learned values $\mixw_l$, and frame and cell position embeddings.
An attentive probe with one learned query and 8 heads, followed by a \gls{mlp} head, takes the mixed features
$\mixfeat$, and
mixture and probe together have 14.1M parameters.
At the shared learning rate the softmax stays near uniform (largest weight 0.037, against 0.021 for uniform weights),
and the mixture scores 61.5\%, below the best single block.
With the logits of the block weights at 50 times the learning rate and no weight decay, it scores 67.8\% top-1,
above the best block, with 57\% of the weight on blocks 26--34.
Both decoders use the same mixture with the same fast logits.

\paragraph{Against other encoders.}
\Cref{tab:recognition} trains the same probe on a learned mixture of each encoder's blocks.
\ltx before fine-tuning, $\ditw{\thbase}$, already scores above V-JEPA~2.1, and fine-tuning on sign language video
(\method, $\ditw{\thbase \oplus \thprod}$) adds 8 to 10
points of top-1, both on signs named in the generator's training captions and on signs never named there.

\begin{table}[h]
  \centering\small
  \setlength{\tabcolsep}{3.5pt}
  \begin{tabular}{@{}lcc@{}}
    \toprule
    & seen & unseen \\
    \cmidrule(lr){2-2}\cmidrule(l){3-3}
    Features & top-1 / top-3\hibetter & top-1 / top-3\hibetter \\
    \midrule
    \chancerow chance & 0.5 / 1.6 & 0.5 / 1.6 \\
    V-JEPA 2.1~\cite{murlabadia2026vjepa21} & 55.9\std{1.4} / 71.2\std{0.5} & 54.5\std{0.7} / 72.4\std{0.8} \\
    \ltx, off the shelf & 58.1\std{1.3} / 74.3\std{0.5} & 57.0\std{1.6} / 75.1\std{1.1} \\
    \method & \textbf{67.8}\std{0.6} / \textbf{81.2}\std{0.4} & \textbf{65.4}\std{0.5} / \textbf{81.3}\std{0.3} \\
    \bottomrule
  \end{tabular}
  \caption{\textbf{Sign recognition from frozen features.} Top-1 / top-3 (\%) of an attentive probe on a learned
    block mixture, on the 1{,}600 evaluation clips of each sign set (190 seen and 193 unseen signs), mean $\pm$ standard
    deviation over four probe seeds. Unseen signs were
    never named in a training caption of the generator.}
  \label{tab:recognition}
\end{table}

\subsection{Readout adapter}
\label{app:readout:cleandift}

We follow \cleandift~\cite{stracke2025cleandift}.
The student is the pruned \gls{dit} of \cref{app:readout:prune} with the readout adapter $\thread$, a rank-64
\gls{lora}, so $\ditw{\thbase \oplus \thprod \oplus \thread}$, and takes the clean latent.
The teacher is the full $\ditw{\thbase \oplus \thprod}$, and takes noised copies of the same latent.
For each clip, three teacher noise levels are drawn stratified over $(0, 1)$ with independent noise, and one student
forward pass serves all three.
Projection heads conditioned on the teacher's noise level (three stacked feed-forward layers with expansion 0.25,
modulated by an embedding of $\sig$) map the student's features at each of the 24 blocks that run onto the teacher's
features at the same block.
The loss is the negative cosine similarity.
The student's own noise level is a learned scalar, as in \cleandift's released code, initialised at 0.26 and trained at
10 times the adapter's learning rate, and it settles at 0.220.
For the 22B model we adapt the released configuration.
The adapter is a \gls{lora}, as \cleandift uses for its largest models, instead of a full fine-tune.
It trains with AdamW without weight decay at learning rate $10^{-4}$ instead of $10^{-5}$, with 50 warm-up steps,
cosine decay to 10\% and gradient clipping at 1.0.
Each step takes one clip with gradient accumulation 2 instead of 8 images, and the heads use expansion 0.25 instead of
1.
The adapter trains for 1{,}500 steps on 4{,}000 \bobsl clips from 1{,}063 episodes, disjoint from the generator's
training clips.
At extraction the heads are dropped, and the student takes the clean latent with its learned noise level.

\subsection{Next-token decoder}
\label{app:readout:decoder}

\paragraph{Tokens.}
The decoder's token set has three special tokens (padding, \visual, \eos), 81 frame tokens (0 to 80, in the caption's
frame numbering), one token for each of the 1{,}131 glosses used at least three times in training, and
\caps{<unk>} for the rest.
Each sign clause becomes three tokens, its start frame $\sstart_i$, end frame $\send_i$ and gloss $\gloss_i$, and the fixed words of the clause
template are filled back in after decoding.

\paragraph{Grammar.}
A state machine fixes the kind of the next token.
After \visual or a gloss comes a start frame no earlier than the previous start, or \eos.
After a start frame $\sstart_i$ comes an end frame $\send_i \ge \sstart_i$, and after an end frame comes a gloss.
A clip holds at most $\nsigns = 8$ signs.
Logits of illegal tokens are set to $-\infty$ in training and in decoding.

\paragraph{Architecture and training.}
The decoder cross-attends the mixed features $\mixfeat$ of \cref{sec:understanding:features} over the 24 blocks that run and every token of
the clip, 2{,}816 tokens, each block projected from 1{,}024 to 512 channels, with no encoder layers in between.
It is a pre-norm causal transformer decoder with 4 layers, width 512, 8 heads, feed-forward width 2{,}048, dropout 0.1
and learned token positions, followed by a layer norm and a linear head (30.8M parameters in all).
It trains with next-token cross-entropy for 8 epochs, with AdamW at batch 64 (16 clips and gradient accumulation 4),
learning rate $3 \times 10^{-4}$ with 500 warm-up steps and cosine decay, weight decay 0.05 and gradient clipping at
1.0.
The logits of the block weights train at $5 \times 10^{-2}$ without weight decay.
We report the final epoch, with no model selection, and decode greedily.

\subsection{Splits}
\label{app:readout:splits}

Every split below is disjoint from the stage-1 model's training clips, and its evaluation side also by video.

\paragraph{Sign sets.}
The classification probes use two balanced sets of 200 glosses, one inside the generator's caption vocabulary
(\emph{seen}) and one outside it (\emph{unseen}).
Each set has 25 training and 8 evaluation clips per gloss, 5{,}000 and 1{,}600 clips in all.
Glosses of one gloss group count as one sign, so the sets hold 190 seen and 193 unseen signs.
Each clip has 64 frames (32 source frames) centred on one spotted sign.
Training clips miss every generator training clip, evaluation clips come from videos with no generator training clip,
and training and evaluation clips come from different episodes.

\paragraph{Glossing.}
The decoders use 39k 81-frame \bobsl clips that miss every generator training clip by at least 40 source frames.
Each clip is labelled with every spotting of score at least 0.65 that lies at least 75\% inside it.
The clips are split by video into training (1{,}344 episodes, 21{,}677 clips, 33{,}611 signs), validation (26
episodes, 1{,}362 clips) and test (274 episodes, 16{,}070 clips).
The test episodes are all the episodes that hold an evaluation clip of the two sign sets.
\Cref{tab:glossing} uses the 3{,}200 test clips that contain one of these evaluation clips.

\subsection{Evaluation protocols}
\label{app:readout:eval}

\paragraph{Classification.}
Classification probes train for 25 epochs at batch 64 and learning rate $10^{-3}$, with no model selection.
They report top-1 / top-3 over the signs of a set on its 1{,}600 evaluation clips (chance 0.5 / 1.6\%), and a
prediction is correct when it names a gloss of the right gloss group.

\paragraph{Glossing.}
In free decoding, the decoder writes the timed gloss sequence $\plan$ of each clip unprompted.
A written sign is correct when it names the gloss group of a labelled sign in the clip.
Written and labelled signs are matched one to one, greedily by temporal \gls{iou}, and F1@0.5 also requires an
\gls{iou} of at least 0.5.
Precision is a lower bound, since spottings miss many signs.
F1 is computed over all 3{,}200 test clips.
Spotting ranks the clips, for each gloss group, by the highest probability that the decoder gives a gloss of that gloss group
at any gloss position of its decoded sequence.
A clip is positive when its sign from the two sign sets belongs to that gloss group, and \gls{map} averages over the 352
gloss groups (chance 0.28\%).
The hit rate is the share of clips whose sign from the sign sets is named by a written sign.
Spotting and hit rate use the 3{,}168 clips whose gloss group the decoder's vocabulary names.

\paragraph{Confidence intervals.}
Paired bootstrap intervals (95\%) for \cref{tab:glossing} resample the 274 test episodes for F1 and hit rate, and the
352 gloss groups for \gls{map}, since resampling clips with replacement inflates average precision.
\method's features exceed SHuBERT's by 1.5 points of F1 [0.1, 3.1], and differ from them by 0.5 points of \gls{map}
[$-1.3$, 2.4] and 0.0 points of hit rate [$-1.9$, 2.1], so the two are on par in spotting.
They exceed V-JEPA~2.1's by 8.1 points of \gls{map} [6.2, 10.1], 8.7 of F1 [7.3, 10.0] and 9.6 of hit rate [7.6, 11.4].
The intervals cover the choice of test clips, not the decoder's random seed.

\subsection{Pruning the \glsentryshort{dit}}
\label{app:readout:prune}

\paragraph{Setting.}
A pruned \gls{dit} replaces each skipped block of $\ditw{\thbase \oplus \thprod}$ by the identity, so that the block passes its input on unchanged, and
an early exit runs no block after a given one.
The block mixture is retrained on the blocks that run, with the classification protocol of \cref{app:readout:eval}
on the 190 seen signs.
The input is clean, and the \gls{adaln} layers receive $\sigtold = 0.5$, or the learned noise level when a readout
adapter is used.

\paragraph{Choosing the blocks.}
We skip one block at a time in the full \gls{dit} and measure how far the predictions of its trained 48-block mixture
move (KL divergence on 128 evaluation clips).
Skipping block 0 leaves the probe at chance, and blocks 1, 2 and 21 to 30 move the predictions most.
Blocks 5 to 17 and 37 to 47 each move them least, and these are the 24 blocks we drop.
Their effects compound, since skipping blocks 5 to 17 together moves the predictions about five times more than the
sum of skipping each alone.

\paragraph{Without re-adaptation.}
\Cref{tab:prune:kept} retrains only the mixture on the frozen pruned \gls{dit}.
With up to half of the blocks dropped (35 down to 24 kept), the readout holds at 58.4--58.9\%, 8.9--9.4 points below
the full \gls{dit}.
Dropping blocks 4 to 21 instead, with 19 blocks kept, collapses it to 11.9\%.

\paragraph{With the readout adapter.}
\Cref{tab:prune} re-adapts the \gls{dit} with half of its blocks dropped, using the readout adapter of
\cref{app:readout:cleandift}.
On sign classification the adapter brings the pruned \gls{dit} back to the full one.
It scores 67.5\% top-1 against 67.8\% for the full \gls{dit} and 58.4\% without the adapter.
On the full \gls{dit}, an adapter that aligns all 48 blocks gives 68.0\%, so without pruning the adapter adds
little.

\begin{table}[h]
  \centering\small
  \begin{tabular}{@{}lccc@{}}
    \toprule
    Blocks dropped & adapter & top-1\hibetter & top-3\hibetter \\
    \midrule
    \chancerow chance & & 0.5 & 1.6 \\
    none & & 67.8\std{0.6} & 81.2\std{0.4} \\
    none & \checkmark & \textbf{68.0}\std{1.1} & \textbf{81.4}\std{0.7} \\
    50\% & & 58.4\std{0.5} & 73.9\std{0.9} \\
    50\% & \checkmark & 67.5\std{0.0} & 80.8\std{0.3} \\
    \bottomrule
  \end{tabular}
  \caption{\textbf{The readout adapter recovers sign classification after pruning.} Top-1 / top-3 (\%) of the block mixture
    over the blocks that run, 190 seen signs. Dropping 50\% of the blocks skips blocks 5--17 and stops after block 36,
    so 24 of 48 blocks run. Each adapter aligns every block that runs to the same block of the full \gls{dit}.
    Mean $\pm$ standard deviation over four probe seeds.}
  \label{tab:prune}
\end{table}

\begin{table}[h]
  \centering\small
  \begin{tabular}{@{}clc@{}}
    \toprule
    Blocks kept & Blocks & top-1\hibetter \\
    \midrule
    \chancerow \multicolumn{2}{@{}l}{chance} & 0.5 \\
    48 & 0--47 & 67.8\std{0.6} \\
    35 & 0--4, 18--47 & 58.5\std{1.2} \\
    30 & 0--4, 18--42 & 58.9\std{0.8} \\
    24 & 0--4, 18--36 & 58.4\std{0.5} \\
    19 & 0--3, 22--36 & 11.9\std{0.5} \\
    \bottomrule
  \end{tabular}
  \caption{\textbf{Pruning without re-adaptation.} Top-1 (\%) of the block mixture retrained on the frozen pruned
    \gls{dit}, with no readout adapter, 190 seen signs, mean $\pm$ standard deviation over four probe seeds.}
  \label{tab:prune:kept}
\end{table}

\subsection{The full \glsentryshort{dit}}
\label{app:readout:full}

\paragraph{Setting.}
In \cref{tab:glossing} the \gls{dit} is pruned to 24 blocks, as many as V-JEPA~2.1 (ViT-L) has, and passes the clip
through the readout adapter.
\Cref{tab:glossing:full} trains the same decoder on the full $\ditw{\thbase \oplus \thprod}$ instead, all 48 blocks with no
readout adapter, so no \cleandift training (\cref{app:readout:cleandift}).
A second row does the same with \ltx{} off the shelf, $\ditw{\thbase}$, before fine-tuning on sign language video.
Its input is clean and the \gls{adaln} layers receive $\sigtold = 0.5$, as for the classification probes.
Every token of every block is kept and reduced by its own \gls{pca} fit, and the decoder, its training and the
scoring are those of \cref{tab:glossing}.

\paragraph{Other test clips.}
Each of the 3{,}200 test clips of \cref{tab:glossing} contains an evaluation clip of the two sign sets, on which the
classification probes chose the readout design.
Every decoder is therefore also tested, unchanged, on 3{,}200 other test clips, drawn at random from the 12{,}803
test clips that hold no sign of the sign sets and overlap none of the 3{,}200.
Only F1 is defined on them, as spotting and hit rate need a sign from the sign sets.

\paragraph{Results.}
Without pruning, the readout needs no adapter.
The full \gls{dit} scores above the block-matched one on every measure, by 1.6 points of \gls{map}, 2.2 of F1 and
2.4 of hit rate, so \cref{tab:glossing} does not owe its result to the pruning or the adapter.
\ltx{} off the shelf already scores above V-JEPA~2.1 on every measure, and fine-tuning on sign language video adds
about 6 points of \gls{map} and of F1, as it adds 8 to 10 points of top-1 to the classification probes
(\cref{tab:recognition}).
On the other test clips every encoder but the \gls{vae} loses 2 to 5 points of F1, the order of the encoders stays the same, and the
full \gls{dit} reaches 41.4 against 38.4 for the block-matched \gls{dit} and 38.1 for SHuBERT.

\begin{table}[h]
  \centering\small
  \setlength{\tabcolsep}{3pt}
  \begin{tabular}{@{}lccccc@{}}
    \toprule
    & & \multicolumn{3}{c}{\cref{tab:glossing} test clips} & Other \\
    \cmidrule(lr){3-5}\cmidrule(l){6-6}
    Features & Blocks & \acrshort{map}\hibetter & \makecell[b]{F1@0.5\\IoU\hibetter} & \makecell[b]{hit\\rate\hibetter} & \makecell[b]{F1@0.5\\IoU\hibetter} \\
    \midrule
    \chancerow Chance & & 0.3 & -- & -- & -- \\
    \ltx \acrshort{vae} & -- & 1.7 & 1.0 & 1.7 & 1.0 \\
    V-JEPA 2.1~\cite{murlabadia2026vjepa21} & 24 & 52.1 & 33.4 & 46.6 & 28.6 \\
    SHuBERT~\cite{gueuwou2025shubert} & 12 & 59.7 & 40.5 & 56.2 & 38.1 \\
    \ltx, off the shelf & 48 & 55.8 & 37.8 & 51.0 & 34.6 \\
    \method w/ adapter & 24 & 60.3 & 42.1 & 56.2 & 38.4 \\
    \method w/o adapter & 48 & \textbf{61.9} & \textbf{44.3} & \textbf{58.6} & \textbf{41.4} \\
    \bottomrule
  \end{tabular}
  \caption{\textbf{The full \gls{dit} without the readout adapter.} \Cref{tab:glossing} with rows for the full
    \gls{dit}, all 48 blocks and no readout adapter, before and after fine-tuning, and F1 on 3{,}200 other test clips (\%). Blocks counts the
    blocks of each encoder that run. The row with the adapter is the \method row of \cref{tab:glossing}.}
  \label{tab:glossing:full}
\end{table}

\subsection{A language-model head}
\label{app:readout:gemma}

We also tried decoding with \gemma itself.
The frozen 12B language model takes the caption so far, and one or two cross-attention layers over the block mixture
add to its last hidden state before its own output head predicts the next token.
The copy of \gemma that serves as the text encoder of \ltx has a degenerate output head, so we use the released
instruction-tuned model.
These runs use the pooled features of all 48 blocks, and the comparison is with a next-token
decoder trained on the same features.
The head uses the video.
In its first version 41.7\% of test glosses are exact, against 0.2\% for the language model alone and 0.4\% with
another clip's features.
With a compact caption format and the sign's span given, it picks the right sign for 80.9\% of the clips of the 190
seen signs and 75.9\% of the 193 unseen signs (chance 0.5\%).
It still trails the decoder by 5 points of F1 in free decoding (33.9 against 39.1\% on the 16{,}070 test clips),
and it writes no gloss that was never a training target.
We therefore keep the small decoder.

\section{Can Video Be Produced Directly from Glosses?}
\label{app:eval}

This section expands the production metrics and baselines of \cref{sec:exp:setup}.
For each evaluation it states what is tested, how it is implemented, and how SignSparK~\cite{low2026signspark}, which
generates body motion rather than video, is scored on the same footing as \method.
Isolated signs (\cref{app:eval:isolated}) test whether each sign of the vocabulary is made at the timing the caption
gives, back-translation (\cref{app:eval:bt}) whether a video generated from a whole sentence conveys that sentence, and
mouthing (\cref{app:eval:mouthing}) whether the silent mouth forms the word of the \speech clause at its timing.
The section ends with the transitions between the signs of a long video, compared with real signing and with spliced
recordings (\cref{app:joins}).

\paragraph{Shared protocol.}
No test signer appears in the generator's training.
With a reference image, \method is conditioned on the cut-out image of one of four signers from the \bobsl test
episodes, drawn per video, in the default layout of \cref{app:training:inference}, and the \gls{asl} sentences add a
How2Sign test signer as a fifth.
The scorers were trained on real-speed video, so each generated video is brought back to real speed by keeping every
second frame before it is scored.
We generate one video per caption, with the noise seeded per video, and report every video, with no selection.

\subsection{Isolated signs}
\label{app:eval:isolated}

\paragraph{What it tests.}
A sentence uses frequent signs many times and rare ones seldom.
Isolated signs instead prompt every gloss group of a language equally, each alone in its caption,
$\plan = \set{(\sstart_1, \send_1, \gloss_1)}$, and ask whether the generated video shows that sign within its span.
The span is placed at the beginning, middle or end of the clip, so the test covers timing as well as the sign.

\paragraph{Test captions.}
Each of the 1{,}000 gloss groups of $\groupsbsl$ and of $\groupsasl$ is prompted three times in an 81-frame clip, with
its span starting at frame 8, centred on frame 40 or ending at frame 80.
The span lasts the mean duration of the gloss group's training spottings.
The \visual line names the gloss group by its gloss, and a \speech clause mouths the gloss over the span
(\cref{app:captions}).
This gives 3{,}000 videos per language in each setting, with a reference image and from the caption alone.

\paragraph{Scoring.}
\signmatch~\cite{wong2025signmatch} embeds a short video window and a dictionary clip in a shared space.
The span from $\sstart_1$ to $\send_1$ is cut from the real-speed video, and its embedding is ranked against the
dictionary clips of every gloss of the language, 3{,}148 glosses in \gls{bsl} and 2{,}702 in \gls{asl}, with each
gloss group scoring its best clip.
Top-$k$ accuracy is the share of videos whose prompted gloss group ranks within the first $k$ of 1{,}000 (chance 0.1 /
0.3\% for top-1 / top-3).
The scorer sees only the span, so a sign made at the wrong timing counts as a miss.
At 3{,}000 videos one standard error is below 1 point.

\paragraph{Independent scorers.}
\signmatch also produced the spottings of the training captions, so a generator could learn to suit it.
A pose-based model, trained by others and used nowhere in our data pipeline, therefore repeats the test.
SignCLIP~\cite{jiang2024signclip}, which has been validated for sign retrieval~\cite{jiang2025meaningful}, ranks the
same spans against the same dictionary clips with its authors' \gls{bsl} and \gls{asl} fine-tunes, on MediaPipe
keypoints prepared as in its own preprocessing.
A second pose-based model, LiTFiE~\cite{jang2025found}, is an isolated-sign classifier over 8{,}697 \bobsl words.
It ranks 45.4\% of 555 human-verified \bobsl dictionary spottings first among its words (chance 0.01\%).
Each gloss group takes the highest logit among its words, and gloss groups that share a word tie, so a tie at the top
counts as correct and chance lies above one over the number of gloss groups.
SignCLIP and LiTFiE both score the recipe ablations of \cref{tab:recipe}.

\paragraph{Outside the span.}
A scorer could also name the prompted sign if the video showed it throughout, whatever the span.
\Cref{tab:offspan} therefore ranks a window elsewhere in each video, chosen as for mouthing
(\cref{app:eval:mouthing}), against the same dictionary clips.
The window lies on the side of the span with more room, at the far end of the clip, and is as long as the span where
that side allows.
It shares no real-speed frame with the span and leaves out the first frame, which is the reference image.
Outside the span both scorers name the prompted sign in under 2\% of the videos, against 20 to 65\% within it, so the
sign is made within its span and not throughout the video.

\begin{table}[t]
  \centering\small
  \setlength{\tabcolsep}{4pt}
  \setlength{\aboverulesep}{0pt}\setlength{\belowrulesep}{0pt}\renewcommand{\arraystretch}{1.2}
  \begin{tabular}{l>{\columncolor{tablegrey}}ccc}
    \toprule
    & & \multicolumn{2}{c}{Top-1 / top-3 (\%)} \\
    \cmidrule(lr){3-4}
    Scorer & Chance & In span\hibetter & Elsewhere\lobetter \\
    \midrule
    \textit{BSL, isolated signs} & & & \\
    \signmatch~\cite{wong2025signmatch} & 0.1 / 0.3 & 65.4 / 86.8 & 0.70 / 1.68 \\
    SignCLIP-BSL~\cite{jiang2024signclip} & 0.1 / 0.3 & 34.6 / 51.7 & 0.85 / 1.55 \\
    \midrule
    \textit{ASL, isolated signs} & & & \\
    \signmatch~\cite{wong2025signmatch} & 0.1 / 0.3 & 57.8 / 79.9 & 1.57 / 2.98 \\
    SignCLIP-ASL~\cite{jiang2024signclip} & 0.1 / 0.3 & 20.0 / 35.4 & 0.80 / 1.75 \\
    \bottomrule
  \end{tabular}
  \caption{\textbf{The prompted sign is made within its span.} Top-1 / top-3 accuracy (\%) of \method's isolated
    signs (\cref{tab:generation}) on the span and on a window elsewhere in the same video that shares no frame with
    it. Each cell averages the reference-image and caption-only settings (3{,}000 videos each).}
  \label{tab:offspan}
\end{table}

\paragraph{Signs shown in context.}
\Cref{tab:incontext} tests 345 \gls{oov} \gls{bsl} gloss groups, none of whose dictionary clips reaches a \signmatch
cosine of 0.7 with a vocabulary sign.
Training shows 314 of them in context but never names them, and each of these takes one in-context clip of a training
signer (\cref{app:data:refs}).
The other 31 never appear in training, and each takes its most confident \bobsl spotting
outside every training clip.
The caption names no gloss, and its one clause is the in-context clause, centred on frame 40.
\signmatch and SignCLIP-BSL rank the span against the dictionary clips of all 345 gloss groups (chance 0.3\%), and the
same caption without the in-context clip is the control.

\begin{figure*}[t]
  \centering
  \includegraphics[width=\linewidth]{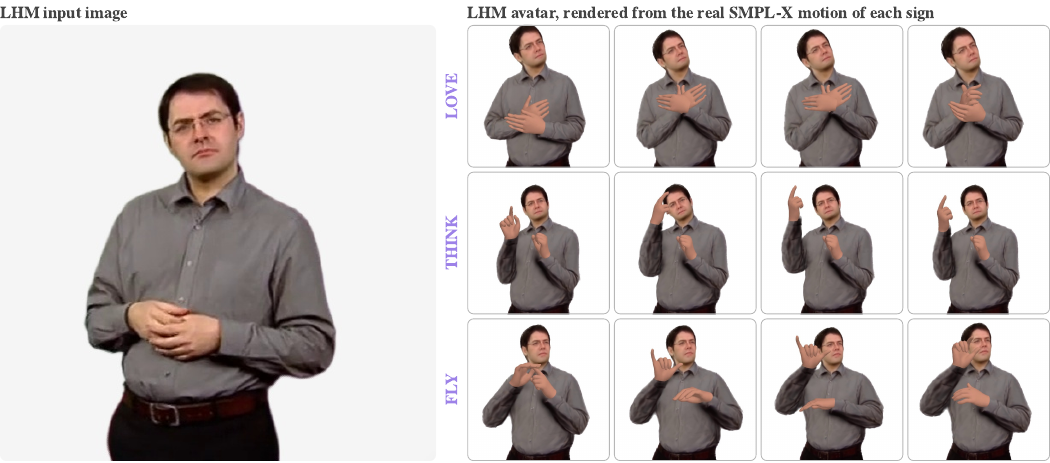}
  \caption{\textbf{The LHM avatar that shows SignSparK's motion.} SignSparK generates SMPL-X
    motion, not video, but \signmatch embeds video frames. To score SignSparK with \signmatch
    (\cref{tab:generation}), its motion drives a 3D Gaussian avatar that LHM~\cite{qiu2025lhm} builds once from a
    single image of a held-out signer (left), and the avatar's video is scored like \method's. This figure checks the
    avatar on its own. It is driven by real motion, the SMPL-X fit of the recording that gives each sign its keyframes,
    so the frames show how faithfully the avatar renders a sign, with no generated motion. Each row shows four frames
    of one sign, and the hands are drawn as the SMPL-X hand mesh.}
  \label{fig:avatar}
\end{figure*}

\paragraph{SignSparK.}
SignSparK generates SMPL-X~\cite{pavlakos2019smplx} motion of the body, hands and face from text and sparse pose keyframes.
From text alone its motion carries little of the sentence, as its own back-translation model translates it at 0.79
BLEU-4 on the How2Sign test set, against 0.52 for the motion of another test sentence and 3.52 for the real motion.
We therefore give it keyframes as well, more than \method receives.
For each gloss group it takes the gloss as its text and the first, middle and last pose of one real instance of the
sign, the keyframe setting of its paper.
The instance is the most confident training spotting of the gloss group, in \bobsl or in the
\gls{asl} subset of \ytsl, tracked with NLF~\cite{sarandi2024nlf} and WiLoR~\cite{potamias2025wilor}.
We sample once from the released checkpoints with SignSparK's own settings.
Each scorer then receives the motion in the form closest to its own input.
\signmatch embeds video, so the motion has to be shown as a signer.
Existing video generators adhere poorly to body meshes in sign language, above all in the hands, and
SignRefine~\cite{pelykh2026signrefine}, which adapts a video foundation model to sign language from pose skeletons, is
not released.
The fairest test is therefore the most controllable one, a realistic 3D Gaussian splatting~\cite{kerbl2023gaussian}
avatar that follows the motion exactly, built once from one image of a held-out signer with LHM~\cite{qiu2025lhm}
(\cref{fig:avatar}).
SignCLIP and LiTFiE take MediaPipe keypoints, so they get the SMPL-X joints of the motion projected into MediaPipe's
layout, with no rendering in between.

\subsection{Back-translation}
\label{app:eval:bt}

\paragraph{What it tests.}
Isolated signs test the vocabulary one sign at a time. Back-translation tests whole sentences, by asking whether a
video generated from an English sentence conveys that sentence to a sign language translation model trained by others
on real signing.
It covers the full production path, from English to a timed gloss sequence (\cref{app:t2g}) to one long video
(\cref{app:longform}), with the order of the signs, the transitions between them and the mouthing.
It needs no gloss label and no model of our pipeline. The translator writes English, and BLEU-4 compares it with the
original sentence.
Translating sign language into English is hard, and BLEU-4 is low even for real signing, so every score is compared
with the ceiling, the same translator on the real test recording of each sentence.

\paragraph{Test sentences.}
In \gls{bsl} the test set is the 4{,}274 distinct \bobsl test subtitles with manual \cslr annotations~\cite{raude2024cslr2}, and
in \gls{asl} all 2{,}183 How2Sign~\cite{duarte2021how2sign} test sentences.
Each sentence becomes a timed gloss sequence by the pipeline of \cref{app:t2g}, which sees no test video.
\method generates one video per sentence with a reference image, in a single pass with windowed attention when it is
longer than one clip (\cref{app:longform}).
In 27 \gls{bsl} subtitles no word maps to a sign the generator can make, and their translation counts as empty.

\paragraph{Translators.}
In \gls{bsl}, LiTFiE~\cite{jang2025found} translates into English from MediaPipe keypoints of the body, hands and face
and from Auto-AVSR~\cite{ma2023autoavsr} features of mouth crops.
We run its released \bobsl checkpoint.
LiTFiE was trained with 20\,s of surrounding video as context, which a generated sentence does not have, so every row,
the real recordings included, gets the frames of the sentence alone.
This is why its ceiling, 5.40, lies below the 6.8 reported in~\cite{jang2025found}.
In \gls{asl}, SignSparK's own released back-translation model, trained on How2Sign, translates SMPL-X motion.
On the real How2Sign test motion it reaches 3.52 BLEU-4, against 3.53 in its release and 3.37 in its paper.
SignSparK's motion enters it directly, while \method's videos are first tracked with NLF and WiLoR and converted into
its pose format.
The \gls{asl} comparison therefore takes place on SignSparK's home ground, a translator trained on the motion
representation that SignSparK generates.

\paragraph{SignSparK on the same sentences.}
SignSparK gets the English sentence itself as its text, which \method never sees, and the timed gloss sequence of
\method through its keyframes, three pose keyframes per sign at the timing \method is given.
They come from the most confident training spotting of each sign, or, for a sign that \method sees in an in-context
clip, from that same clip.
The spans of a timed gloss sequence follow each other back to back, so keyframes at the first and last frame of every
span would force SignSparK to jump from one sign to the next within a frame, a motion it never sees in training, where
signs are separated by gaps.
We therefore fit each instance into the core of its span, leaving out a fifth of the span at each end, so that
SignSparK makes the transitions itself, as in its own data.
This helps SignSparK in \gls{bsl} and leaves its \gls{asl} score unchanged within noise.
LiTFiE gets keypoints projected from the motion, as SignCLIP does (\cref{app:eval:isolated}), and in place of the
mouth features, which need a rendered face, the mean Auto-AVSR feature of the \bobsl training clips.
With the same mean feature in place of its own mouth crops, \method still reaches 2.19 BLEU-4, against 0.51 for
SignSparK, so the gap does not come from the mouth.

\paragraph{Keyframes from the test recording.}
SignSparK's paper reports back-translation with keyframes taken from the test recording itself, an oracle that
production does not have.
With the released model we reproduce this setting at 3.40 BLEU-4 on How2Sign, against 3.52 for the real motion.
With keyframes from training spottings instead, SignSparK reaches 1.18 (\cref{tab:backtranslation}).

\paragraph{Meshes carry little facial movement.}
LiTFiE relies heavily on the face, so meshes set it a low ceiling.
On the 4{,}243 \gls{bsl} test subtitles with a sign span in the \cslr annotations, with the mean mouth feature in
every row, the test signer's real motion passed through it
reaches 1.13 BLEU-4, against 3.89 for the keypoints of the real video.
Most of this loss lies in the face.
The body fits of the test recording give the head and the jaw but no facial expression, and the projection places a
fixed face on the head that moves only with the jaw and expression parameters of the motion.
We measure mouth movement as the mean distance of the lip keypoints from their median shape in the clip, after
aligning the face of every frame.
On 1{,}000 of the subtitles, the projected lips of the real motion move 14\% as much as in the real video, those of
SignSparK's motion 22\%, and those in \method's videos 83\%.
LiTFiE takes mouthing from these face keypoints as well as from the mouth crops.
In the real video, replacing the lip keypoints in every frame by their median shape, placed with the head, lowers
the score to 3.13, doing the same for the whole face lowers it to 2.60, and taking the face from the motion lowers
it to 2.31.
Conversely, putting the real face back into the real motion raises it from 1.13 to 2.31.
\method's videos reach 2.01 with the lips held still and 1.83 with the whole face held still, so even with a face
that does not move they stay above SignSparK at 0.51 and above the real motion at 1.13.

\paragraph{Visual quality.}
VBench~\cite{huang2024vbench} and VBench-2.0~\cite{zheng2025vbench2} compare the long videos of 110 How2Sign test
sentences with the real recordings of the same sentences, centre-cropped to a square and resized to $512^2$\,px.
The VBench quality score combines, with VBench's own normalisation and weights, six of its seven quality dimensions,
all but temporal flickering, and the VBench-2.0 human fidelity is the mean of its human anatomy, clothes and identity
scores.

\subsection{Mouthing}
\label{app:eval:mouthing}

\paragraph{What it tests.}
Signers mouth the English word of many signs while making them, and the \speech clause asks for this with the audio
stream off.
The test asks whether the generated mouth forms the caption's word within the sign's span, and not elsewhere in the
video.

\paragraph{Videos and lip reader.}
The test uses 1{,}002 of the \gls{bsl} isolated-sign videos with a reference image (\cref{app:eval:isolated}), every
third gloss group at each of the three positions, and the \speech word is the gloss.
The lip reader is the released visual speech recognition model of Auto-AVSR~\cite{ma2023autoavsr}, trained on English
speakers and never on signers or on our data, applied to mouth crops with its own preprocessing.
Each candidate word is scored by its likelihood over exactly the span.
A lip reader favours some words whatever the video, so each word's score is taken relative to its mean over the other
videos of the same row.

\paragraph{Ten-way choice.}
The caption's word competes with nine decoys of the same number of subword tokens, drawn once per video and shared by
every row, and a video counts as correct when the caption's word scores highest (chance 10\%).
The same choice on a window of the same length elsewhere in the same video, away from the span, tests whether the word
is mouthed only at its timing, so it should stay near chance.

\paragraph{Baselines and ceiling.}
The pretrained \ltx gets the same captions, preamble included, the same reference image at frame 0 and the same seeds,
with no fine-tuning.
With the audio stream off, as for \method, its mouth does not form the word.
With the audio stream on, its own lip-sync path, it speaks the word clearly but late in the clip, whatever the caption
asks. The word scores highest in 25.7\% of the spans at the beginning and 63.5\% of those at the end.
The ceiling is real \bobsl signers. High-confidence mouthings of the \bobsl test episodes, found by another lip
reader~\cite{momeni2022dense}, are each paired with a generated video of the same word, cut so that the span has the
same length and position, and scored with the same decoys (782 pairs).
Since a lip reader selected these mouthings, the ceiling is an upper bound.

\subsection{Transitions between signs}
\label{app:joins}

\paragraph{Long videos.}
\method generates a video longer than one training clip in a single denoising pass with windowed attention
(\cref{app:longform}), so no part of the video is generated on its own and joined afterwards.
Systems that build a sentence from a dictionary instead join separately recorded signs, and each join can show as a
burst of motion.
This subsection measures such bursts.

\paragraph{Measure.}
Given a video and its timed gloss sequence, we compare the motion at each switch from one sign to the next with the
motion inside the signs.
The wrists are tracked with NLF~\cite{sarandi2024nlf} and WiLoR~\cite{potamias2025wilor}, divided by the shoulder width,
resampled to 25\,fps and low-pass filtered at 6\,Hz.
Their motion jitter, the third derivative of position, is large wherever a movement starts, stops or turns abruptly.
A switch lies midway between the end of one sign and the start of the next, and its seam is the switch frame with the
three frames on either side.
The seam ratio of a video is the root-mean-square motion jitter of both wrists over its seams, divided by that over the
rest of its sign spans.
Both terms come from the same video, so signing speed, signer size and tracker noise largely cancel, and real signing
scores close to 1.

\paragraph{Splices of real recordings.}
To give splicing its best case, we rebuild 148 test sentences of the \cslr annotations~\cite{raude2024cslr2} from other recordings of
each of their glosses by the same \bobsl signer~\cite{albanie2021bobsl}, found through the same annotations,
and cut every recording out as the training clips are (\cref{app:data:cutout}).
The recordings are joined by a hard cut, by a crossfade over the four frames (0.16\,s) centred on each switch, or by
RIFE~\cite{huang2022rife} frame interpolation over the same four frames.
The real sentence, cut out in the same way, is the reference.

\paragraph{Generated videos.}
\method contributes 300 \gls{bsl} videos of the back-translation test (\cref{app:eval:bt}), drawn at random from
those with at least four signs and no in-context clip, with 4 to 17 signs and 81 to 425 frames.
They are generated with windowed attention by the stage-2 model, and their signs follow each other back to back.

\paragraph{Results.}
Long-form generation moves between signs like real signing, with a seam ratio of 0.91 against 0.90
(\cref{tab:joins}), and of 0.86 on 2{,}099 \gls{asl} back-translation videos.
Every splice of the same signer's recordings has 1.8 to 2.4 times the motion jitter at the seams as inside the signs.
Frame interpolation narrows this gap but does not close it.
The generated and the spliced videos show different sentences, but each ratio is taken within its own video.

\begin{table}[h]
  \centering\small
  \setlength{\tabcolsep}{4.5pt}
  \begin{tabular}{lc}
    \toprule
    Video & Seam ratio \\
    \midrule
    \chancerow Real \bobsl sentence & 0.90 \\
    Same-signer recordings, hard cut & 2.38 \\
    Same-signer recordings, crossfade & 2.23 \\
    Same-signer recordings, RIFE & 1.76 \\
    \selectedrow \method, long-form with windowed attention & 0.91 \\
    \bottomrule
  \end{tabular}
  \caption{\textbf{Long-form generation with windowed attention leaves no seams between signs.} Wrist motion jitter (the
    third derivative of position) at the seams, the seven frames centred on each switch from one sign to the next,
    divided by that inside the sign spans, as a median over videos. A ratio above 1 means the hands move more
    abruptly at the seams than within the signs.}
  \label{tab:joins}
\end{table}

\section{Emerging Properties}
\label{app:emerging}

The generator is trained only to make real signers sign over a flat colour.
This section shows two properties that it was not trained for.
It makes a figure sign from a reference image far from its training data, such as a painting
(\cref{app:emerging:unseen}), and
its frozen features hold the shape and pose of the hands, which a pose decoder turns into hand meshes, also during
generation (\cref{app:emerging:hands,app:readout:posegen}).

\subsection{Unseen conditioning}
\label{app:emerging:unseen}

\begin{figure*}[t]
  \centering
  \newcommand{\owl}[1]{\makebox[0.158\linewidth]{\small #1}}
  \newcommand{\owp}[2]{\includegraphics[width=0.158\linewidth]{figures/emerging/img/#1_ref}\hspace{1pt}%
    \includegraphics[width=0.158\linewidth]{figures/emerging/img/#1_#2}}
  \owl{Mona Lisa}\hspace{1pt}\owl{\sgn{i} (BSL)}\hspace{6pt}\owl{Rembrandt}\hspace{1pt}\owl{\sgn{mind} (BSL)}%
    \hspace{6pt}\owl{Lucrezia Panciatichi}\hspace{1pt}\owl{\sgn{breathe} (BSL)}\\[1pt]
  \owp{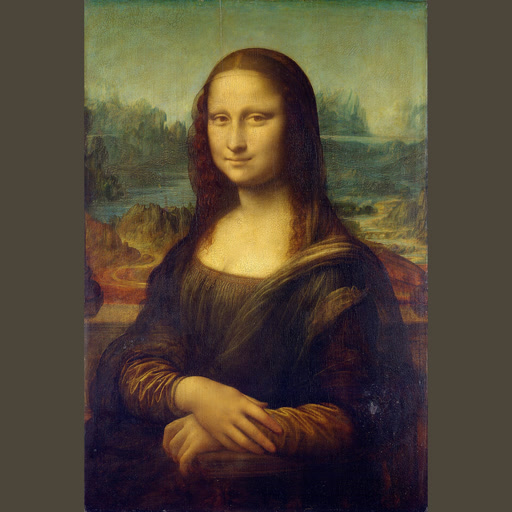}{i}\hspace{6pt}\owp{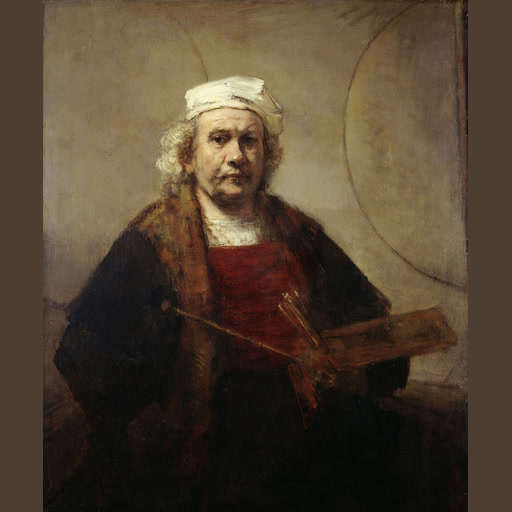}{mind}\hspace{6pt}\owp{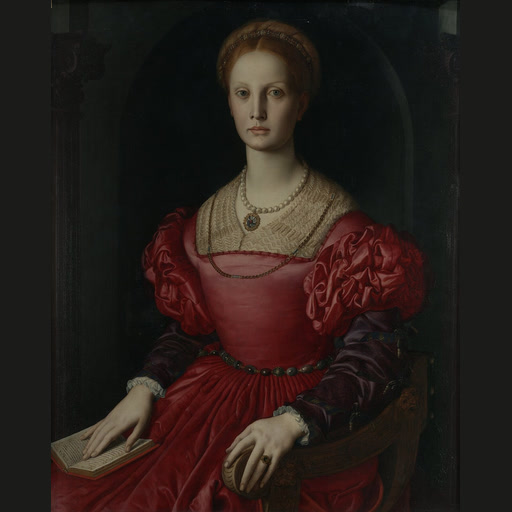}{breathe}\\[4pt]
  \owl{Juan de Pareja}\hspace{1pt}\owl{\sgn{my} (ASL)}\hspace{6pt}\owl{Elizabeth I}\hspace{1pt}\owl{\sgn{what} (ASL)}%
    \hspace{6pt}\owl{Henry VIII}\hspace{1pt}\owl{\sgn{i} (BSL)}\\[1pt]
  \owp{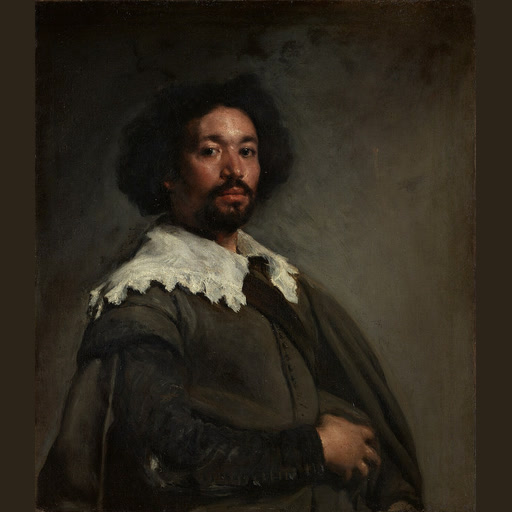}{my}\hspace{6pt}\owp{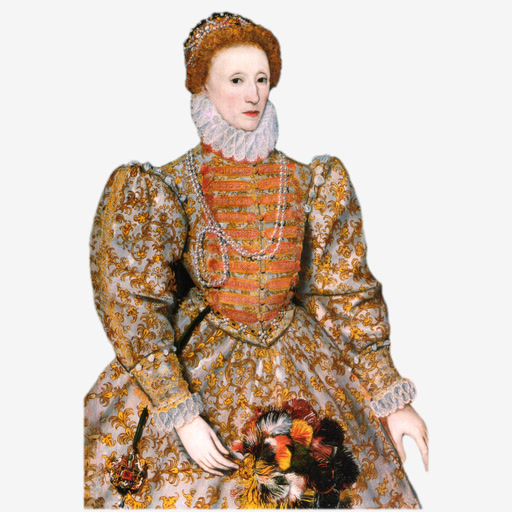}{what}\hspace{6pt}\owp{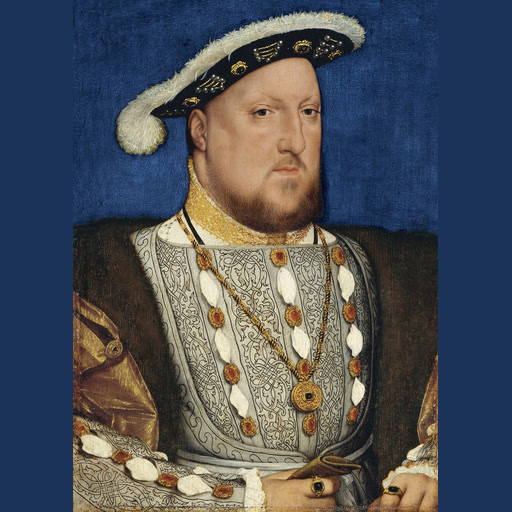}{i}
  \caption{\textbf{Paintings as reference images.} Each pair shows the reference image (left) and a frame of the long
    video generated from it (right), at the middle of the sign named above. The paintings are Leonardo da Vinci's Mona
    Lisa, Rembrandt's Self-Portrait with Two Circles, Bronzino's Portrait of Lucrezia Panciatichi, Vel\'azquez's Juan de
    Pareja, the Darnley Portrait of Elizabeth I and a portrait of Henry VIII from the workshop
    of Hans Holbein the Younger. The frames are whole, as generated.}
  \label{fig:openworld}
\end{figure*}

Every training clip shows a real signer cut out onto a flat colour (\cref{app:data:cutout}), and so does every reference
image in training, so a painting as the reference image lies far outside the training data.
In the videos of \cref{fig:openworld} the reference image is a painting.
Each video is generated from a \bobsl or How2Sign test sentence in the default layout
(\cref{app:training:inference,app:longform}).
The painted figure signs the sentence and mouths its words, and keeps the appearance it has in the painting
(\cref{fig:openworld}).

\subsection{Hand meshes}
\label{app:emerging:hands}
\label{app:readout:pose}

The video generator never sees a mesh, yet its frozen features hold the shape and pose of the hands
(\cref{sec:exp:pose}).
A pose decoder on these features predicts MANO hands~\cite{romero2017mano} in every frame, together with the
SMPL-X~\cite{pavlakos2019smplx} upper body that carries them.
We evaluate the hands (\cref{tab:hands}), and \cref{fig:posegen} shows them on the full mesh and alone.

\paragraph{Architecture.}
The pose decoder follows ACE-Ego-Hand~\cite{liu2025aceegohand} and has its own block mixture over the same features as
the next-token decoder.
Each of the clip's 81 frames owns a set of learned query tokens.
There is one token per hand for its MANO rotations and shape~\cite{romero2017mano}, one for each of the 21 joints of
each hand, one for the SMPL-X~\cite{pavlakos2019smplx} rotations of the body, one for each of 14 upper-body joints, and
4 register tokens.
In each of 4 rounds, the tokens of a frame attend to each other and to the tokens of the latent frame that covers it,
and each token then attends to the same token in every other frame.
Rotations use a continuous 6D representation, hand and body shapes are averaged over the clip, and the joints follow
from MANO and SMPL-X forward kinematics.
The joint tokens also predict 3D and 2D joint positions directly.
At width 384 with 8 heads, the decoder has 27.0M parameters.

\paragraph{Labels and training.}
The labels are WiLoR~\cite{potamias2025wilor} hands and NLF~\cite{sarandi2024nlf} upper bodies, tracked on \bobsl
signer crops and mapped onto the frames of each clip.
Each WiLoR hand is assigned to the NLF arm it lies on, strays are dropped, and the arms are refitted so that the
SMPL-X wrist meets WiLoR's wrist.
Of the glossing clips (\cref{app:readout:splits}), 21{,}437 training, 1{,}355 validation and 3{,}199 test clips carry labels.
The losses cover the rotations, the shapes, the 3D and 2D joint positions and the joint acceleration, and interpolated
frames count half.
The pose decoder trains alongside the next-token decoder for 8 epochs, with AdamW at batch 16, learning rate
$5 \times 10^{-4}$ with 200 warm-up steps and cosine decay, weight decay 0.05 and gradient clipping at 1.0, in full
precision.
We use the final epoch.

\begin{table}[t]
  \centering\small
  \setlength{\tabcolsep}{4pt}
  \begin{tabular}{lccccc}
    \toprule
    & \multicolumn{2}{c}{clean} & \multicolumn{3}{c}{degraded} \\
    \cmidrule(lr){2-3}\cmidrule(lr){4-6}
    & \makecell{error\\(mm)\lobetter} & \makecell{motion\\jitter\lobetter}
    & \makecell{error\\(mm)\lobetter} & \makecell{motion\\jitter\lobetter} & \makecell{\\found\hibetter} \\
    \midrule
    NLF~\cite{sarandi2024nlf} & 32.7 & 8.9 & 37.1 & 14.8 & \textbf{100} \\
    WiLoR~\cite{potamias2025wilor} & \textbf{11.9} & 2.8 & 23.9 & 36.4 & 83.4 \\
    \method & 18.9 & \textbf{1.9} & \textbf{21.0} & \textbf{2.5} & \textbf{100} \\
    \bottomrule
  \end{tabular}
  \caption{\textbf{Hand meshes from the frozen generator.} Mean hand-vertex error and motion jitter, relative to
    the motion capture of SGNify~\cite{forte2023sgnify}, on 42 two-handed signs. Every row is scored on the frames where
    WiLoR finds the hand, and ``found'' is the share of degraded frames with a hand (\%).}
  \label{tab:hands}
\end{table}

\paragraph{Evaluation.}
\Cref{tab:hands} uses the motion-capture benchmark of SGNify~\cite{forte2023sgnify}, video of one signer of German Sign
Language with marker-based capture, and its 42 two-handed signs, which no model trains on.
Each sign's video is cut out and interpolated like the training clips and covered by 81-frame clips at a stride of 40
frames, and each frame takes the prediction of the clip in which it is most central.
The decoder's rotations pose an SMPL-X body whose wrists take the orientation predicted by the hand tokens.
For every method, one rotation aligns the predicted upper body with the captured one over all frames, and the error is
the mean distance of the hand vertices, with each hand centred on itself.
Motion jitter is the root mean square of the third temporal difference of the hand vertices over four consecutive
scored frames, divided by the same quantity for the capture, as the median over signs.
Both measures are averaged over the two hands.
Degraded video is downscaled to half resolution and back, blurred over three frames (weights 1, 2, 1) and compressed
as JPEG at quality 30.
The cut-out is made from the degraded frames, and NLF and WiLoR take the degraded frames directly.

\subsection{Hand meshes during generation}
\label{app:readout:posegen}

\begin{figure*}[t]
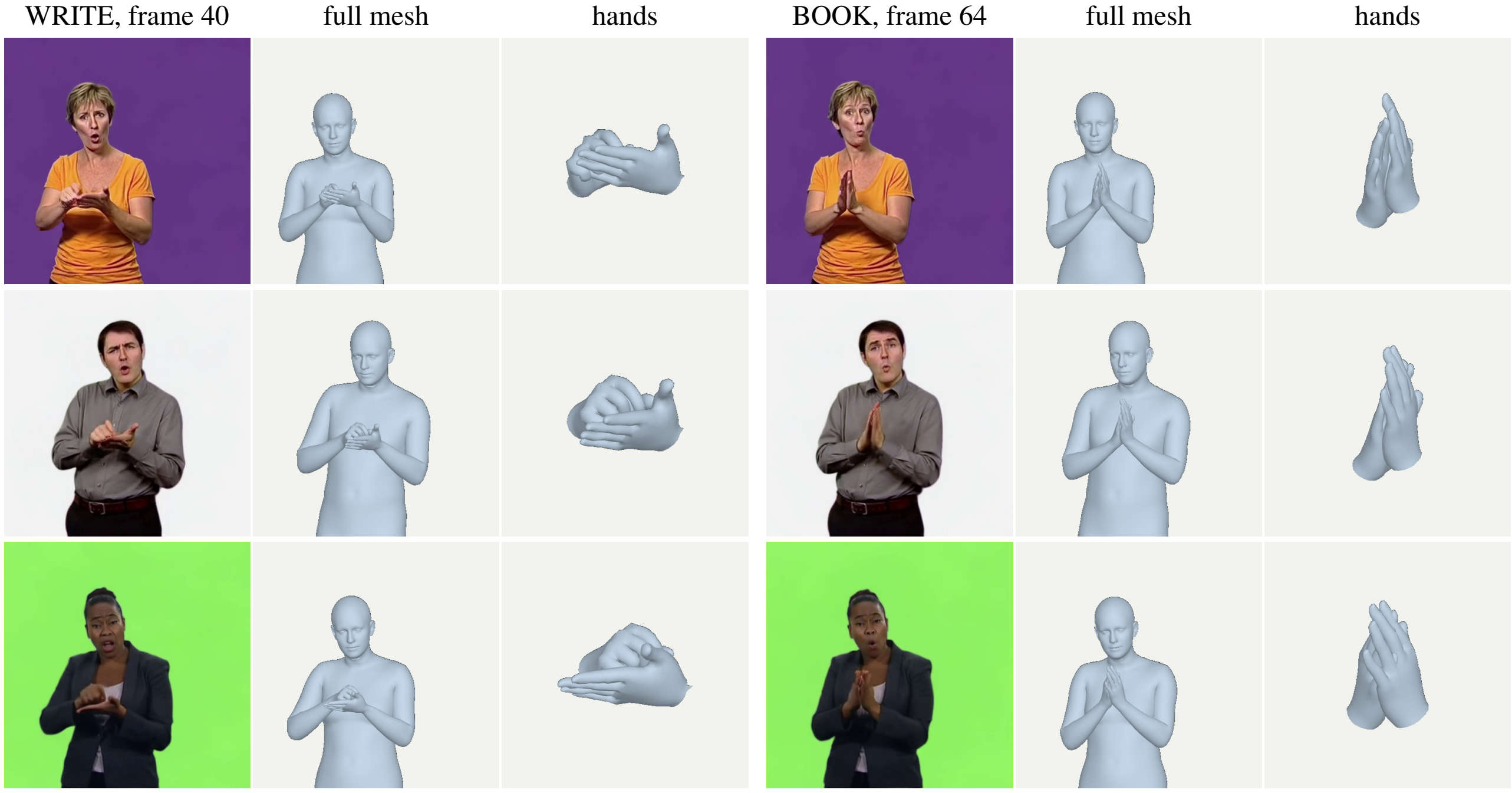

  \centering
  \newcommand{\pgi}[1]{\includegraphics[width=0.158\linewidth]{figures/posegen/img/#1}}
  \newcommand{\pgl}[1]{\makebox[0.158\linewidth]{\small #1}}
  \newcommand{\pg}[2]{\pgi{#1_#2.jpg}\hspace{1pt}\pgi{#1_#2_mesh.jpg}\hspace{1pt}\pgi{#1_#2_hands.jpg}}
  \newcommand{\pgrow}[1]{\pg{#1}{40}\hspace{6pt}\pg{#1}{64}\\[1pt]}
  \pgl{\sgn{write}, frame 40}\hspace{1pt}\pgl{full mesh}\hspace{1pt}\pgl{hands}\hspace{6pt}%
    \pgl{\sgn{book}, frame 64}\hspace{1pt}\pgl{full mesh}\hspace{1pt}\pgl{hands}\\[2pt]
  \pgrow{signer19}\pgrow{signer16}\pgrow{signer20}
  \caption{\textbf{Hand meshes during generation.} The input to the final generator is a caption and the reference image
    of a held-out \bobsl signer, and one generation outputs both a video and the meshes of its signer. Each triple shows
    a frame of one of three generated videos (left), the SMPL-X mesh that a pose decoder predicts from the features of the
    last denoising step of the same generation, at the same frame (middle), and its two hand meshes alone, enlarged
    (right), all seen from the camera of the video. No pose estimator is run on the video, so the meshes come at no
    extra cost and match the video frame by frame.}
  \label{fig:posegen}
\end{figure*}

The pose decoder of \cref{app:readout:pose} takes the features of a real video passed through the frozen generator.
A decoder of the same kind can also run during generation, on the features of the last denoising step, so
that one generation returns the signing video together with the hand meshes of the person signing in it
(\cref{fig:posegen}).
No pose estimator is run on the finished video, and the generator makes no extra pass.
The meshes are a second output of the same denoising, so generation is multi-modal and gives both video and pose.

\paragraph{Why the last step.}
\method samples in 8 steps (\cref{app:training:inference}), at the noise levels $\sig = 1$, 0.99375, 0.9875,
0.98125, 0.975, 0.909375, 0.725 and 0.421875.
At each step, the velocity $\vel$ predicted by $\ditw{\thbase \oplus \thdist \oplus \thprod}$ for the input $\lat_\sig$ gives an estimate of the clean
latent, $\hat{\lat} = \lat_\sig - \sig\vel$, in the notation of \cref{sec:production:generator}.
The input of the next step, at the lower level $\sig'$, is $(1-\sig')\hat{\lat} + \sig'\noise$ with fresh Gaussian noise
$\noise$, and the estimate $\hat{\lat}$ of the last step is what the \gls{vae} decodes into the video.
The input of the last step therefore already holds the video about to be decoded, at $\sig = 0.421875$, and the block
outputs of that step describe this video.
At such noise levels the features still hold the signs.
With input noised at $\sig = 0.5$, the best single block names the sign nearly as accurately as with clean input
(63.4 against 65.1\%, \cref{tab:sigma}).
The decoder takes the block outputs that the last step computes anyway, kept by hooks on the residual stream.

\paragraph{Training.}
These features differ from those of \cref{app:readout:features}, since the distillation adapter is attached and the
readout adapter is not, the caption names the clip's signs, the reference image is held clean, and the input is
noised.
We therefore train a separate decoder on exactly these features.
Each training clip of the glossing split (\cref{app:readout:splits}) is encoded at 512\,px, without the resizing of
\cref{app:readout:features}, noised to $\sig = 0.421875$ and passed once through the last step of generation, with the weights $\thbase \oplus \thdist \oplus \thprod$, the caption of its own signs and
its frame 0 as the reference image, laid out as in single-clip generation (\cref{app:training:inference}).
The caption is part of the input at generation, so it is given in training too.
The decoder takes every token of 12 of the 48 blocks, every third block from 14 to 47, each standardised per channel
and reduced to 1{,}024 channels by a \gls{pca} fit per block on 160 training clips.
Its block mixture puts 57\% of the weight on blocks 26 to 35.
The decoder trains on its own, with the architecture, labels, losses and schedule of the pose decoder
(\cref{app:readout:pose}), and we use the final epoch.

\paragraph{Generation.}
During generation, the hooks keep the last step's block outputs for the generated latent frames only and reduce them
with the same \gls{pca}, and the decoder turns them into meshes once denoising ends.
For an 81-frame video the decoder takes all 11 latent frames.
A longer video is generated with windowed self-attention (\cref{app:longform:window}).
For each latent frame the decoder then takes latent frame 0 and ten latent frames around it, from five before to four
after, moved inwards at the ends of the video, and keeps the 8 frames that latent frame covers.
In \cref{fig:posegen} the decoder's rotations pose an SMPL-X body whose wrists take the orientation predicted by the
hand tokens, as in \cref{app:readout:pose}, a weak-perspective camera, with one scale per video, places it on the
decoder's 2D joints, and its hands are also drawn alone, enlarged by one factor per video.

\section{Image Credits}
The reference image of \cref{fig:teaser} is adapted from ``Tilda Swinton at the 82nd Venice Film Festival'' by
Colleen Sturtevant
(\url{https://commons.wikimedia.org/wiki/File:Tilda_Swinton_at_the_82nd_Venice_Film_Festival.jpg}, CC BY-SA 4.0).
This licence allows derivative works.

\end{document}